\ifdefined\pdftexversion\pdfoutput=1\fi
\documentclass[10pt]{article}
\usepackage[letterpaper,margin=1in]{geometry}
\usepackage[T1]{fontenc}
\usepackage{times}
\usepackage{amsmath,amssymb,graphicx,booktabs,xcolor,microtype,multirow,enumitem,array}
\usepackage[numbers,sort&compress]{natbib}
\usepackage{algorithm,algpseudocode}
\usepackage{subcaption}
\usepackage{listings}
\usepackage{tikz}
\usetikzlibrary{arrows.meta,positioning,fit,calc,backgrounds}
\usepackage{xurl}
\usepackage[colorlinks,allcolors=blue!45!black]{hyperref}

\newif\ifglancefirst
\glancefirsttrue

\newcommand{\method}{\textsc{WorldEdit}}
\newcommand{\wm}{f_\phi}
\newcommand{\pol}{\pi_\theta}

\definecolor{cagent}{HTML}{EB6834}
\definecolor{cwm}{HTML}{2A78D6}
\definecolor{csim}{HTML}{1BAF7A}
\definecolor{crep}{HTML}{7A5BD6}
\setlist{nosep,leftmargin=1.4em}

\title{\Large\textbf{\method: Agents Edit the Weights,\\[2pt] a Differentiable World Model Checks and Refines Them}}
\author{Jia Luo\thanks{Equal contribution.}\\[2pt] University of California, Berkeley \and Jiaqi Bai\footnotemark[1]\\[2pt] ShanghaiTech University}
\date{}

\begin{document}
\maketitle
\newcommand{\srcret}{1429}
\newcommand{\srcstd}{0}
\newcommand{\srclen}{1000}
\newcommand{\srcvel}{1.00}
\newcommand{\srcsteps}{413,696}
\newcommand{\srcwmerr}{0.10}
\newcommand{\llmname}{Claude Sonnet 5.5 (\texttt{claude-sonnet-5-5})}
\newcommand{\llmaux}{\texttt{claude-haiku-5-5}}

\input{gen/numbers}
\newcommand{\FUseeds}{5, 6, 7, 8 and 9}
\newcommand{\FUfull}{370, 1263, 170, 460 and 923}
\newcommand{\FUnoscreen}{280, 360, 366, 366 and 318}
\newcommand{\FUfullwalk}{1}
\newcommand{\FUnoscreenwalk}{0}
\newcommand{\FUn}{5}
\newcommand{\FUfullmean}{637}
\newcommand{\FUnoscreenmean}{338}
\newcommand{\FUverdict}{refuted}
\newcommand{\FUfullwalkall}{1}
\newcommand{\FUnoscreenwalkall}{3}
\newcommand{\FUnall}{8}
\newcommand{\FUfullmeanall}{540}
\newcommand{\FUnoscreenmeanall}{663}
\newcommand{\MSwalkWith}{7}
\newcommand{\MSnWith}{25}
\newcommand{\MSwalkWithout}{0}
\newcommand{\MSnWithout}{12}
\newcommand{\MSwalkOneOff}{3}
\newcommand{\MSnOneOff}{9}

\newcommand{\Rep}[2]{\csname rep@#1@#2\endcsname}
\newcommand{\RepT}[2]{\csname rept@#1@#2\endcsname}
\expandafter\gdef\csname rep@earlyold@full\endcsname{70}
\expandafter\gdef\csname rep@finalold@full\endcsname{85}
\expandafter\gdef\csname rep@earlynew@full\endcsname{74}
\expandafter\gdef\csname rep@finalnew@full\endcsname{85}
\expandafter\gdef\csname rep@earlyall@full\endcsname{72}
\expandafter\gdef\csname rep@finalall@full\endcsname{85}
\expandafter\gdef\csname rept@full@go1\endcsname{1419}
\expandafter\gdef\csname rept@full@a1\endcsname{1400}
\expandafter\gdef\csname rept@full@miswired\endcsname{1430}
\expandafter\gdef\csname rept@full@payload\endcsname{1344}
\expandafter\gdef\csname rept@full@softgain\endcsname{1176}
\expandafter\gdef\csname rept@full@weakleg\endcsname{1318}
\expandafter\gdef\csname rept@full@go1_soft\endcsname{1267}
\expandafter\gdef\csname rept@full@miswired_soft\endcsname{403}
\expandafter\gdef\csname rep@earlyold@agentmimic\endcsname{45}
\expandafter\gdef\csname rep@finalold@agentmimic\endcsname{45}
\expandafter\gdef\csname rep@earlynew@agentmimic\endcsname{42}
\expandafter\gdef\csname rep@finalnew@agentmimic\endcsname{42}
\expandafter\gdef\csname rep@earlyall@agentmimic\endcsname{44}
\expandafter\gdef\csname rep@finalall@agentmimic\endcsname{44}
\expandafter\gdef\csname rept@agentmimic@go1\endcsname{1419}
\expandafter\gdef\csname rept@agentmimic@a1\endcsname{1391}
\expandafter\gdef\csname rept@agentmimic@miswired\endcsname{1430}
\expandafter\gdef\csname rept@agentmimic@payload\endcsname{148}
\expandafter\gdef\csname rept@agentmimic@softgain\endcsname{98}
\expandafter\gdef\csname rept@agentmimic@weakleg\endcsname{74}
\expandafter\gdef\csname rept@agentmimic@go1_soft\endcsname{91}
\expandafter\gdef\csname rept@agentmimic@miswired_soft\endcsname{169}
\expandafter\gdef\csname rep@earlyold@supermimic_ft\endcsname{45}
\expandafter\gdef\csname rep@finalold@supermimic_ft\endcsname{58}
\expandafter\gdef\csname rep@earlynew@supermimic_ft\endcsname{41}
\expandafter\gdef\csname rep@finalnew@supermimic_ft\endcsname{47}
\expandafter\gdef\csname rep@earlyall@supermimic_ft\endcsname{43}
\expandafter\gdef\csname rep@finalall@supermimic_ft\endcsname{53}
\expandafter\gdef\csname rept@supermimic_ft@go1\endcsname{1427}
\expandafter\gdef\csname rept@supermimic_ft@a1\endcsname{1406}
\expandafter\gdef\csname rept@supermimic_ft@miswired\endcsname{569}
\expandafter\gdef\csname rept@supermimic_ft@payload\endcsname{811}
\expandafter\gdef\csname rept@supermimic_ft@softgain\endcsname{458}
\expandafter\gdef\csname rept@supermimic_ft@weakleg\endcsname{524}
\expandafter\gdef\csname rept@supermimic_ft@go1_soft\endcsname{32}
\expandafter\gdef\csname rept@supermimic_ft@miswired_soft\endcsname{187}
\expandafter\gdef\csname rep@earlyold@supermimic_scratch\endcsname{31}
\expandafter\gdef\csname rep@finalold@supermimic_scratch\endcsname{90}
\expandafter\gdef\csname rep@earlynew@supermimic_scratch\endcsname{25}
\expandafter\gdef\csname rep@finalnew@supermimic_scratch\endcsname{89}
\expandafter\gdef\csname rep@earlyall@supermimic_scratch\endcsname{28}
\expandafter\gdef\csname rep@finalall@supermimic_scratch\endcsname{89}
\expandafter\gdef\csname rept@supermimic_scratch@go1\endcsname{1376}
\expandafter\gdef\csname rept@supermimic_scratch@a1\endcsname{1355}
\expandafter\gdef\csname rept@supermimic_scratch@miswired\endcsname{1399}
\expandafter\gdef\csname rept@supermimic_scratch@payload\endcsname{1283}
\expandafter\gdef\csname rept@supermimic_scratch@softgain\endcsname{1095}
\expandafter\gdef\csname rept@supermimic_scratch@weakleg\endcsname{1330}
\expandafter\gdef\csname rept@supermimic_scratch@go1_soft\endcsname{1228}
\expandafter\gdef\csname rept@supermimic_scratch@miswired_soft\endcsname{1140}
\expandafter\gdef\csname rep@earlyold@cma\endcsname{30}
\expandafter\gdef\csname rep@finalold@cma\endcsname{43}
\expandafter\gdef\csname rep@earlynew@cma\endcsname{24}
\expandafter\gdef\csname rep@finalnew@cma\endcsname{38}
\expandafter\gdef\csname rep@earlyall@cma\endcsname{27}
\expandafter\gdef\csname rep@finalall@cma\endcsname{41}
\expandafter\gdef\csname rept@cma@go1\endcsname{537}
\expandafter\gdef\csname rept@cma@a1\endcsname{387}
\expandafter\gdef\csname rept@cma@miswired\endcsname{349}
\expandafter\gdef\csname rept@cma@payload\endcsname{898}
\expandafter\gdef\csname rept@cma@softgain\endcsname{457}
\expandafter\gdef\csname rept@cma@weakleg\endcsname{985}
\expandafter\gdef\csname rept@cma@go1_soft\endcsname{337}
\expandafter\gdef\csname rept@cma@miswired_soft\endcsname{410}
\expandafter\gdef\csname rep@earlyold@random_edit\endcsname{50}
\expandafter\gdef\csname rep@finalold@random_edit\endcsname{67}
\expandafter\gdef\csname rep@earlynew@random_edit\endcsname{53}
\expandafter\gdef\csname rep@finalnew@random_edit\endcsname{71}
\expandafter\gdef\csname rep@earlyall@random_edit\endcsname{51}
\expandafter\gdef\csname rep@finalall@random_edit\endcsname{69}
\expandafter\gdef\csname rept@random_edit@go1\endcsname{1396}
\expandafter\gdef\csname rept@random_edit@a1\endcsname{1390}
\expandafter\gdef\csname rept@random_edit@miswired\endcsname{792}
\expandafter\gdef\csname rept@random_edit@payload\endcsname{1354}
\expandafter\gdef\csname rept@random_edit@softgain\endcsname{1182}
\expandafter\gdef\csname rept@random_edit@weakleg\endcsname{1395}
\expandafter\gdef\csname rept@random_edit@go1_soft\endcsname{369}
\expandafter\gdef\csname rept@random_edit@miswired_soft\endcsname{266}
\expandafter\gdef\csname rep@earlyold@no_agents\endcsname{48}
\expandafter\gdef\csname rep@finalold@no_agents\endcsname{68}
\expandafter\gdef\csname rep@earlynew@no_agents\endcsname{42}
\expandafter\gdef\csname rep@finalnew@no_agents\endcsname{63}
\expandafter\gdef\csname rep@earlyall@no_agents\endcsname{45}
\expandafter\gdef\csname rep@finalall@no_agents\endcsname{65}
\expandafter\gdef\csname rept@no_agents@go1\endcsname{1400}
\expandafter\gdef\csname rept@no_agents@a1\endcsname{1393}
\expandafter\gdef\csname rept@no_agents@miswired\endcsname{654}
\expandafter\gdef\csname rept@no_agents@payload\endcsname{1290}
\expandafter\gdef\csname rept@no_agents@softgain\endcsname{642}
\expandafter\gdef\csname rept@no_agents@weakleg\endcsname{1115}
\expandafter\gdef\csname rept@no_agents@go1_soft\endcsname{345}
\expandafter\gdef\csname rept@no_agents@miswired_soft\endcsname{386}
\expandafter\gdef\csname rep@n@runs\endcsname{168}
\expandafter\gdef\csname rep@n@seeds\endcsname{12, 13 and 14}
\expandafter\gdef\csname rep@n@complete\endcsname{yes}
\expandafter\gdef\csname rep@verdict@early\endcsname{replicated}
\expandafter\gdef\csname rep@verdict@scratch\endcsname{replicated}
\expandafter\gdef\csname rep@verdict@iface\endcsname{replicated}
\expandafter\gdef\csname rep@verdict@blind\endcsname{replicated}
\expandafter\gdef\csname rep@verdict@random\endcsname{replicated}
\expandafter\gdef\csname rep@early@margin\endcsname{21}
\expandafter\gdef\csname rep@early@bestother\endcsname{53}
\expandafter\gdef\csname rep@iface@true\endcsname{15}
\expandafter\gdef\csname rep@iface@runs\endcsname{15}
\expandafter\gdef\csname rep@iface@dynadopted\endcsname{0}
\expandafter\gdef\csname rep@iface@dynruns\endcsname{9}
\expandafter\gdef\csname rep@blind@below\endcsname{7}
\expandafter\gdef\csname rep@blind@cells\endcsname{7}
\expandafter\gdef\csname rep@random@random\endcsname{1311}
\expandafter\gdef\csname rep@random@we\endcsname{1280}
\expandafter\gdef\csname rep@ms@fresh\endcsname{268, 374 and 568}
\expandafter\gdef\csname rep@ms@walksfresh\endcsname{0}
\expandafter\gdef\csname rep@ms@walksall\endcsname{1}
\expandafter\gdef\csname rep@ms@nall\endcsname{11}

\newcommand{\Hum}[2]{\csname hum@#1@#2\endcsname}
\newcommand{\HumT}[2]{\csname humt@#1@#2\endcsname}
\newcommand{\HumL}[2]{\csname huml@#1@#2\endcsname}
\expandafter\gdef\csname hum@early@full\endcsname{61}
\expandafter\gdef\csname hum@final@full\endcsname{87}
\expandafter\gdef\csname humt@full@sdk\endcsname{2060}
\expandafter\gdef\csname humt@full@miswired\endcsname{2060}
\expandafter\gdef\csname humt@full@payload\endcsname{1907}
\expandafter\gdef\csname humt@full@softgain\endcsname{1645}
\expandafter\gdef\csname humt@full@sdk_soft\endcsname{1234}
\expandafter\gdef\csname humt@full@miswired_soft\endcsname{1859}
\expandafter\gdef\csname hum@early@agentmimic\endcsname{33}
\expandafter\gdef\csname hum@final@agentmimic\endcsname{35}
\expandafter\gdef\csname humt@agentmimic@sdk\endcsname{2060}
\expandafter\gdef\csname humt@agentmimic@miswired\endcsname{1382}
\expandafter\gdef\csname humt@agentmimic@payload\endcsname{590}
\expandafter\gdef\csname humt@agentmimic@softgain\endcsname{110}
\expandafter\gdef\csname humt@agentmimic@sdk_soft\endcsname{68}
\expandafter\gdef\csname humt@agentmimic@miswired_soft\endcsname{147}
\expandafter\gdef\csname hum@early@supermimic_ft\endcsname{13}
\expandafter\gdef\csname hum@final@supermimic_ft\endcsname{18}
\expandafter\gdef\csname humt@supermimic_ft@sdk\endcsname{$-$68}
\expandafter\gdef\csname humt@supermimic_ft@miswired\endcsname{$-$6}
\expandafter\gdef\csname humt@supermimic_ft@payload\endcsname{1823}
\expandafter\gdef\csname humt@supermimic_ft@softgain\endcsname{607}
\expandafter\gdef\csname humt@supermimic_ft@sdk_soft\endcsname{$-$86}
\expandafter\gdef\csname humt@supermimic_ft@miswired_soft\endcsname{$-$63}
\expandafter\gdef\csname hum@early@supermimic_scratch\endcsname{3}
\expandafter\gdef\csname hum@final@supermimic_scratch\endcsname{21}
\expandafter\gdef\csname humt@supermimic_scratch@sdk\endcsname{512}
\expandafter\gdef\csname humt@supermimic_scratch@miswired\endcsname{749}
\expandafter\gdef\csname humt@supermimic_scratch@payload\endcsname{21}
\expandafter\gdef\csname humt@supermimic_scratch@softgain\endcsname{427}
\expandafter\gdef\csname humt@supermimic_scratch@sdk_soft\endcsname{498}
\expandafter\gdef\csname humt@supermimic_scratch@miswired_soft\endcsname{399}
\expandafter\gdef\csname hum@early@cma\endcsname{23}
\expandafter\gdef\csname hum@final@cma\endcsname{28}
\expandafter\gdef\csname humt@cma@sdk\endcsname{$-$57}
\expandafter\gdef\csname humt@cma@miswired\endcsname{38}
\expandafter\gdef\csname humt@cma@payload\endcsname{1661}
\expandafter\gdef\csname humt@cma@softgain\endcsname{1710}
\expandafter\gdef\csname humt@cma@sdk_soft\endcsname{30}
\expandafter\gdef\csname humt@cma@miswired_soft\endcsname{45}
\expandafter\gdef\csname hum@early@random_edit\endcsname{17}
\expandafter\gdef\csname hum@final@random_edit\endcsname{33}
\expandafter\gdef\csname humt@random_edit@sdk\endcsname{172}
\expandafter\gdef\csname humt@random_edit@miswired\endcsname{34}
\expandafter\gdef\csname humt@random_edit@payload\endcsname{1810}
\expandafter\gdef\csname humt@random_edit@softgain\endcsname{1802}
\expandafter\gdef\csname humt@random_edit@sdk_soft\endcsname{164}
\expandafter\gdef\csname humt@random_edit@miswired_soft\endcsname{147}
\expandafter\gdef\csname hum@early@no_agents\endcsname{15}
\expandafter\gdef\csname hum@final@no_agents\endcsname{25}
\expandafter\gdef\csname humt@no_agents@sdk\endcsname{57}
\expandafter\gdef\csname humt@no_agents@miswired\endcsname{46}
\expandafter\gdef\csname humt@no_agents@payload\endcsname{1872}
\expandafter\gdef\csname humt@no_agents@softgain\endcsname{1031}
\expandafter\gdef\csname humt@no_agents@sdk_soft\endcsname{81}
\expandafter\gdef\csname humt@no_agents@miswired_soft\endcsname{25}
\expandafter\gdef\csname hum@longthirty@supermimic_ft\endcsname{18}
\expandafter\gdef\csname hum@longfinal@supermimic_ft\endcsname{32}
\expandafter\gdef\csname hum@longthirty@supermimic_scratch\endcsname{21}
\expandafter\gdef\csname hum@longfinal@supermimic_scratch\endcsname{77}
\expandafter\gdef\csname hum@src@ret\endcsname{2060}
\expandafter\gdef\csname hum@src@steps\endcsname{311{,}296}
\expandafter\gdef\csname hum@src@xvel\endcsname{0.70}
\expandafter\gdef\csname hum@zero@sdk\endcsname{$-$216}
\expandafter\gdef\csname hum@oracle@sdk\endcsname{2060}
\expandafter\gdef\csname hum@zero@miswired\endcsname{$-$9}
\expandafter\gdef\csname hum@oracle@miswired\endcsname{2060}
\expandafter\gdef\csname hum@zero@payload\endcsname{361}
\expandafter\gdef\csname hum@oracle@payload\endcsname{361}
\expandafter\gdef\csname hum@zero@softgain\endcsname{107}
\expandafter\gdef\csname hum@oracle@softgain\endcsname{107}
\expandafter\gdef\csname hum@zero@sdk_soft\endcsname{$-$6}
\expandafter\gdef\csname hum@oracle@sdk_soft\endcsname{107}
\expandafter\gdef\csname hum@zero@miswired_soft\endcsname{25}
\expandafter\gdef\csname hum@oracle@miswired_soft\endcsname{107}
\expandafter\gdef\csname hum@zfall@sdk\endcsname{16}
\expandafter\gdef\csname hum@zfall@miswired\endcsname{16}
\expandafter\gdef\csname hum@zfall@payload\endcsname{10}
\expandafter\gdef\csname hum@zfall@softgain\endcsname{16}
\expandafter\gdef\csname hum@zfall@sdk_soft\endcsname{16}
\expandafter\gdef\csname hum@zfall@miswired_soft\endcsname{16}
\expandafter\gdef\csname hum@zfall@n\endcsname{16}
\expandafter\gdef\csname hum@zfall@always\endcsname{five}
\expandafter\gdef\csname hum@zfall@tmax\endcsname{3.6}
\expandafter\gdef\csname hum@gait@steps\endcsname{1.2}
\expandafter\gdef\csname hum@gait@lift\endcsname{9 to 10}
\expandafter\gdef\csname hum@gait@slip\endcsname{0.01}
\expandafter\gdef\csname hum@gait@speed\endcsname{0.70}
\expandafter\gdef\csname hum@n@main\endcsname{126}
\expandafter\gdef\csname hum@n@abl\endcsname{12}
\expandafter\gdef\csname hum@n@long\endcsname{36}
\expandafter\gdef\csname hum@n@all\endcsname{174}
\expandafter\gdef\csname hum@n@complete\endcsname{yes}
\expandafter\gdef\csname hum@long@note\endcsname{}
\expandafter\gdef\csname hum@verdict@iface\endcsname{does not carry over}
\expandafter\gdef\csname hum@iface@true\endcsname{9}
\expandafter\gdef\csname hum@iface@runs\endcsname{12}
\expandafter\gdef\csname hum@iface@dynadopted\endcsname{0}
\expandafter\gdef\csname hum@iface@dynruns\endcsname{6}
\expandafter\gdef\csname hum@iface@later\endcsname{1}
\expandafter\gdef\csname hum@iface@other\endcsname{1}
\expandafter\gdef\csname hum@iface@none\endcsname{1}
\expandafter\gdef\csname hum@iface@written\endcsname{10}
\expandafter\gdef\csname hum@iface@writtensame\endcsname{10}
\expandafter\gdef\csname hum@iface@unreadtruth\endcsname{two}
\expandafter\gdef\csname hum@ifacefail@sdksoft1\endcsname{1713}
\expandafter\gdef\csname hum@ifacefailold@sdksoft1\endcsname{3.61}
\expandafter\gdef\csname hum@ifacefailnew@sdksoft1\endcsname{0.96}
\expandafter\gdef\csname hum@ifacefailround@sdksoft1\endcsname{third}
\expandafter\gdef\csname hum@ifacefail@sdksoft2\endcsname{54}
\expandafter\gdef\csname hum@ifacefail@miswiredsoft2\endcsname{1927}
\expandafter\gdef\csname hum@ifacefailold@miswiredsoft2\endcsname{2.54}
\expandafter\gdef\csname hum@ifacefailnew@miswiredsoft2\endcsname{1.22}
\expandafter\gdef\csname hum@verdict@early\endcsname{carries over}
\expandafter\gdef\csname hum@early@margin\endcsname{28}
\expandafter\gdef\csname hum@early@bestother\endcsname{33}
\expandafter\gdef\csname hum@early@bestothername\endcsname{Agents + simulator}
\expandafter\gdef\csname hum@final@adapted\endcsname{5}
\expandafter\gdef\csname hum@final@targets\endcsname{6}
\expandafter\gdef\csname hum@final@bestname\endcsname{WorldEdit (ours)}
\expandafter\gdef\csname hum@final@best\endcsname{87}
\expandafter\gdef\csname hum@walks@full\endcsname{16}
\expandafter\gdef\csname hum@walks@agentmimic\endcsname{5}
\expandafter\gdef\csname hum@walks@supermimic_ft\endcsname{3}
\expandafter\gdef\csname hum@walks@supermimic_scratch\endcsname{0}
\expandafter\gdef\csname hum@walks@cma\endcsname{6}
\expandafter\gdef\csname hum@walks@random_edit\endcsname{6}
\expandafter\gdef\csname hum@walks@no_agents\endcsname{4}
\expandafter\gdef\csname hum@walks@n\endcsname{18}
\expandafter\gdef\csname hum@final@second\endcsname{35}
\expandafter\gdef\csname hum@final@secondname\endcsname{Agents + simulator}
\expandafter\gdef\csname hum@walks@bestother\endcsname{6}
\expandafter\gdef\csname hum@final@pctworst\endcsname{60}
\expandafter\gdef\csname hum@mixed@bestothermean\endcsname{498}
\expandafter\gdef\csname hum@mixed@bestotherrun\endcsname{599}
\expandafter\gdef\csname hum@ifaceonly@steps\endcsname{3{,}700}
\expandafter\gdef\csname hum@full@minrun\endcsname{1394}
\expandafter\gdef\csname hum@blind@miswiredwalks\endcsname{two}
\expandafter\gdef\csname hum@verdict@blind\endcsname{carries over}
\expandafter\gdef\csname hum@blind@below\endcsname{4}
\expandafter\gdef\csname hum@blind@cells\endcsname{4}
\expandafter\gdef\csname hum@verdict@necessary\endcsname{does not carry over}
\expandafter\gdef\csname hum@necessary@noiface\endcsname{79.3}
\expandafter\gdef\csname hum@necessary@we\endcsname{87.5}
\expandafter\gdef\csname hum@necessary@gap\endcsname{8.2}
\expandafter\gdef\csname hum@necessary@earlynoiface\endcsname{43}
\expandafter\gdef\csname hum@necessary@earlywe\endcsname{77}
\expandafter\gdef\csname hum@noiface@true\endcsname{eight}
\expandafter\gdef\csname hum@noiface@truefinals\endcsname{2060 and 2011 and 1994 and 2060 and 2011 and 1865 and 1847 and 1860}
\expandafter\gdef\csname hum@noiface@truetargets\endcsname{Reordered, Miswired, Reordered + soft, Miswired + soft}
\expandafter\gdef\csname hum@noiface@other\endcsname{two}
\expandafter\gdef\csname hum@noiface@otherfinals\endcsname{1788 and 1826}
\expandafter\gdef\csname hum@noiface@othertargets\endcsname{Miswired + soft}
\expandafter\gdef\csname hum@noiface@never\endcsname{two}
\expandafter\gdef\csname hum@noiface@neverfinals\endcsname{235 and 52}
\expandafter\gdef\csname hum@noiface@nevertargets\endcsname{Reordered, Reordered + soft}
\expandafter\gdef\csname hum@zero@sdksoft\endcsname{$-6$}
\expandafter\gdef\csname hum@relabel@sdksoft\endcsname{107}
\expandafter\gdef\csname hum@zero@miswiredsoft\endcsname{25}
\expandafter\gdef\csname hum@relabel@miswiredsoft\endcsname{107}
\expandafter\gdef\csname hum@verdict@scratch\endcsname{does not catch up}
\expandafter\gdef\csname hum@long@gap\endcsname{10}
\expandafter\gdef\csname huml@supermimic_ft@sdk\endcsname{435}
\expandafter\gdef\csname huml@supermimic_ft@miswired\endcsname{791}
\expandafter\gdef\csname huml@supermimic_ft@payload\endcsname{2020}
\expandafter\gdef\csname huml@supermimic_ft@softgain\endcsname{1215}
\expandafter\gdef\csname huml@supermimic_ft@sdk_soft\endcsname{$-$394}
\expandafter\gdef\csname huml@supermimic_ft@miswired_soft\endcsname{$-$118}
\expandafter\gdef\csname huml@supermimic_scratch@sdk\endcsname{1995}
\expandafter\gdef\csname huml@supermimic_scratch@miswired\endcsname{2013}
\expandafter\gdef\csname huml@supermimic_scratch@payload\endcsname{633}
\expandafter\gdef\csname huml@supermimic_scratch@softgain\endcsname{1905}
\expandafter\gdef\csname huml@supermimic_scratch@sdk_soft\endcsname{1495}
\expandafter\gdef\csname huml@supermimic_scratch@miswired_soft\endcsname{1471}
\expandafter\gdef\csname hum@long@payloadlow\endcsname{two}
\expandafter\gdef\csname hum@long@payloadlowfinals\endcsname{$-$214 and 179}
\expandafter\gdef\csname hum@long@mixedlow\endcsname{two}
\expandafter\gdef\csname hum@long@mixedlowfinals\endcsname{801 and 739}
\expandafter\gdef\csname hum@long@solid\endcsname{Reordered, Miswired and Soft gains}
\expandafter\gdef\csname hum@long@nsolid\endcsname{three}
\expandafter\gdef\csname hum@long@ftiface\endcsname{435, 791, $-$394 and $-$118}
\expandafter\gdef\csname hum@long@scratchiface\endcsname{1995, 2013, 1495 and 1471}
\expandafter\gdef\csname hum@ninety@supermimic_ft\endcsname{4 of 18}
\expandafter\gdef\csname hum@ninetysteps@supermimic_ft\endcsname{48k}
\expandafter\gdef\csname hum@ninety@supermimic_scratch\endcsname{12 of 18}
\expandafter\gdef\csname hum@ninetysteps@supermimic_scratch\endcsname{74k}
\expandafter\gdef\csname hum@ninety@full\endcsname{12 of 18}
\expandafter\gdef\csname hum@ninetysteps@full\endcsname{13k}

\input{gen/transfer}
\input{gen/handstrip}
\newcommand{\Unr}[2]{\csname unr@#1@#2\endcsname}
\expandafter\gdef\csname unr@quad@modify\endcsname{546}
\expandafter\gdef\csname unr@quad@unread\endcsname{31}
\expandafter\gdef\csname unr@quad@rounds\endcsname{516}
\expandafter\gdef\csname unr@quad@empty\endcsname{6}
\expandafter\gdef\csname unr@quad@unreadpct\endcsname{6}
\expandafter\gdef\csname unr@quad@emptyword\endcsname{six}
\expandafter\gdef\csname unr@quad@several\endcsname{29}
\expandafter\gdef\csname unr@quad@otherunread\endcsname{4}
\expandafter\gdef\csname unr@quad@other\endcsname{1{,}546}
\expandafter\gdef\csname unr@g1@modify\endcsname{163}
\expandafter\gdef\csname unr@g1@unread\endcsname{10}
\expandafter\gdef\csname unr@g1@rounds\endcsname{154}
\expandafter\gdef\csname unr@g1@empty\endcsname{2}
\expandafter\gdef\csname unr@g1@unreadpct\endcsname{6}
\expandafter\gdef\csname unr@g1@emptyword\endcsname{two}
\expandafter\gdef\csname unr@g1@several\endcsname{10}
\expandafter\gdef\csname unr@g1@otherunread\endcsname{1}
\expandafter\gdef\csname unr@g1@other\endcsname{461}
\expandafter\gdef\csname unr@all@modify\endcsname{709}
\expandafter\gdef\csname unr@all@unread\endcsname{41}
\expandafter\gdef\csname unr@all@rounds\endcsname{670}
\expandafter\gdef\csname unr@all@empty\endcsname{8}
\expandafter\gdef\csname unr@all@unreadpct\endcsname{6}
\expandafter\gdef\csname unr@all@emptyword\endcsname{eight}
\expandafter\gdef\csname unr@all@several\endcsname{39}
\expandafter\gdef\csname unr@all@otherunread\endcsname{5}
\expandafter\gdef\csname unr@all@other\endcsname{2{,}007}
\expandafter\gdef\csname unr@quadfull@modify\endcsname{102}
\expandafter\gdef\csname unr@quadfull@unread\endcsname{5}
\expandafter\gdef\csname unr@quadfull@rounds\endcsname{99}
\expandafter\gdef\csname unr@quadfull@empty\endcsname{2}
\expandafter\gdef\csname unr@quadfull@unreadpct\endcsname{5}
\expandafter\gdef\csname unr@quadfull@emptyword\endcsname{two}
\expandafter\gdef\csname unr@quadfull@several\endcsname{4}
\expandafter\gdef\csname unr@quadfull@otherunread\endcsname{1}
\expandafter\gdef\csname unr@quadfull@other\endcsname{296}
\expandafter\gdef\csname unr@gfull@modify\endcsname{47}
\expandafter\gdef\csname unr@gfull@unread\endcsname{6}
\expandafter\gdef\csname unr@gfull@rounds\endcsname{42}
\expandafter\gdef\csname unr@gfull@empty\endcsname{2}
\expandafter\gdef\csname unr@gfull@unreadpct\endcsname{13}
\expandafter\gdef\csname unr@gfull@emptyword\endcsname{two}
\expandafter\gdef\csname unr@gfull@several\endcsname{6}
\expandafter\gdef\csname unr@gfull@otherunread\endcsname{0}
\expandafter\gdef\csname unr@gfull@other\endcsname{124}
\expandafter\gdef\csname unr@g@lostruns\endcsname{two}

\newcommand{\DiaLoopSeed}{3}
\newcommand{\DiaLoopChunks}{7}
\newcommand{\DiaLoopAcc}{3}
\newcommand{\DiaLoopReset}{1}
\newcommand{\DiaLoopCont}{3}
\newcommand{\DiaLoopBefore}{170}
\newcommand{\DiaLoopAfter}{30}
\newcommand{\DiaLoopFirst}{1182}
\newcommand{\DiaIfaceSeed}{1}
\newcommand{\DiaIfaceOld}{5.08}
\newcommand{\DiaIfaceNew}{1.34}
\newcommand{\DiaIfaceRet}{1430}
\newcommand{\DiaNextBest}{51}
\newcommand{\DiaIfaceTrueAll}{30}
\newcommand{\DiaIfaceRunsAll}{30}
\newcommand{\DiaDynAdoptedAll}{0}
\newcommand{\DiaDynRunsAll}{18}
\newcommand{\DiaTeaserHum}{all six}
\newcommand{\DiaTeaserHumFail}{one}
\newcommand{\DiaTeaserQuadFail}{one}
\newcommand{\DiaRunSeed}{1}
\newcommand{\DiaRunFinal}{1713}
\newcommand{\DiaRunPct}{83}
\newcommand{\DiaRunSteps}{27.2k}
\newcommand{\DiaRunFirstBefore}{$-$15}
\newcommand{\DiaRunFirstAfter}{17}
\newcommand{\DiaRunFirstErr}{3.97}
\newcommand{\DiaRunIdentErr}{3.61}
\newcommand{\DiaRunTrueErr}{0.96}
\newcommand{\DiaRunChunkBefore}{317}
\newcommand{\DiaRunChunkAfter}{1310}
\newcommand{\DiaRunLaterKept}{two}
\newcommand{\DiaRunLaterReset}{two}
\newcommand{\DiaRunSrcFall}{1.2}
\newcommand{\DiaRunRelFall}{2.1}
\newcommand{\DiaRunRelRet}{126}
\newcommand{\DiaRunFinalRet}{1716}
\newcommand{\DiaRunRoundProgs}{12}
\newcommand{\DiaRunRoundTested}{3}
\newcommand{\DiaRunStepsA}{1.7k}
\newcommand{\DiaRunStepsB}{6.1k}
\newcommand{\DiaRunStepsC}{10.8k}
\newcommand{\DiaRunRetC}{1317}

\ifglancefirst
\begin{abstract}
A control policy trained on one robot usually fails on a changed one. Two recent ideas repair such a policy from opposite ends: language-model agents that edit its weights, and gradient-based optimisation through a learned, differentiable world model. \method{} combines them. Agents write short edit programs for the source policy. A world model, relabelled from the source robot and fine-tuned on twenty seconds of target data, checks their hypotheses about the target's interface without a simulator step, ranks every program in imagination, and supplies gradients; the simulator tests at most three programs a round, and a guarded gradient loop runs in between. We move a Unitree Go2 walking policy to eight changed quadrupeds in MuJoCo with \budgetk{,}000 simulator steps per run. After a third of that budget \method{} reaches \NormEarly{full}\% of the source return, against at most \NormEarly{random_edit}\% for agents alone, gradient loops alone, CMA-ES and a random-edit control. The interface check adopts the true mapping in all \Tot{iface_runs} runs with an interface change, and a replication on fresh seeds, read by rules fixed in advance, reproduced all five claims it tested. Not everything holds up: given the whole budget, training from scratch catches up (\NormMean{supermimic_scratch}\% against \NormMean{full}\%); on pure changes of dynamics random programs do as well as the agents; and one mixed target defeats the method in most runs. Unchanged on a humanoid, a Unitree G1 with six targets, \method{} reaches \Hum{early}{full}\% after a third of the budget and \Hum{final}{full}\% at its end (other methods: at most \Hum{early}{bestother}\% and \Hum{final}{second}\%), but the true interface mapping was adopted in the first round in only \Hum{iface}{true} of \Hum{iface}{runs} runs, and training from scratch reaches \Hum{longfinal}{supermimic_scratch}\% there once it is given 100{,}000 steps. On a third robot, a Sharpa Wave dexterous hand with 22 joints that turns an object in its fingers (seven targets), \method{} reaches \Tr{wave}{full}{early}\% and \Tr{wave}{full}{final}\% (other methods: at most \TrV{wave}{earlybestothervalue}\% and \TrV{wave}{finalsecondvalue}\%): it restores the source return on both interface targets in every run, and fails on an object of another shape and in four of six runs where a new interface meets soft gains. A brief side check found that the unchanged code also runs on four small systems that are not robots.
All experiments are small and in simulation.

\end{abstract}
\noindent\hspace{\dimexpr\leftmargini\relax}\parbox{\dimexpr\textwidth-2\leftmargini\relax}{\small\textit{Keywords: policy adaptation, LLM agents, weight editing, differentiable world models, legged robots, dexterous manipulation}}

\begin{center}
\includegraphics[width=\textwidth]{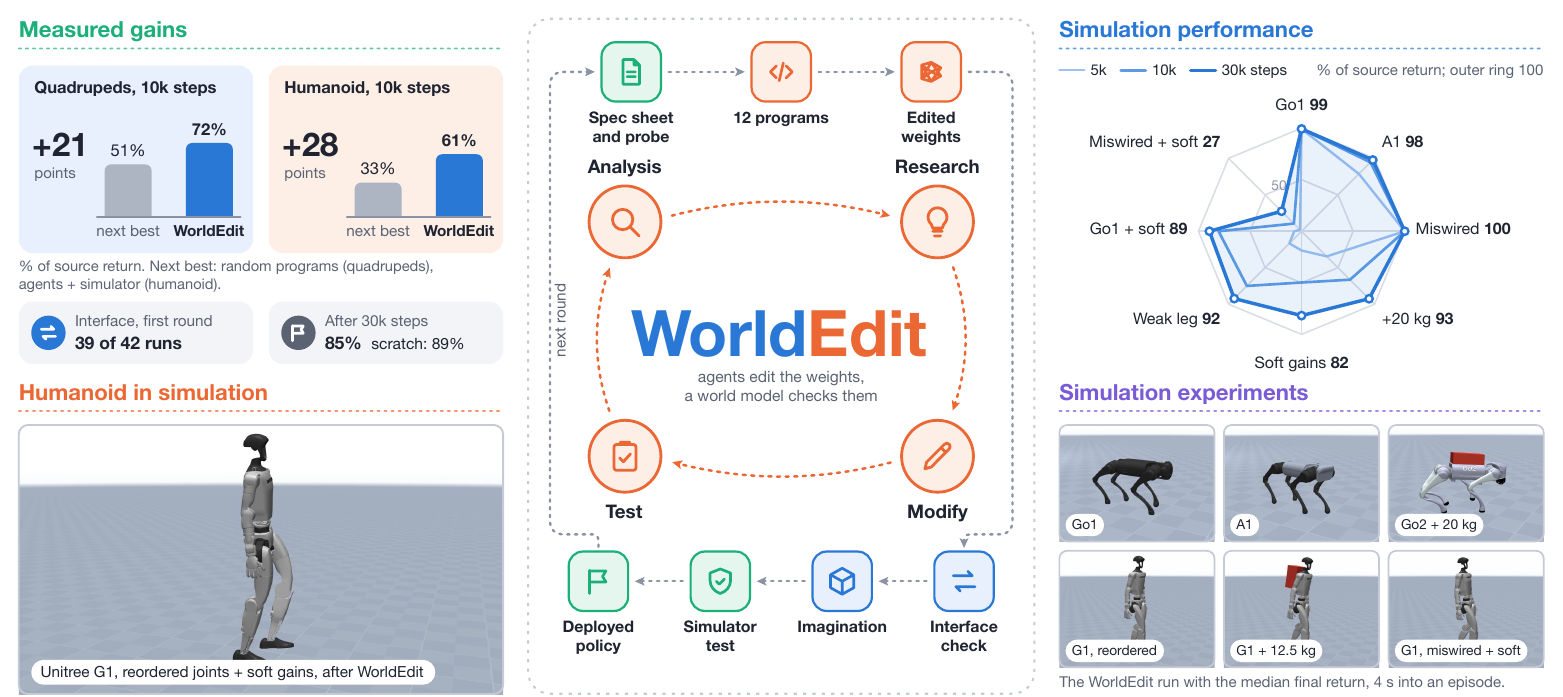}
\captionof{figure}{\textbf{\method{} at a glance.} The four agents and the steps of one round (centre); measured gains and a humanoid target after adaptation (left); the eight quadruped targets after 5k, 10k and 30k simulator steps, and simulator frames of six targets under the policies \method{} returned (right). Quadruped numbers pool the main grid and its replication (six seeds a target), so they differ by a point or two from the main-grid numbers in the abstract; the first-round count adds the \Hum{iface}{runs} humanoid runs to the quadruped ones.}
\label{fig:glance}
\end{center}
\else
\begin{center}
\includegraphics[width=\textwidth]{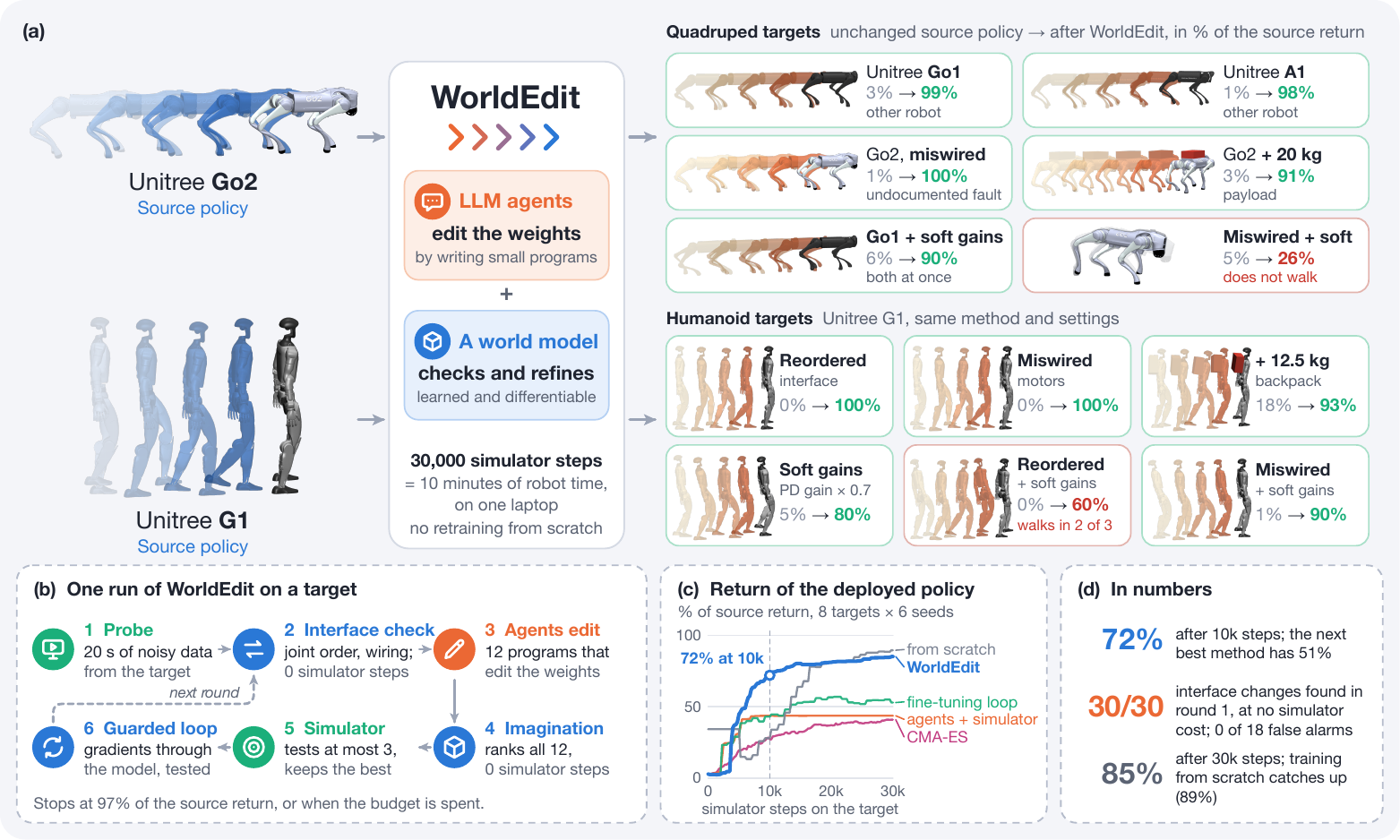}
\captionof{figure}{\textbf{\method{} adapts a walking policy to a changed robot by editing its weights.} (a) Every robot picture is a rollout of a released policy: the source policy on its own robot (blue trails), and what \method{} returns for a target after at most 30{,}000 simulator steps (orange trails). The two percentages are the return of the unchanged source policy and of the returned policy, relative to the source policy on its own robot (mean over three seeds). Six of the eight quadruped targets are shown, and \DiaTeaserHum{} humanoid targets of \S\ref{sec:hum}. A red frame marks a target on which the mean stays below 70\% (\DiaTeaserQuadFail{} of the quadruped targets shown, where the robot stands and does not walk; \DiaTeaserHumFail{} of the humanoid targets, where one run of three fails). (b) The procedure. (c) Return of the deployed policy over the budget, mean over the eight quadruped targets and six seeds: \method{} is ahead early, and training from scratch has caught up at the end. (d) Three of the numbers behind the claims of this paper.}
\label{fig:teaser}

\end{center}

\begin{abstract}
A control policy trained on one robot usually fails on a changed one. Two recent ideas repair such a policy from opposite ends: language-model agents that edit its weights directly, and gradient-based optimisation through a learned, differentiable world model. We combine them into one procedure, \method. Agents write short edit programs for the source policy. A world model, obtained by relabelling the source robot's model and fine-tuning it on twenty seconds of target data, checks the agents' hypotheses about the target's interface against logged transitions without a simulator step, scores every program in imagination, and supplies gradients. Between agent rounds the same model drives a gradient loop whose result has to pass the same simulator test as an edit. We move a walking policy from a Unitree Go2 to eight targets in MuJoCo (two other Unitree quadrupeds, a wiring fault, three changes of dynamics and two combinations) with \budgetk{,}000 simulator steps per run. After a third of that budget the policy of \method{} averages \NormEarly{full}\% of the source return, against at most \NormEarly{random_edit}\% for agents alone, gradient loops alone, CMA-ES and a random-edit control. The interface check adopts the true mapping in all \Tot{iface_runs} runs with an interface change and nothing in the others, and without it the method fails where a new interface and new dynamics coincide. We also report what does not hold up. Given the whole budget, training from scratch catches up (\NormMean{supermimic_scratch}\% against \NormMean{full}\%). On pure changes of dynamics, random programs with gradient steps do as well as the agents, and the gradient loop can be replaced by the agents' own gradient steps. One mixed target defeats \method{} in most runs. A first version failed there because it waited for the return to confirm an interface fix; the corrected version walks in \Rep{ms}{walksall} run of \Rep{ms}{nall}; and a cause that our ablation table suggested was refuted on fresh seeds. A replication of the main comparison on three fresh seeds, with the rule for reading each claim fixed in advance, reproduced all five claims it tested. Finally we ran the unchanged method on a humanoid, a Unitree G1 with six targets, again with the readings fixed in advance: it averages \Hum{early}{full}\% of the source return after a third of the budget and \Hum{final}{full}\% at its end, against at most \Hum{early}{bestother}\% and \Hum{final}{second}\% for the other methods, but the true interface mapping was adopted in the first round in only \Hum{iface}{true} of \Hum{iface}{runs} runs, and where only the dynamics change simpler methods again do as well. Given 100{,}000 steps instead of \budgetk{,}000, training from scratch reaches \Hum{longfinal}{supermimic_scratch}\% on the humanoid. On a third robot, a Sharpa Wave dexterous hand with 22 joints that turns an object in its fingers (seven targets, readings again fixed in advance), \method{} averages \Tr{wave}{full}{early}\% after a third of the budget and \Tr{wave}{full}{final}\% at its end, against at most \TrV{wave}{earlybestothervalue}\% and \TrV{wave}{finalsecondvalue}\% for the other methods. It restores the source return on both interface targets in every run, but the true mapping was adopted in the first round in \TrV{wave}{ifacetrue} of \TrV{wave}{ifaceruns} runs and one round later in the rest, no method turns an object of another shape, and where a new interface meets soft gains \method{} succeeds in two runs of six. A brief side check on four small systems that are not robots (a reactor cascade, a toy patient model, a gene circuit, an epidemic model) found that the unchanged code carries over: the interface check adopted the true mapping in the first round in all \TrV{all}{ifaceruns} runs.
All experiments are small and in simulation.

\end{abstract}
\fi

\section{Introduction}
\label{sec:intro}

A learned controller is tied to the body it was trained on. Move it to the next model of the same robot family, to a unit whose motors were wired differently at the factory, or to the same robot carrying a load, and it usually falls. Retraining from scratch works, but it throws away a policy that was almost right, and every step of it happens on the new body.

Two recent lines of work repair a policy from opposite ends. The first lets a language-model agent \emph{edit the weights}: the agent reads diagnostics, forms a hypothesis about what is wrong, rewrites a few numbers, and checks the result on the task~\citep{zhang2026debug,coelho2026weightspace}. This is fast when the fault has a name. If two legs are listed in a different order, the repair is a permutation of two weight matrices and no amount of gradient descent is a better way to find it. But an agent that can only try its edits on the robot spends one trial per guess, and when the fault has no name (a heavier body, softer motors) there is no short edit to guess. The second line \emph{optimises the weights by gradient} through a learned, differentiable world model: SuperMimic~\citep{liao2026supermimic} fits a deterministic state-space model to simulator transitions and backpropagates the return through 32 imagined steps. Gradients handle changed dynamics well. They can also relearn a permuted interface, but they pay for it in real transitions, and a policy that falls in the first second produces few transitions worth learning from.

The two are usually discussed as alternatives. This paper treats them as two halves of one procedure, \method, and asks what each can do \emph{for the other}. The world model does three things for the agents. (i) A rewiring edit is a hypothesis about how the target's interface maps onto the source's, and the same relabelling can be applied to the source robot's world model; whether the relabelled model predicts a few seconds of logged target transitions tells us if the hypothesis is right, before anything is trained and without a simulator step (\S\ref{sec:method:iface}). (ii) Every proposed edit is scored by imagined rollouts, so that of twelve proposals per round at most three are tried on the robot (\S\ref{sec:method:screen}). (iii) The gradient of the imagined return is given to the agents as a report and as an edit operation that they can aim at the layers and action channels they name (\S\ref{sec:method:dsl}). The agents, in turn, give the gradient loop what it lacks: a policy that already stands up, an interface under which the source model and critic are a good initialisation, and the freedom to make large discrete jumps between its small steps. The two alternate on one policy, one world model and one pair of replay buffers, and whatever either of them produces must pass the same test in the simulator before it replaces the incumbent (\S\ref{sec:method:loop}). The one exception is an interface hypothesis that the model has confirmed, for reasons that are part of our results.

We evaluate on a walking task with Unitree quadrupeds in MuJoCo. A source policy is trained on the Go2 and must be moved to eight targets: the Go1 and the A1, a Go2 with an undocumented wiring fault, a 20\,kg payload, halved motor gains, a leg with 5\% of its torque, and two combinations of an interface change with a dynamics change. The source policy falls within seconds on all eight. Each method gets \budgetk{,}000 simulator steps, ten minutes of robot time. Our findings:

\begin{itemize}
\item \textbf{Each half alone has a blind spot; the fusion covers both on seven of eight targets.} Agents with a simulator and no model solve the three interface targets within about 5{,}000 steps and fail on every target with a change of dynamics (\NormMean[dynamics]{agentmimic}\% of the source return on the dynamics targets, \NormMean[both]{agentmimic}\% on the mixed ones). The gradient loop without agents handles the Go1, the A1, the payload and the weak leg, is unreliable on the wiring fault and on soft gains (\Ret{no_agents}{miswired} and \Ret{no_agents}{softgain}), and fails on both mixed targets (\Ret{no_agents}{go1_soft} and \Ret{no_agents}{miswired_soft}). \method{} matches the better of its two halves on every target, within the spread over seeds, and ends between 81\% and 100\% of the source return on seven of the eight (Table~\ref{tab:main}). On Go1\,$+$\,soft, where an interface change and a change of dynamics coincide, it reaches \Ret{full}{go1_soft}; its halves reach \Ret{agentmimic}{go1_soft} and \Ret{no_agents}{go1_soft}.

\item \textbf{The advantage is in the first minutes.} After \earlyk{,}000 steps the deployed policy of \method{} averages \NormEarly{full}\% of the source return over the eight targets; agents alone reach \NormEarly{agentmimic}\%, the fine-tuning loop \NormEarly{supermimic_ft}\%, a random-edit control \NormEarly{random_edit}\% and training from scratch \NormEarly{supermimic_scratch}\% (Table~\ref{tab:early}). Given the whole budget, training from scratch catches up: \NormMean{supermimic_scratch}\% against \NormMean{full}\%. At this scale a walking policy can be relearned from nothing in ten minutes of robot time, and what a transferred policy saves is time, not final quality.

\item \textbf{The world model is a reliable judge of interface hypotheses, and the return is not.} The interface check adopted exactly the true mapping, in the first round, in all \Tot{iface_runs} runs with an interface change, and adopted nothing in the \Tot{dyn_runs} runs without one. Without the check, the return on Go1\,$+$\,soft falls from \Ret{full}{go1_soft} to \Ret{no_iface}{go1_soft}. On the mixed targets the correctly relabelled policy still falls at once (a return of about 30): while a second fault is present the return cannot confirm an interface fix. A first version of \method{} waited for it to do so, and in four of its six runs on these targets the fix was never accepted (Appendix~\ref{app:v1}). Outside interface questions the model ranks candidate programs usefully on most targets, but the returns it predicts early in a run are far off, so the simulator remains the judge of everything else (\S\ref{sec:exp:inside}).

\item \textbf{What does not work.} Four results go against the method as we designed it. On Miswired\,$+$\,soft the robot stands instead of walking in all three reported runs (\Ret{full}{miswired_soft}, against \Ret{supermimic_scratch}{miswired_soft} for training from scratch), and over all \Rep{ms}{nall} seeds that we eventually ran on this target it walks in \Rep{ms}{walksall}. We corrected one cause, tested a second on fresh seeds and refuted it, and the failure is unexplained. On the targets that differ in dynamics only, a control that replaces the agents by random programs does as well as the agents or better. The gradient loop between agent rounds is not needed on the two targets where we removed it: the agents' own gradient steps do its work, at the price of more LLM calls. And two of the smaller mechanisms, the hedge slot and the edit replay, have no measurable effect (\S\ref{sec:exp:ablation}).

\item \textbf{A humanoid.} After the rest of the paper was written we ran the unchanged method on a Unitree G1 with six targets, with the plan and the rule for reading each result fixed beforehand (\S\ref{sec:hum}). The early advantage carries over (\Hum{early}{full}\% of the source return after a third of the budget, \Hum{early}{bestother}\% for the next method) and \method{} ends highest (\Hum{final}{full}\%). One of the readings fails by its rule: the true interface mapping was adopted in the first round in \Hum{iface}{true} of \Hum{iface}{runs} runs and not in all, because in three no program with the true mapping reached the check in that round (in one of them our own parser dropped the reply that held it), and one of these runs never recovered. Where only the dynamics change, simpler methods again do as well as \method. Training from scratch, which caught up within the common budget on the quadrupeds, reaches \Hum{longfinal}{supermimic_scratch}\% on the humanoid when it is given 100k steps, more than three times that budget.
\item \textbf{A dexterous hand.} The third robot is a Sharpa Wave hand with 22 joints that turns an object in its fingers, with seven targets, the same code and hyper-parameters, and the readings again fixed beforehand (\S\ref{sec:hand}). \method{} is ahead early (\Tr{wave}{full}{early}\% of the source return after a third of the budget, \TrV{wave}{earlybestothervalue}\% for the next method) and ends highest (\Tr{wave}{full}{final}\% against \TrV{wave}{finalsecondvalue}\%); on the two targets with a changed interface it is back at the source return in all six runs. The interface reading again fails by its rule: the true mapping was adopted in the first round in \TrV{wave}{ifacetrue} of \TrV{wave}{ifaceruns} runs and in the second round in the other \TrV{wave}{ifacelater}, in which the agents had first written a joint permutation in the inverse direction. And three of the seven targets are not solved: no method turns a square block, and where a new interface meets soft gains \method{} repairs the interface and then adapts to the gains in only two runs of six.
\item \textbf{A transfer check beyond robots.} As a side experiment we ran the unchanged code on four small systems from other fields, a reactor cascade, a toy patient model, a gene circuit and an epidemic model (\S\ref{sec:systems}). The interface check adopted the true mapping in the first round in all \TrV{all}{ifaceruns} runs with a changed interface, and \method{} ends at 90\% or more of the source return on \TrV{all}{ncarry} of the four systems. The tasks are easy, and training from scratch catches up within the budget on \TrV{all}{nscratch} of them; we read the check as evidence that nothing in the method depends on the plant being a robot, and as no more than that.
\end{itemize}

All experiments are in simulation and run on one laptop. The SuperMimic loop we use is our own reimplementation at a much smaller scale than the original, and the agents-only baseline is our implementation of the recipe rather than a published system; Section~\ref{sec:discussion} lists what follows from that. Code, prompts, the log of every LLM call and every edit, and videos accompany the paper.

\section{Related work}
\label{sec:related}

\paragraph{Differentiable world models for control.}
Backpropagating a return through a model of the dynamics is an old idea~\citep{heess2015svg,sutton1991dyna} that has become practical in two forms: analytic differentiable simulators~\citep{xu2022shac,lu2026nablamimic} and learned models~\citep{hafner2020dreamer,janner2019mbpo}. SuperMimic~\citep{liao2026supermimic} shows that one deterministic, state-space world model, trained on short autoregressive windows and differentiated over 32 imagined steps with a critic at the horizon, scales humanoid whole-body tracking well beyond model-free training~\citep{schulman2017ppo,peng2018deepmimic}. Follow-ups speed up the recipe~\citep{chen2026blinkmimic}, cap the gradients that the simulator does not confirm~\citep{dang2026trust}, and test alternative model structures~\citep{ge2026koopman}. We reuse the SuperMimic loop at a much smaller scale and ask a different question: once such a model exists, what else can it be used for besides training the policy it was trained with? Our answer is that it is a cheap \emph{judge} of discrete weight edits (of the interface hypothesis behind an edit before anything is trained, and of the edit's effect in imagination), a \emph{tool} that tells an agent where the return is sensitive, and the engine of a guarded gradient loop that alternates with the edits. That models are unreliable away from their data, and that policies optimised in them exploit the errors, is well documented~\citep{janner2019mbpo,yu2020mopo}; it shows up in our experiments in concrete forms (\S\ref{sec:method:loop}, \S\ref{sec:exp:inside}) and shapes the method.

\paragraph{Editing weights instead of training them.}
Model editing locates and rewrites a small set of weights to change one behaviour of a network~\citep{meng2022rome}, and task arithmetic composes behaviours by adding weight differences~\citep{ilharco2023taskarith}. Two recent papers hand the editing to a language-model agent and apply it to robot foundation policies: \citet{zhang2026debug} let an agent repair instruction grounding by editing token embeddings, and \citet{coelho2026weightspace} correct recurring failures with a few targeted edits to near-silent neurons. Both evaluate every proposed edit on the real task. \method{} keeps the agent in the role of the editor but puts a learned differentiable model between the agent and the simulator, so that most proposals are judged in imagination and the agent can ask for gradients. We implement the agents-plus-simulator recipe ourselves as a baseline (``Agents + simulator'', \S\ref{sec:exp:setup}); we do not claim that it reproduces any specific published system.

\paragraph{LLM agents in the optimisation loop.}
Language models have been used to write reward functions that are then optimised by RL~\citep{ma2024eureka}, to improve from verbal feedback stored in an episodic memory~\citep{shinn2023reflexion}, and to propagate textual ``gradients'' through compound systems~\citep{yuksekgonul2024textgrad}. Our edit replay plays the role of such a memory, with one difference that matters: each record carries two numbers, the return the world model imagined and the return the simulator measured, so the memory is also a running measurement of how far the model can be trusted.

\paragraph{Adapting a controller to a changed body.}
Damage recovery by searching a behaviour repertoire~\citep{cully2015adapt}, meta-learned dynamics models~\citep{nagabandi2019adapt}, adaptation modules trained over randomised bodies~\citep{kumar2021rma} and morphology-agnostic architectures~\citep{huang2020smp,gupta2022metamorph} all prepare for the change before it happens. We study the unprepared case: a policy trained on one body, a changed body, and a budget of simulator steps on it. The natural baselines are then to keep training on the new body with the same algorithm, and black-box search around the old weights~\citep{hansen2001cma,ros2008sepcma}; we compare against both.

\section{Method}
\label{sec:method}

\begin{figure}[t]
\centering
\includegraphics[width=\textwidth]{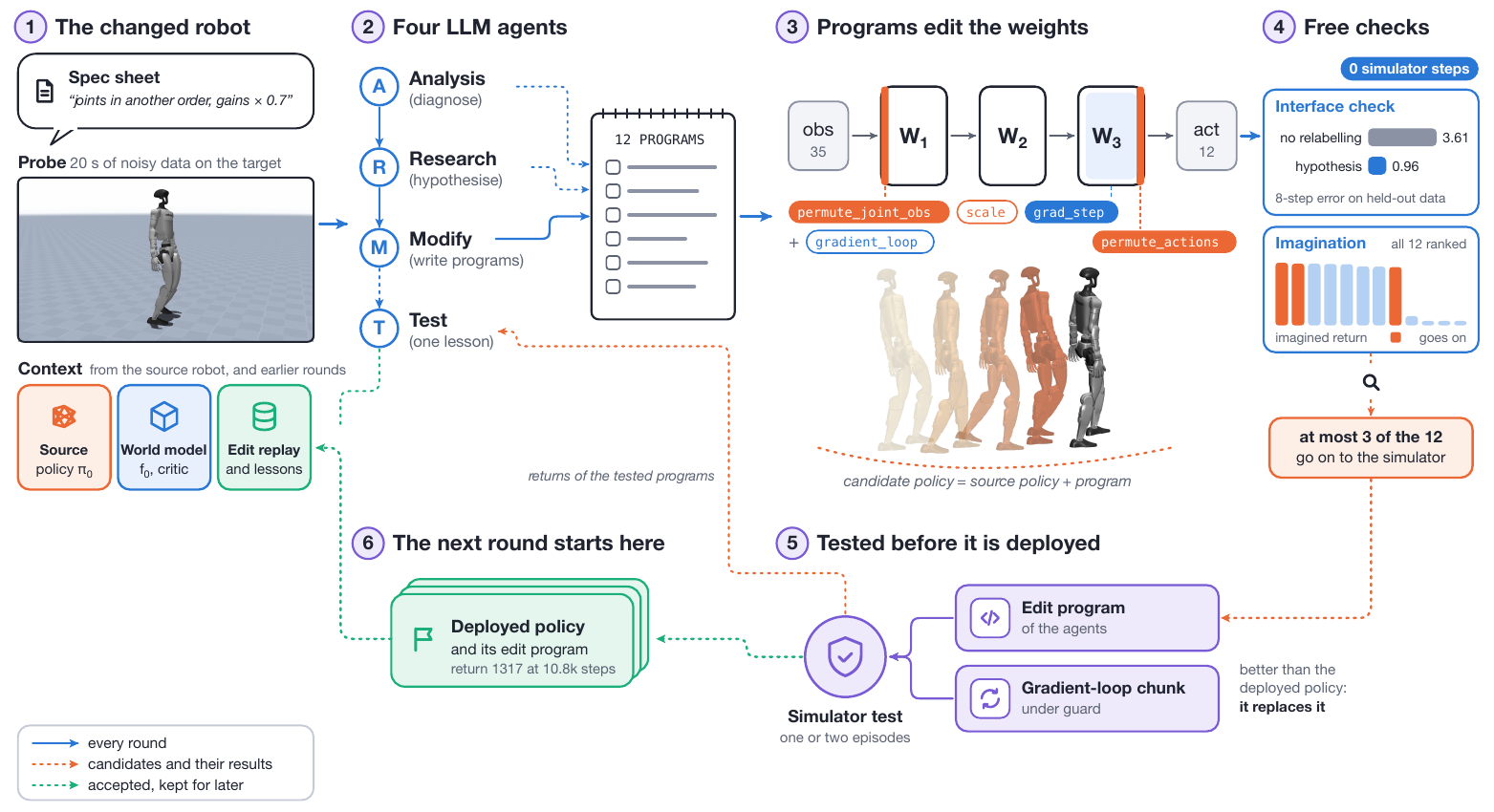}
\caption{\method{} in one round. (1) The inputs: the spec sheet of the changed robot, twenty seconds of probe data from it, and what the source robot left behind. (2) Three agents turn these into twelve edit programs; the fourth writes one lesson after the tests. (3) A program edits the weights of the source policy; where it asks for a gradient step, the world model supplies the direction. (4) Two checks cost no simulator step: the interface check scores a program's rewiring on held-out transitions, and imagination ranks all programs. (5) At most three programs go on to the simulator, and every chunk of the guarded gradient loop takes the same test. (6) What passes replaces the deployed policy, and every result is kept for the next round. Pictures and numbers are from the third round of the run in Figure~\ref{fig:run}; in it, \DiaRunRoundTested{} of \DiaRunRoundProgs{} programs were tested. Figure~\ref{fig:arch} in the appendix shows the whole procedure box by box.}
\label{fig:overview}\label{fig:framework}
\end{figure}

\subsection{Setting}
A source robot has a policy $\pol$ and, as a by-product of how the policy was trained, a differentiable world model $\wm$ and a critic $V_\psi$ (\S\ref{sec:method:bg}). The policy is an MLP $a = \tanh(W_3\,\mathrm{elu}(W_2\,\mathrm{elu}(W_1 z)))$ on the normalised observation $z = (o - \mu)/\sigma$. The target robot differs from the source in its \emph{interface} (the order in which joints appear in observations and actions, which motor a channel drives, the sign of a motor), in its \emph{dynamics} (mass, geometry, actuator gains and limits), or in both. What is known about the difference is written in a short \emph{spec sheet} (Appendix~\ref{app:morph}); it may be incomplete, as it is for a wiring fault. We are given a budget of $N$ simulator steps on the target and want the best policy for it. Besides the return we report what it cost: simulator steps, LLM calls and wall-clock time on one laptop.

\subsection{Background: the SuperMimic loop at small scale}
\label{sec:method:bg}
\begin{figure}[t]
\centering
\includegraphics[width=\textwidth]{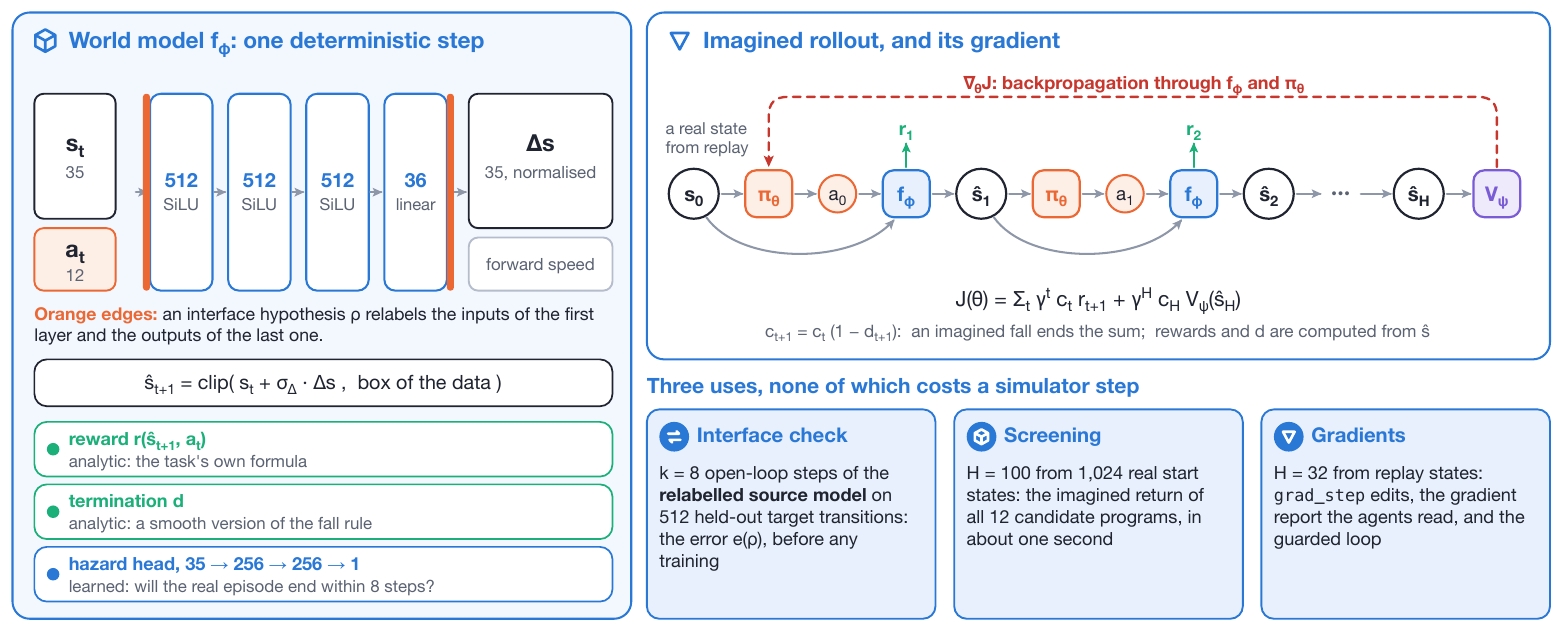}
\caption{The world model and its three uses. Left: one step. The next state is predicted as a normalised difference and clamped to the box of the data; reward and termination are computed from the predicted state, and a learned hazard head adds the probability of an imminent fall. An interface hypothesis relabels the two ends of the network (orange edges, \S\ref{sec:method:iface}). Right: an imagined rollout from a real state and the gradient of its return with respect to the policy (Eq.~\ref{eq:J}). Below: the three uses, none of which costs a simulator step.}
\label{fig:wm}
\end{figure}

SuperMimic~\citep{liao2026supermimic} alternates three steps. (i) Collect transitions with the current policy and action noise into a replay buffer. (ii) Fit a deterministic world model on $k{=}8$-step autoregressive windows from the buffer, $\min_\phi \sum_{j=1}^{k} \lVert \hat s_{t+j} - s_{t+j} \rVert^2$ with $\hat s_{t+j} = \wm(\hat s_{t+j-1}, a_{t+j-1})$ and $\hat s_t = s_t$. (iii) Improve the policy by backpropagation through $H{=}32$ imagined steps from replay states,
\begin{equation}
J(\theta) \;=\; \mathbb{E}_{s_0 \sim \mathcal{D}} \Big[ \sum_{t=0}^{H-1} \gamma^t c_t\, r(\hat s_{t+1}, a_t) \;+\; \gamma^H c_H V_\psi(\hat s_H) \Big], \qquad c_{t+1} = c_t\,(1-\hat d_{t+1}),
\label{eq:J}
\end{equation}
where $\hat d$ is the model's termination probability and the critic is regressed on $\lambda$-returns of the imagined transitions. We reimplemented this loop for CPU MuJoCo and PyTorch on a laptop; the deviations from the paper that the much smaller scale forced on us are listed in Appendix~\ref{app:supermimic}. Two matter here. Reward and termination are computed analytically from the predicted next state, and a small learned \emph{hazard head} adds the probability that the real episode ends within the next eight steps. And the model's state is clamped to the bounding box of the data it was fit on, which removes the crudest form of model exploitation. Figure~\ref{fig:wm} shows the model, an imagined rollout, and the three things \method{} uses them for.

\subsection{The edit language}
\label{sec:method:dsl}
\begin{figure}[t]
\centering
\includegraphics[width=\textwidth]{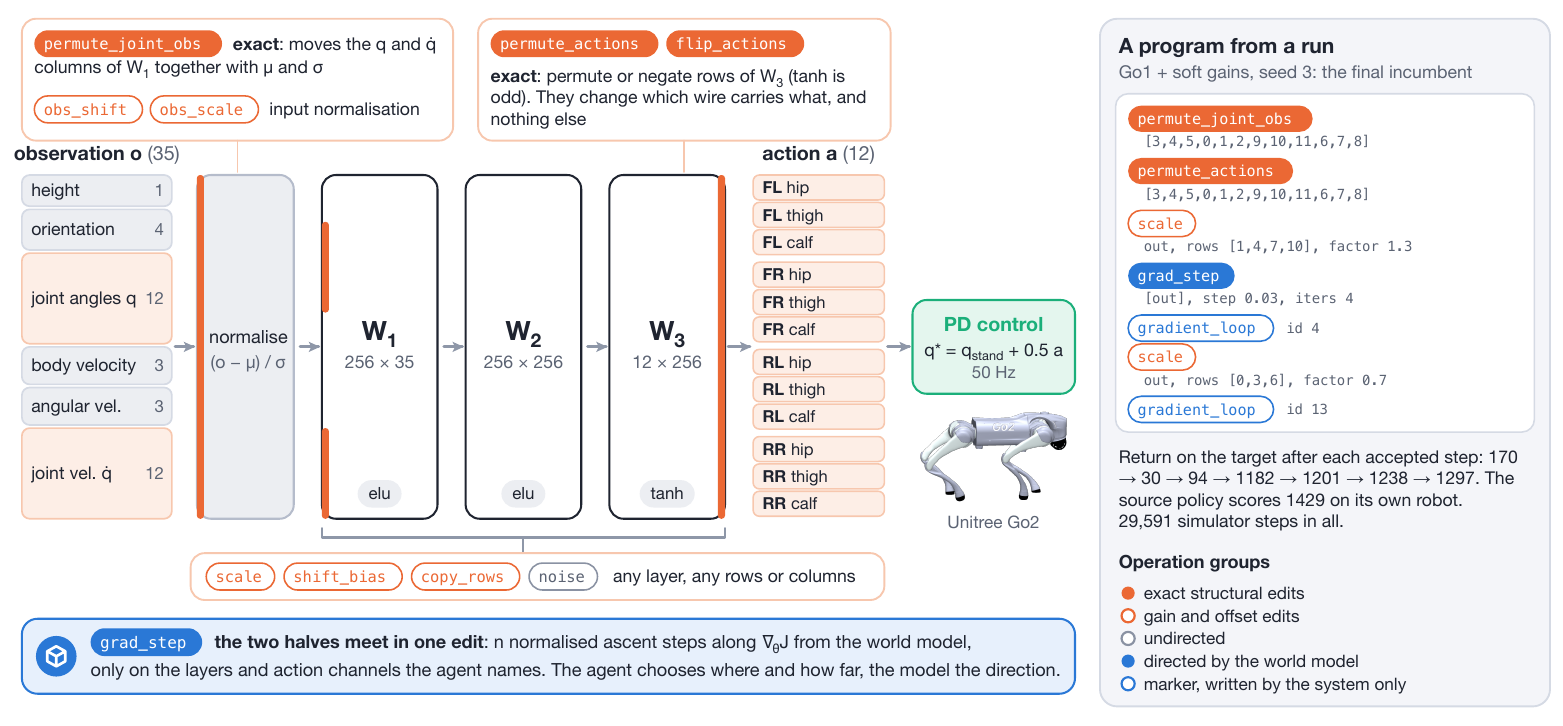}
\caption{Where an edit acts. The policy is a three-layer MLP between a normalised observation and twelve joint targets. Structural operations (filled orange) move or negate the wires at its two ends and are exact; gain and offset operations (outlined) rescale or shift any layer; \texttt{grad\_step} (blue) takes its direction from the world model and its scope from the agent. Right: the program of the final incumbent of the run of Table~\ref{tab:trace}, with the return after every accepted step.}
\label{fig:edit}
\end{figure}

Agents do not write weights. They write short programs in a JSON language that the system validates and executes. A program has at most twelve operations and is always applied to the \emph{source} policy, so every program is a complete description of a candidate policy and two programs from different rounds can be compared line by line. The operations fall into four groups (grammar in Appendix~\ref{app:dsl}):
\begin{itemize}
\item \emph{Exact structural edits.} \texttt{permute\_actions} permutes the rows of $W_3$, \texttt{flip\_actions} negates rows (exact, because $\tanh$ is odd), and \texttt{permute\_joint\_obs} permutes the joint-angle and joint-velocity columns of $W_1$ together with $\mu$ and $\sigma$. They change which wire carries what and nothing else.
\item \emph{Gain and offset edits.} \texttt{scale}, \texttt{shift\_bias} and \texttt{copy\_rows} on any layer; \texttt{obs\_shift} and \texttt{obs\_scale} on the input normalisation.
\item \emph{An undirected edit.} \texttt{noise}.
\item \emph{A directed edit.} \texttt{grad\_step} takes $n$ normalised ascent steps along $\nabla_\theta J$ of Eq.~\eqref{eq:J} in the target world model, restricted to the layers and action channels the agent names. Here the two halves of the method meet inside a single edit: the agent chooses where the gradient may act and how far, the model supplies the direction.
\end{itemize}
One more operation exists that agents cannot write: the marker \texttt{gradient\_loop}, which the system appends to the incumbent's program when the gradient loop of \S\ref{sec:method:loop} has changed the weights. A program that begins with an unchanged copy of the incumbent's program, marker included, is executed as its remaining operations on the incumbent's weights; any other program starts again from the source policy. Agents can thus build on what the gradient loop learned or deliberately discard it, for instance to try another interface hypothesis. Figure~\ref{fig:edit} shows where each group of operations acts, next to the program that one run ended with.

\subsection{A target world model from twenty seconds of data}
\label{sec:method:wm}
On the target we first run the unmodified source policy (the zero-shot test) and then collect a \emph{probe}: $1024$ transitions with action noise $\mathcal{N}(0, 0.3^2)$, 20 seconds of robot time at 50\,Hz, plus 512 transitions that are held out. The source model is fine-tuned on the probe for at most 1500 updates, and the stopping point is chosen on the held-out set. The probe is all the data that is collected for the model's sake. Everything else the model learns from, it gets as a by-product: every real transition the method causes, whatever its purpose, goes into the \emph{transition replay}, and the model is refit on it at the points described below. If the first agent round already reaches the goal, which is what happens when the only problem is the interface, the probe and a few test episodes are the entire cost.

\subsection{Interface hypotheses are free to test}
\label{sec:method:iface}
Fine-tuning assumes that the target model is close to the source model. When the target's interface differs this is false in a specific and fixable way: the target model is close to the source model \emph{composed with a relabelling} of inputs and outputs. A program's structural operations define exactly such a relabelling $\rho$: target observation dimension $j$ plays the role of source dimension $\rho_o(j)$, and target action channel $j$ plays the role of source channel $\rho_a(j)$ with sign $\epsilon_j$. Relabelling the first and last layer of the source world model in the same way gives a model $\wm^{\rho}$ that takes target-interface inputs, and
\begin{equation}
e(\rho) \;=\; \text{8-step open-loop prediction error of } \wm^{\rho} \text{ on the held-out target transitions}
\label{eq:iface}
\end{equation}
measures how well the hypothesis explains the target robot \emph{before any training and without a single simulator step}. A right hypothesis leaves only the dynamics gap; a half-right one (two legs swapped correctly, a third still wrong) scores in between, so the error also works as a hill-climbing signal across rounds.

\begin{figure}[t]
\centering
\includegraphics[width=\textwidth]{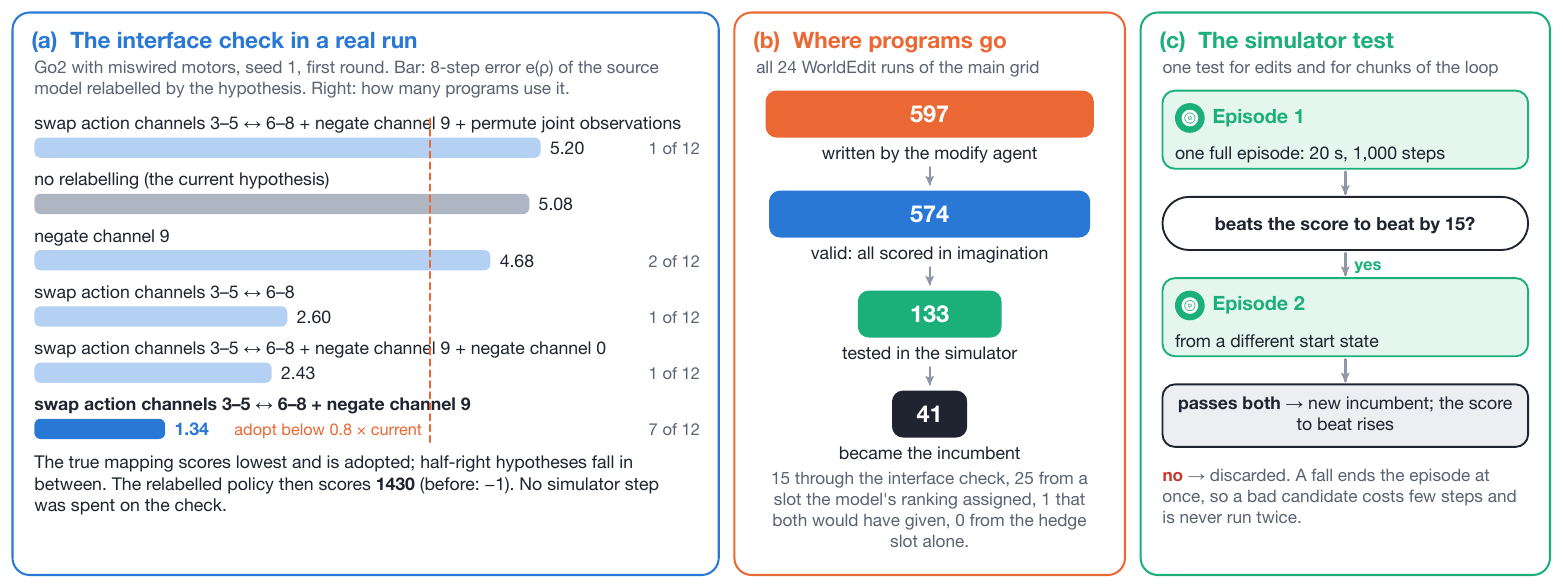}
\caption{(a) The interface check in the first round of a run on the miswired Go2 (seed \DiaIfaceSeed, the run whose first round has the most distinct hypotheses). Each bar is the 8-step error of the source model relabelled by one hypothesis. (b) What became of the programs in the 24 \method{} runs of the main grid (\S\ref{sec:method:screen}). (c) The simulator test that every candidate policy takes, whether an edit or a chunk of the gradient loop produced it.}
\label{fig:iface}
\end{figure}

Every round, the relabelling of each candidate program is extracted and scored by Eq.~\eqref{eq:iface}. If the best hypothesis has an error below $0.8$ times that of the hypothesis the current target model is built on (initially the identity), the target model is rebuilt: source model relabelled by the new hypothesis, then fine-tuned on the transition replay as in \S\ref{sec:method:wm}. The critic is relabelled the same way, for the gradient loop. The agents see the errors of the hypotheses tried so far. Figure~\ref{fig:iface}a shows the check at work in one run: the true mapping has the lowest error (\DiaIfaceNew{} against \DiaIfaceOld{} without relabelling), hypotheses that are half right lie in between, and one that adds a wrong permutation of the observations is worse than no relabelling at all.

\paragraph{An adopted hypothesis relabels the policy too.} The policy speaks the source interface just as the model and the critic do, so adoption applies to it as well: the incumbent's program with its structural operations replaced by the hypothesis is executed, tested in the simulator, and becomes the incumbent \emph{whatever its return}. The return is the wrong judge here. When a second mismatch is present, say soft gains on top of swapped cables, the correctly relabelled policy falls as quickly as the unmodified one, and a rule that keeps a program only if the return rises discards the correct half of the solution. The prediction error of Eq.~\eqref{eq:iface} does not have this problem, because it judges the interface separately from everything else. (An incumbent that already carries weights from the gradient loop is left as it is; this case did not occur in our runs.) The first version of \method{} did not have this rule and discarded the correct relabelling in every run on such targets. Appendix~\ref{app:v1} reports that version in full, including the fact that the new rule alone did not rescue the harder of the two mixed targets.

To form hypotheses about wiring that no spec sheet documents, the agents get one more statistic of the logged data, the \emph{actuation-response table}: for the joint observed in each slot, a regression of its acceleration over one control step on all twelve commands (and on the joint's own angle and velocity). On a correctly wired robot, slot $i$ responds to channel $i$ with a positive coefficient. The table needs actions that are not collinear, which the exploratory data of \S\ref{sec:method:wm} provide.

\subsection{Four agents}
\label{sec:method:agents}
One round consists of four LLM calls with fixed roles (prompts in Appendix~\ref{app:prompts}). Every reply has to be one JSON object; a reply that is not gets one retry, and if that fails too the call returns nothing (how often this happened: Appendix~\ref{app:prompts}).
\begin{enumerate}
\item The \textbf{analysis agent} reads the spec sheet, the actuation-response table, and rollout statistics of the current policy on the target, each next to the same statistic of the source policy on the source robot: per-channel action mean, spread and saturation, per-dimension observation shifts, body tilt, forward speed, and how episodes ended. It returns a diagnosis that separates interface problems from dynamics problems.
\item The \textbf{research agent} turns the diagnosis into at most five hypotheses about where to edit and how. It is the consumer of the feedback channels: the interface-check errors, the \emph{gradient report}, and the \emph{edit replay} (\S\ref{sec:method:replay}). The gradient report is computed from $\nabla_\theta J$ at the current policy: gradient norms per layer relative to the weight norms, for every action channel the derivative of the imagined return with respect to that channel's gain and offset, and the observation dimensions whose input columns carry the largest gradient.
\item The \textbf{modify agent} writes $K{=}12$ candidate programs covering different hypotheses and magnitudes, listed in its own order of confidence.
\item After the simulator tests, the \textbf{test agent} sees all candidates with their interface-check error, imagined return and real return, and writes a one-sentence lesson for the next round.
\end{enumerate}

\subsection{Screening in imagination, with a hedge}
\label{sec:method:screen}
Every candidate is scored in the target world model: the mean undiscounted $H{=}100$-step imagined return from $1024$ real start states, half of them from the incumbent's own most recent test episodes and half from the whole transition replay, scaled to the length of an episode. Scoring twelve candidates takes about a second and no simulator steps.

At most $m{=}3$ candidates are then tested in the simulator. The slots go to the candidates imagined to beat the incumbent, best first, except that one slot is reserved for the modify agent's own first choice. The reservation is a hedge against a specific failure we saw in development: \texttt{grad\_step} edits climb the very quantity that ranks them and fill the top of the ranking whether or not the gain is real. If the model predicts that nothing beats the incumbent, only the hedge slot is used.

A \emph{simulator test} of a policy is one full 20\,s episode, and a second episode from a different start state only if the first one beats the score to beat by a margin (15, about 1\% of the source return); apart from the relabelled policy of an adopted hypothesis, only a policy that passed both can replace the incumbent, and within a round the score to beat rises with every candidate that passes. Bad candidates are therefore cheap: they fall early, and they are not run twice (Figure~\ref{fig:iface}c). Testing stops as soon as a candidate reaches the goal defined below. Section~\ref{sec:exp:ablation} ablates the screening, the hedge and the interface check.

\subsection{Two replays and a trust signal}
\label{sec:method:replay}
The \textbf{transition replay} holds every real transition: the probe, every test episode, and the on-policy data of the gradient loop (\S\ref{sec:method:loop}). It is what the world model is (re)fit on.

The \textbf{edit replay} holds one record per candidate program, tested or not: the program, the agent's rationale, its interface-check error, its imagined return and the incumbent's, the real return if it was tested, whether it was accepted, and the test agent's lesson. The agents receive a text view of it (best and worst real outcomes, largest disagreements between imagined and real change, most recent records, lessons); this is the textual counterpart of a gradient, a record of which directions in program space helped. The orchestrator computes from it a \emph{trust signal}, the Spearman rank correlation between imagined and real returns over the last $2m$ tested programs. The research agent is shown this number, and when it falls below $0.3$ the world model is refit on the transition replay, which by then contains rollouts of exactly the policies the model misjudged.

\subsection{A guarded gradient loop between the rounds}
\label{sec:method:loop}
Edits are coarse. A changed motor gain or a new mass distribution asks for small coordinated changes in thousands of weights, which is what gradients are for. Plain BPTT in the target model is not safe, though: the optimiser leaves the data the model was fit on, the imagined return rises and the real one collapses. Running the full SuperMimic loop on the target (fresh on-policy data every iteration) removes that failure but, at our scale, is unstable in its own way: its policy oscillates between good and broken from one iteration to the next (the fine-tuning baseline in \S\ref{sec:exp:main} shows this).

\begin{figure}[t]
\centering
\includegraphics[width=\textwidth]{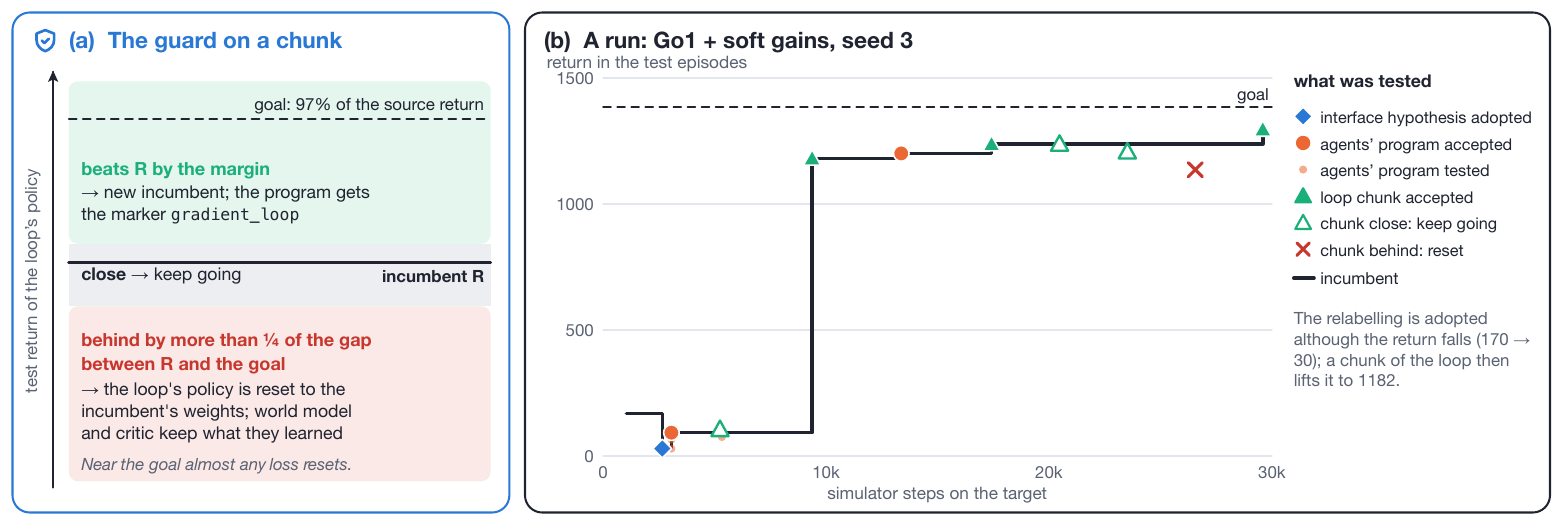}
\caption{(a) The guard on a chunk of the gradient loop. (b) The run of Table~\ref{tab:trace} (Go1\,+\,soft gains, seed \DiaLoopSeed). The interface hypothesis is adopted although the return falls from \DiaLoopBefore{} to \DiaLoopAfter; the first accepted chunk of the loop lifts it to \DiaLoopFirst. Of the \DiaLoopChunks{} chunks, \DiaLoopAcc{} are accepted, \DiaLoopCont{} are continued from their own weights and \DiaLoopReset{} is reset to the incumbent.}
\label{fig:loop}
\end{figure}

\method{} therefore runs the SuperMimic loop in \emph{chunks under guard}. A chunk is two iterations; each collects 1024 on-policy transitions and performs 32 rounds of four model updates and one policy and critic update, starting from the incumbent's weights, the target world model and the relabelled critic. After the chunk the loop's policy takes the simulator test of \S\ref{sec:method:screen}, exactly like an edit. If it passes it becomes the incumbent, and the marker \texttt{gradient\_loop} is appended to the incumbent's program. If it has fallen too far behind the incumbent, the loop's policy is reset to the incumbent's weights, while the model and the critic, which have meanwhile seen more of the target, are kept. ``Too far'' depends on how much there is to lose: the tolerance is a quarter of the incumbent's remaining gap to the goal (and at least the margin of the simulator test). Next to the goal the loop is thus restarted from the incumbent after almost any loss, whereas far from it the loop is given room to pass through worse policies on its way to better ones. In either case a chunk cannot make the deployed policy worse than what the test episodes have validated. Figure~\ref{fig:loop} shows the rule and one run under it.

\paragraph{Schedule.} The first agent round runs on the probe alone. From then on a chunk precedes every agent round, so the agents always look at a policy the gradients have already worked on, with a model that has just been refit on that policy's own data, and the loop always continues from the agents' latest accepted program. Agent rounds end after two rounds in a row without an accepted program (the first round is not counted) or when half of the budget is spent; the remaining budget goes to chunks alone. Both kinds of step write to the same two replays: a chunk's test episodes and its imagined and real return are recorded like those of any edit, so the trust signal covers them too.

\paragraph{Stopping.} The whole procedure stops, and spends no further simulator steps, as soon as the incumbent's test return reaches 97\% of what the source policy achieves on the source robot. Algorithm~\ref{alg:worldedit} summarises it. All simulator steps, including every test episode, are charged to the method.

\begin{algorithm}[t]
\caption{\method{} on a target robot with a budget of $N$ simulator steps}
\label{alg:worldedit}
\begin{algorithmic}[1]
\small
\State \textbf{Input:} source policy $\pi_0$, world model $f_0$, critic $V_0$, return $R_0$ on the source robot; spec sheet of the target; budget $N$
\State $\pi \gets \pi_0$, program $p \gets [\,]$; \ $R \gets \textsc{Test}(\pi)$ \Comment{all real transitions go to the transition replay $\mathcal{D}$}
\State probe: 1024 noisy transitions into $\mathcal{D}$, 512 into a held-out set $\mathcal{D}_h$; \ $\rho \gets$ identity; \ $f \gets \textsc{FineTune}(f_0^{\rho}, \mathcal{D})$; \ agents $\gets$ on
\For{$i = 0, 1, 2, \dots$ \textbf{while} steps $< N$ \textbf{and} $R < 0.97 R_0$}
  \If{$i > 0$} \Comment{guarded chunk of the gradient loop}
    \State $\pi' \gets$ the loop's policy ($\pi$ at first and after a reset)
    \State twice: collect 1024 on-policy transitions with $\pi'$ into $\mathcal{D}$; \ 32$\times$\{fit $f$ on $\mathcal{D}$; BPTT update of $\pi'$, $V^{\rho}$ in $f$\}
    \State $R' \gets \textsc{Test}(\pi')$
    \State \textbf{if} $R'$ beats $R$ by the margin \textbf{then} $\pi, R \gets \pi', R'$; \ $p \gets p + [\texttt{gradient\_loop}]$
    \State \textbf{else if} $R' < R - \tfrac14(0.97R_0 - R)$ \textbf{then} $\pi' \gets \pi$ \Comment{reset}
  \EndIf
  \If{agents on \textbf{and} steps $< N/2$} \Comment{agent round}
    \State diagnosis $\gets$ \textsc{Analysis}(spec, rollout statistics of $\pi$, actuation-response table from $\mathcal{D}$)
    \State hypotheses $\gets$ \textsc{Research}(diagnosis, interface errors, gradient report $\nabla_\theta J_f(\pi)$, edit replay $\mathcal{E}$, trust)
    \State $p_1,\dots,p_K \gets$ \textsc{Modify}(diagnosis, hypotheses, $p$, $\mathcal{E}$) \Comment{complete programs}
    \State $\rho^\star \gets \arg\min_j e(\rho(p_j))$ on $\mathcal{D}_h$ \Comment{interface check, free}
    \If{$e(\rho^\star) < 0.8\,e(\rho)$} \Comment{hypothesis adopted: model, critic and policy are relabelled}
      \State $\rho \gets \rho^\star$; \ $f \gets \textsc{FineTune}(f_0^{\rho}, \mathcal{D})$
      \State $p \gets p$ with its structural operations replaced by $\rho$; \ $\pi \gets p(\pi_0)$; \ $R \gets \textsc{Test}(\pi)$; \ $\pi' \gets \pi$ \Comment{whatever $R$ is}
    \EndIf
    \State $\hat R_j \gets$ imagined return of $p_j$ in $f$ for all $j$ \Comment{free}
    \State $S \gets$ up to $m{-}1$ programs with the highest $\hat R_j > \hat R(\pi)$, plus $p_1$
    \State test the programs in $S$ in the simulator
    \State \textbf{if} the best one beats $R$ by the margin \textbf{then} $\pi, p, R \gets$ its policy, program, return; \ $\pi' \gets \pi$
    \State lesson $\gets$ \textsc{TestAgent}(all candidates with $e$, $\hat R_j$, $R_j$); \ add all candidates to $\mathcal{E}$
    \State \textbf{if} Spearman$(\hat R, R)$ over the last $2m$ tested programs $< 0.3$ \textbf{then} refit $f$ on $\mathcal{D}$
    \State \textbf{if} no program was accepted in two rounds in a row (not counting $i{=}0$) \textbf{then} agents $\gets$ off
  \EndIf
\EndFor
\State \Return $\pi$
\end{algorithmic}
\end{algorithm}

\section{Experiments}
\label{sec:exp}
\ifglancefirst
\begin{figure}[t]
\centering
\input{sec_teaser}
\end{figure}
Figure~\ref{fig:teaser} shows every target and what became of it; this section gives the numbers for the quadrupeds and \S\ref{sec:hum} those for the humanoid.
\fi
\subsection{Setup}
\label{sec:exp:setup}

\begin{figure}[t]
\centering
\includegraphics[width=\textwidth]{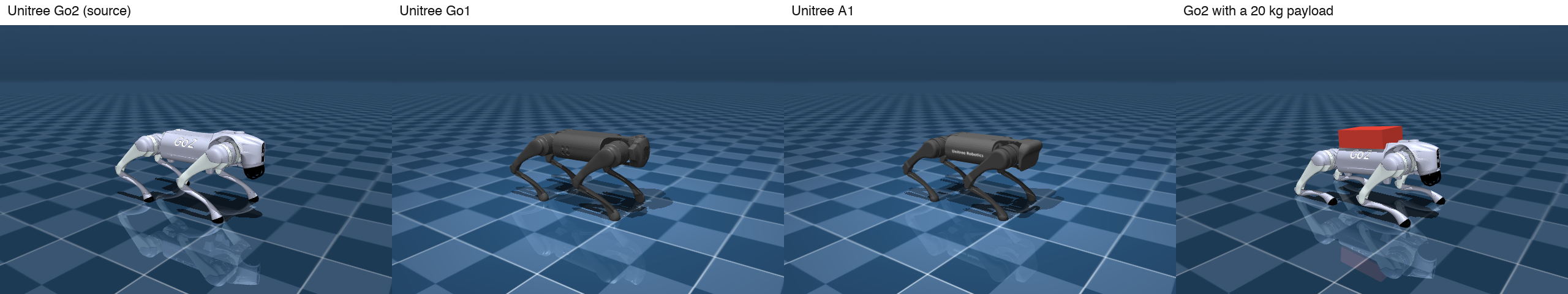}
\caption{The source robot and three of the eight targets, as simulated (MuJoCo Menagerie models). The source policy is trained on the Unitree Go2 only.}
\label{fig:robots}
\end{figure}

\paragraph{Source.} A Unitree Go2 walking forward at 1\,m/s under PD position control, simulated in MuJoCo (Appendix~\ref{app:task}). The source policy, world model and critic come from one run of our small-scale SuperMimic loop, \srcsteps{} simulator steps; the policy scores \srcret{} per 20\,s episode on the Go2 (standing still scores about 500).

\paragraph{Targets.} Eight target robots in three groups (Figure~\ref{fig:robots}, spec sheets in Appendix~\ref{app:morph}).
\begin{itemize}
\item \emph{Interface changes.} \textbf{Go1} and \textbf{A1}: two other Unitree quadrupeds, whose model files list the legs in a different order (FR, FL, RR, RL instead of FL, FR, RL, RR) and which differ from the Go2 in mass (12.7 and 12.5\,kg against 15.2\,kg), joint ranges, joint damping and motor torque limits, the A1 also in leg length; the spec sheet states the joint order. \textbf{Miswired}: a Go2 on which the motor cables of two legs are swapped and one hip motor is mounted reversed; the spec sheet says only that a wiring fault is suspected.
\item \emph{Dynamics changes.} \textbf{+20\,kg}: a Go2 carrying a 20\,kg payload, more than its own mass of 15\,kg. \textbf{Soft gains}: the proportional gain of all joints halved. \textbf{Weak leg}: the three motors of the rear-left leg limited to 5\% of their torque.
\item \emph{Both.} \textbf{Go1 + soft}: the Go1 with halved gains. \textbf{Miswired + soft}: the miswired Go2 with halved gains.
\end{itemize}
The source policy fails on all eight: it falls after one to seven seconds (zero-shot row of Table~\ref{tab:main}). For orientation the table also gives the return of the source policy after the \emph{true} interface mapping has been applied by hand. This row uses ground truth that no method has; it shows that the interface targets are solved by the right relabelling alone, and that for the mixed targets the relabelling is necessary but not sufficient.

\paragraph{Budget and protocol.} Every method gets \budgetk{,}000 simulator steps on the target, ten minutes of robot time. A method's \emph{deployed policy} at a given moment is the policy it would hand over if stopped then: for \method{} the incumbent, for the baselines their current policy. We report the return of the deployed policy over 16 evaluation episodes from start states that no method sees during adaptation; these evaluations are bookkeeping and are not charged. Everything a method does itself in the simulator is charged, including all of \method's test episodes. The baselines are not charged for any model selection: their curves are the uncharged evaluations of their current policy. Each (target, method) pair is run with three seeds; the seed changes the start states, the exploration noise and, for methods with agents, the LLM samples. Seeds used during development are not among them, with one exception that concerns \method{} itself: after the first complete grid we changed one rule of the method and reran it with the same seeds. Appendix~\ref{app:v1} gives the reason and the results of the first version. Two further sets of runs were added after the planned grid, both to test a suggestion that the ablation table made, and both are marked where they are used (\S\ref{sec:exp:ablation}): one variant on four more targets with the same seeds, and \method{} and that variant on one target with five fresh seeds. Finally, after the analysis was written, the whole main comparison was run again on three fresh seeds as a replication with reading rules fixed in advance (Appendix~\ref{app:rep}); the tables of this section are the ones of the original seeds. The source policy is the same in all runs.

\paragraph{Methods.}
\begin{itemize}
\item \textbf{\method} as in \S\ref{sec:method}, with $K{=}12$ candidates per round, at most $m{=}3$ simulator tests per round, and \llmname{} for all four agents.
\item \textbf{Agents + simulator}: the same agents, edit language, simulator test and acceptance rule, but no world model: no interface check, no imagined scores, no gradient report, no \texttt{grad\_step}, no gradient loop. The modify agent writes exactly the three programs that are tested. There is no probe either: the diagnostics the agents see, including the actuation-response table, are computed from the test episodes themselves. This is our implementation of the agents-edit-weights recipe; it shares every line of agent code with \method.
\item \textbf{SuperMimic loop, fine-tune}: the SuperMimic loop on the target, started from the source policy, world model and critic, with the configuration used inside \method's chunks (1024 steps per iteration, policy learning rate $10^{-4}$) but without guard: no simulator test, no incumbent.
\item \textbf{SuperMimic loop, scratch}: the same loop from random initialisation with the hyper-parameters of source training.
\item \textbf{CMA-ES}~\citep{hansen2001cma,ros2008sepcma}: separable CMA-ES on the last layer of the source policy (3084 parameters), population 8, one 8\,s trial per individual.
\item \textbf{\method{} without agents}: the guarded gradient loop alone, started from the source policy. There are no agent rounds and therefore no interface check. This is the second half of the method on its own, as agents + simulator is the first.
\item \textbf{Random edits + world model}: \method{} with the four agents replaced by a generator of random programs in the same edit language (including \texttt{grad\_step} and the structural operations); everything else is unchanged. It measures what the agents contribute beyond the machinery around them.
\end{itemize}

\subsection{Main results}
\label{sec:exp:main}

\begin{table}[t]
\centering
\footnotesize
\setlength{\tabcolsep}{4.2pt}
\caption{Return of the deployed policy after the full budget of \budgetk{,}000 simulator steps (mean $\pm$ standard deviation over three seeds; 16 evaluation episodes each; the source policy scores \srcret{} on the source robot, standing still about 500). The last column is the mean over targets as a percentage of the source return. $^\dagger$Uses the ground-truth interface mapping, which no method is given.}
\label{tab:main}
\resizebox{\textwidth}{!}{\begin{tabular}{lrrrrrrrrr}
\toprule
 & \multicolumn{3}{c}{interface} & \multicolumn{3}{c}{dynamics} & \multicolumn{2}{c}{both} &  \\
\cmidrule(lr){2-4}\cmidrule(lr){5-7}\cmidrule(lr){8-9}
 & Go1 & A1 & Miswired & $+$20 kg & Soft gains & Weak leg & Go1 $+$ soft & Miswired $+$ soft & \% src \\
\midrule
\textcolor{black!55}{Zero-shot (no adaptation)} & \textcolor{black!55}{45} & \textcolor{black!55}{8} & \textcolor{black!55}{20} & \textcolor{black!55}{39} & \textcolor{black!55}{25} & \textcolor{black!55}{10} & \textcolor{black!55}{91} & \textcolor{black!55}{73} & \textcolor{black!55}{3\%} \\
\textcolor{black!55}{True interface by hand$^\dagger$} & \textcolor{black!55}{1419} & \textcolor{black!55}{1340} & \textcolor{black!55}{1430} & \textcolor{black!55}{39} & \textcolor{black!55}{25} & \textcolor{black!55}{10} & \textcolor{black!55}{31} & \textcolor{black!55}{25} & \textcolor{black!55}{38\%} \\
\midrule
WorldEdit (ours) & \textbf{1419 $\pm$ 0} & 1395 $\pm$ 7 & \textbf{1430 $\pm$ 0} & 1303 $\pm$ 73 & 1164 $\pm$ 91 & 1320 $\pm$ 64 & \textbf{1290 $\pm$ 13} & 378 $\pm$ 16 & 85\% \\
\midrule
Agents + simulator & \textbf{1419 $\pm$ 0} & 1404 $\pm$ 10 & \textbf{1430 $\pm$ 0} & 192 $\pm$ 140 & 159 $\pm$ 16 & 145 $\pm$ 146 & 179 $\pm$ 124 & 236 $\pm$ 77 & 45\% \\
SuperMimic loop, fine-tune & 1362 $\pm$ 43 & \textbf{1413 $\pm$ 3} & 1075 $\pm$ 113 & 1117 $\pm$ 121 & 410 $\pm$ 250 & 949 $\pm$ 272 & 145 $\pm$ 115 & 161 $\pm$ 153 & 58\% \\
SuperMimic loop, scratch & 1390 $\pm$ 11 & 1362 $\pm$ 28 & 1369 $\pm$ 17 & 1238 $\pm$ 68 & \textbf{1206 $\pm$ 32} & 1306 $\pm$ 43 & 1267 $\pm$ 30 & \textbf{1123 $\pm$ 43} & 90\% \\
CMA-ES, last layer & 464 $\pm$ 132 & 710 $\pm$ 63 & 430 $\pm$ 102 & 969 $\pm$ 494 & 533 $\pm$ 177 & 1092 $\pm$ 125 & 331 $\pm$ 96 & 389 $\pm$ 3 & 43\% \\
Random edits + world model & 1394 $\pm$ 6 & 1282 $\pm$ 110 & 912 $\pm$ 638 & \textbf{1360 $\pm$ 5} & 659 $\pm$ 444 & \textbf{1382 $\pm$ 13} & 286 $\pm$ 98 & 439 $\pm$ 208 & 67\% \\
WorldEdit w/o agents (guarded loop only) & 1401 $\pm$ 3 & 1394 $\pm$ 6 & 829 $\pm$ 378 & 1312 $\pm$ 18 & 840 $\pm$ 154 & 1235 $\pm$ 116 & 424 $\pm$ 119 & 301 $\pm$ 47 & 68\% \\
\bottomrule
\end{tabular}
}
\end{table}

\begin{table}[t]
\centering
\footnotesize
\setlength{\tabcolsep}{4.2pt}
\caption{Return of the deployed policy after \earlyk{,}000 simulator steps, a third of the budget.}
\label{tab:early}
\resizebox{\textwidth}{!}{\begin{tabular}{lrrrrrrrrr}
\toprule
 & \multicolumn{3}{c}{interface} & \multicolumn{3}{c}{dynamics} & \multicolumn{2}{c}{both} &  \\
\cmidrule(lr){2-4}\cmidrule(lr){5-7}\cmidrule(lr){8-9}
 & Go1 & A1 & Miswired & $+$20 kg & Soft gains & Weak leg & Go1 $+$ soft & Miswired $+$ soft & \% src \\
\midrule
WorldEdit (ours) & \textbf{1419 $\pm$ 0} & 1346 $\pm$ 9 & \textbf{1430 $\pm$ 0} & 664 $\pm$ 267 & 551 $\pm$ 412 & 1207 $\pm$ 113 & \textbf{1199 $\pm$ 21} & 172 $\pm$ 63 & 70\% \\
\midrule
Agents + simulator & \textbf{1419 $\pm$ 0} & \textbf{1365 $\pm$ 25} & \textbf{1430 $\pm$ 0} & 244 $\pm$ 153 & 159 $\pm$ 20 & 145 $\pm$ 146 & 178 $\pm$ 122 & 235 $\pm$ 77 & 45\% \\
SuperMimic loop, fine-tune & 1245 $\pm$ 182 & 1333 $\pm$ 24 & 146 $\pm$ 33 & 619 $\pm$ 419 & 105 $\pm$ 121 & 1265 $\pm$ 71 & 340 $\pm$ 19 & 77 $\pm$ 65 & 45\% \\
SuperMimic loop, scratch & 1145 $\pm$ 104 & 520 $\pm$ 434 & 1041 $\pm$ 136 & 51 $\pm$ 18 & 225 $\pm$ 163 & 50 $\pm$ 46 & 84 $\pm$ 46 & \textbf{384 $\pm$ 25} & 31\% \\
CMA-ES, last layer & 463 $\pm$ 127 & 321 $\pm$ 85 & 356 $\pm$ 49 & 631 $\pm$ 486 & 306 $\pm$ 10 & 634 $\pm$ 313 & 362 $\pm$ 7 & 374 $\pm$ 15 & 30\% \\
Random edits + world model & 1309 $\pm$ 26 & 280 $\pm$ 176 & 366 $\pm$ 457 & \textbf{1344 $\pm$ 24} & \textbf{559 $\pm$ 385} & \textbf{1361 $\pm$ 27} & 175 $\pm$ 153 & 286 $\pm$ 52 & 50\% \\
WorldEdit w/o agents (guarded loop only) & 1329 $\pm$ 16 & 1002 $\pm$ 218 & 71 $\pm$ 83 & 1116 $\pm$ 196 & 508 $\pm$ 326 & 1147 $\pm$ 157 & 150 $\pm$ 102 & 197 $\pm$ 114 & 48\% \\
\bottomrule
\end{tabular}
}
\end{table}

\begin{table}[t]
\centering
\footnotesize
\setlength{\tabcolsep}{4.2pt}
\caption{Simulator steps until the deployed policy reaches 80\% and 90\% of the source return, mean over the seeds that reached it within the budget; ``$(k/3)$'' marks cells where only $k$ of three seeds did, and a dash that none did.}
\label{tab:steps}
\resizebox{\textwidth}{!}{\begin{tabular}{lrrrrrrrr}
\toprule
 & \multicolumn{3}{c}{interface} & \multicolumn{3}{c}{dynamics} & \multicolumn{2}{c}{both} \\
\cmidrule(lr){2-4}\cmidrule(lr){5-7}\cmidrule(lr){8-9}
 & Go1 & A1 & Miswired & $+$20 kg & Soft gains & Weak leg & Go1 $+$ soft & Miswired $+$ soft \\
\midrule
\multicolumn{9}{l}{\emph{Simulator steps to 80\% of the source return (1144)}} \\
WorldEdit (ours) & 3.7k & 4.2k & 3.7k & 14.9k & 17.9k (2/3) & 9.1k & 7.5k & \,---\, \\
Agents + simulator & 2.1k & 4.9k & 4.0k & \,---\, & \,---\, & \,---\, & \,---\, & \,---\, \\
SuperMimic loop, fine-tune & 7.2k & 5.5k & 27.6k (2/3) & 8.2k & \,---\, & 6.5k & \,---\, & \,---\, \\
SuperMimic loop, scratch & 9.2k & 12.3k & 10.2k & 21.2k & 22.9k & 15.0k & 15.7k & 27.6k (1/3) \\
CMA-ES, last layer & \,---\, & \,---\, & \,---\, & 6.5k (2/3) & \,---\, & 19.8k & \,---\, & \,---\, \\
Random edits + world model & 7.4k & 21.8k (2/3) & 17.0k (2/3) & 6.3k & 26.3k (1/3) & 7.0k & \,---\, & \,---\, \\
WorldEdit w/o agents (guarded loop only) & 6.7k & 12.4k & 29.5k (1/3) & 12.7k & \,---\, & 7.6k (2/3) & \,---\, & \,---\, \\
\midrule
\multicolumn{9}{l}{\emph{Simulator steps to 90\% of the source return (1287)}} \\
WorldEdit (ours) & 3.7k & 4.2k & 3.7k & 16.1k (2/3) & \,---\, & 9.1k (2/3) & 26.9k (2/3) & \,---\, \\
Agents + simulator & 2.1k & 4.9k & 4.0k & \,---\, & \,---\, & \,---\, & \,---\, & \,---\, \\
SuperMimic loop, fine-tune & 10.2k & 8.9k & \,---\, & 2.0k (2/3) & \,---\, & 5.6k (2/3) & \,---\, & \,---\, \\
SuperMimic loop, scratch & 11.6k & 15.4k & 15.0k & 24.6k (1/3) & \,---\, & 26.3k & 28.7k (2/3) & \,---\, \\
CMA-ES, last layer & \,---\, & \,---\, & \,---\, & 10.2k (2/3) & \,---\, & \,---\, & \,---\, & \,---\, \\
Random edits + world model & 9.1k & 25.4k (2/3) & 17.0k (2/3) & 6.3k & \,---\, & 7.0k & \,---\, & \,---\, \\
WorldEdit w/o agents (guarded loop only) & 8.0k & 13.7k & \,---\, & 24.1k & \,---\, & 12.8k (1/3) & \,---\, & \,---\, \\
\bottomrule
\end{tabular}
}
\end{table}

\begin{figure}[t]
\centering
\includegraphics[width=\textwidth]{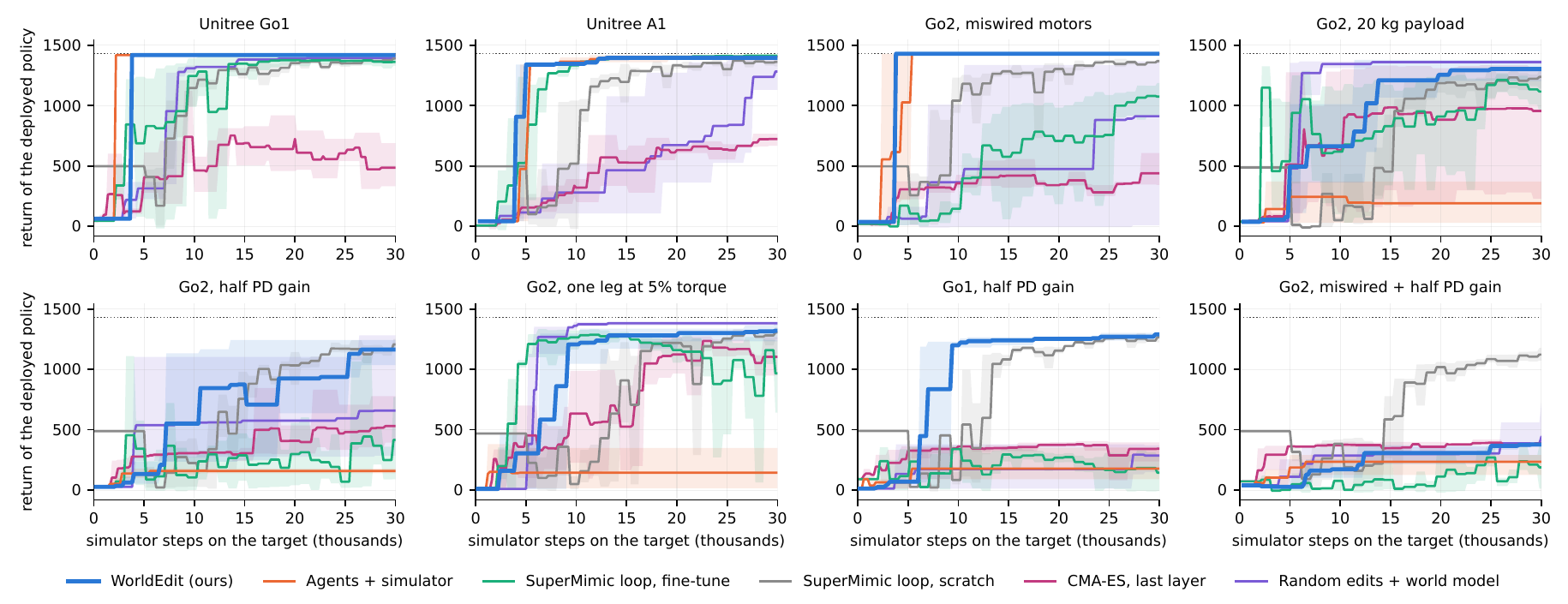}
\caption{Return of the deployed policy against simulator steps on the target. Lines are means over three seeds, bands the range over seeds. The dotted line is the source policy on the source robot.}
\label{fig:curves}
\end{figure}

Table~\ref{tab:main} gives the return after the full budget, Table~\ref{tab:early} the return after a third of it, Table~\ref{tab:steps} the simulator steps a method needs to reach 80\% and 90\% of the source return, and Figure~\ref{fig:curves} the complete curves.

\paragraph{Interface targets.} Both methods with agents solve the Go1, the A1 and the miswired Go2, to at least 97\% of the source return, and both do it within the first few thousand steps: \method{} reaches 90\% after \StepsNinety{full}{go1}, \StepsNinety{full}{a1} and \StepsNinety{full}{miswired} steps, agents + simulator after \StepsNinety{agentmimic}{go1}, \StepsNinety{agentmimic}{a1} and \StepsNinety{agentmimic}{miswired}. On the Go1 the spec sheet states the joint order, the agents write the right permutation without any model, and \method{} is slower by the cost of its probe. On the miswired Go2 the spec sheet does not say what is wrong. \method{} adopts the right wiring in its first round in every run (\LLMCalls{full}{miswired} LLM calls per run), the agents without a model need a second round (\LLMCalls{agentmimic}{miswired} calls) and about as many steps. The gradient loops also reach 90\% on the Go1 and the A1, since a policy can relearn which output drives which joint, but they need between 9k and 16k steps for it. On the miswired robot, fine-tuning the source policy ends lower than training from scratch (\Ret{supermimic_ft}{miswired} against \Ret{supermimic_scratch}{miswired}).

\paragraph{Dynamics targets.} The agents without a model fail on all three (\Ret{agentmimic}{payload}, \Ret{agentmimic}{softgain} and \Ret{agentmimic}{weakleg}): none of the gain and offset programs they tried makes the robot walk with the payload, the soft gains or the weak leg. \method{} reaches \Ret{full}{payload}, \Ret{full}{softgain} and \Ret{full}{weakleg}, between 81\% and 92\% of the source return. Training from scratch ends at the same level and gets there later: it passes 80\% after \StepsEighty{supermimic_scratch}{payload}, \StepsEighty{supermimic_scratch}{softgain} and \StepsEighty{supermimic_scratch}{weakleg} steps, \method{} after \StepsEighty{full}{payload}, \StepsEighty{full}{softgain} and \StepsEighty{full}{weakleg}. Two other rows of this group need a comment. The unguarded fine-tuning loop is sometimes the fastest method of all; on the payload robot two of its three runs pass 90\% within about 2{,}000 steps (Table~\ref{tab:steps}). It then loses what it found: its returns at the end are \Ret{supermimic_ft}{payload}, \Ret{supermimic_ft}{softgain} and \Ret{supermimic_ft}{weakleg}. This is the oscillation the guard of \S\ref{sec:method:loop} is there to stop. And the control that replaces the agents by random programs is \emph{better} than \method{} on the payload and on the weak leg: it ends at \Ret{random_edit}{payload} and \Ret{random_edit}{weakleg} and reaches 90\% after \StepsNinety{random_edit}{payload} and \StepsNinety{random_edit}{weakleg} steps. On these two targets the agents are not what makes \method{} work; \S\ref{sec:exp:ablation} shows what is.

\paragraph{Mixed targets.} On Go1\,$+$\,soft both halves are needed, and only \method{} and training from scratch succeed: \method{} ends at \Ret{full}{go1_soft} and passes 80\% after \StepsEighty{full}{go1_soft} steps, training from scratch ends at \Ret{supermimic_scratch}{go1_soft} and passes 80\% after \StepsEighty{supermimic_scratch}{go1_soft}. Agents + simulator, fine-tuning, CMA-ES and random edits all stay below 350. On Miswired\,$+$\,soft \method{} fails. It ends at \Ret{full}{miswired_soft}, with a robot that stays up for nearly the whole episode and does not walk, while training from scratch reaches \Ret{supermimic_scratch}{miswired_soft}. No method that starts from the source policy gets above \Ret{random_edit}{miswired_soft} on this target. \S\ref{sec:exp:inside} looks at the failure.

\paragraph{What transfer buys is time.} After \earlyk{,}000 steps the deployed policy of \method{} averages \NormEarly{full}\% of the source return over the eight targets. The next best method averages \NormEarly{random_edit}\% (random edits with the same machinery), agents + simulator and the fine-tuning loop \NormEarly{agentmimic}\% each, training from scratch \NormEarly{supermimic_scratch}\%. After the full budget the order is different: training from scratch averages \NormMean{supermimic_scratch}\% and \method{} \NormMean{full}\%. On seven targets the two are within five percent of the source return of each other, with \method{} ahead on six; the eighth is Miswired\,$+$\,soft. A walking policy for this task can be relearned from nothing in ten minutes of robot time, so the final return is not where a transfer method can win here. It can win in how soon the robot walks: on the seven targets where \method{} reaches 80\% of the source return, it needs between a third and four fifths of the steps that training from scratch needs (Table~\ref{tab:steps}; on Soft gains in two of three runs). CMA-ES on the last layer, the only method here that uses neither a model nor agents, does not produce a walking policy within the budget on most targets.

\paragraph{Replication on fresh seeds.} After this analysis was written we ran the seven methods on all eight targets once more with three seeds that nothing had used (\Rep{n}{runs} runs), having first written down five of the claims above and a rule for reading each (Appendix~\ref{app:rep}). All five are replicated. After \earlyk{,}000 steps \method{} averages \Rep{earlynew}{full}\% on the fresh seeds against \Rep{early}{bestother}\% for the next method; after the full budget training from scratch is again ahead (\Rep{finalnew}{supermimic_scratch}\% against \Rep{finalnew}{full}\%); the interface check adopts the true mapping in the first round in all \Rep{iface}{runs} fresh runs with an interface change and nothing in the \Rep{iface}{dynruns} without one; agents alone and the loop alone fail where they failed before; and random programs again match \method{} on the dynamics-only targets. Over all six seeds the two headline numbers are \Rep{earlyall}{full}\% after \earlyk{,}000 steps and \Rep{finalall}{full}\% after the budget.

\subsection{Ablations and controls}
\label{sec:exp:ablation}
We ask what each half of \method{} contributes, and what each of the smaller mechanisms contributes. For the first question we remove a half, or replace it by a control, on all eight targets; these are the rows ``Agents + simulator'', ``\method{} w/o agents'' and ``Random edits + world model'' of Tables~\ref{tab:main}--\ref{tab:steps}. For the second we switch off one mechanism at a time on four targets: Miswired, the payload and the two mixed targets (Table~\ref{tab:abl}).

\begin{table}[t]
\centering
\footnotesize
\setlength{\tabcolsep}{4pt}
\caption{Variants of \method{} on the four ablation targets: return of the deployed policy after \earlyk{,}000 steps and after the full budget (mean $\pm$ standard deviation over three seeds). The first row is \method{} itself, the next two remove or replace the agents, and the rest switch off one mechanism each. On Miswired\,$+$\,soft a run either walks or stands and three seeds do not separate the variants; that column and the means are dominated by it (see the text and the test on fresh seeds).}
\label{tab:abl}
\resizebox{\textwidth}{!}{\begin{tabular}{lrrrrrrrrrr}
\toprule
 & \multicolumn{2}{c}{Miswired} & \multicolumn{2}{c}{$+$20 kg} & \multicolumn{2}{c}{Go1 $+$ soft} & \multicolumn{2}{c}{Miswired $+$ soft} & \multicolumn{2}{c}{mean, \% src} \\
\cmidrule(lr){2-3}\cmidrule(lr){4-5}\cmidrule(lr){6-7}\cmidrule(lr){8-9}\cmidrule(lr){10-11}
 & 10k & 30k & 10k & 30k & 10k & 30k & 10k & 30k & 10k & 30k \\
\midrule
\method & 1430 $\pm$ 0 & 1430 $\pm$ 0 & 664 $\pm$ 267 & 1303 $\pm$ 73 & 1199 $\pm$ 21 & 1290 $\pm$ 13 & 172 $\pm$ 63 & 378 $\pm$ 16 & 61\% & 77\% \\
\midrule
without agents (guarded loop only) & 71 $\pm$ 83 & 829 $\pm$ 378 & 1116 $\pm$ 196 & 1312 $\pm$ 18 & 150 $\pm$ 102 & 424 $\pm$ 119 & 197 $\pm$ 114 & 301 $\pm$ 47 & 27\% & 50\% \\
agents replaced by random programs & 366 $\pm$ 457 & 912 $\pm$ 638 & 1344 $\pm$ 24 & 1360 $\pm$ 5 & 175 $\pm$ 153 & 286 $\pm$ 98 & 286 $\pm$ 52 & 439 $\pm$ 208 & 38\% & 52\% \\
\midrule
without the gradient loop & 1430 $\pm$ 0 & 1430 $\pm$ 0 & 838 $\pm$ 116 & 1369 $\pm$ 19 & 1243 $\pm$ 18 & 1326 $\pm$ 5 & 182 $\pm$ 113 & 198 $\pm$ 123 & 65\% & 76\% \\
without the interface check & 1422 $\pm$ 6 & 1422 $\pm$ 6 & 1132 $\pm$ 285 & 1332 $\pm$ 46 & 170 $\pm$ 112 & 332 $\pm$ 14 & 264 $\pm$ 95 & 335 $\pm$ 36 & 52\% & 60\% \\
first version (hypothesis relabels model only) & 1426 $\pm$ 1 & 1426 $\pm$ 1 & 1057 $\pm$ 385 & 1346 $\pm$ 15 & 655 $\pm$ 490 & 1259 $\pm$ 25 & 206 $\pm$ 119 & 313 $\pm$ 21 & 58\% & 76\% \\
without screening in imagination & 1430 $\pm$ 0 & 1430 $\pm$ 0 & 1204 $\pm$ 31 & 1305 $\pm$ 45 & 981 $\pm$ 80 & 1167 $\pm$ 65 & 364 $\pm$ 381 & 1205 $\pm$ 52 & 70\% & 89\% \\
without the hedge slot & 1430 $\pm$ 0 & 1430 $\pm$ 0 & 1291 $\pm$ 47 & 1354 $\pm$ 21 & 1215 $\pm$ 47 & 1280 $\pm$ 63 & 158 $\pm$ 18 & 608 $\pm$ 346 & 72\% & 82\% \\
without the gradient tool & 1430 $\pm$ 0 & 1430 $\pm$ 0 & 1268 $\pm$ 71 & 1311 $\pm$ 22 & 771 $\pm$ 444 & 1195 $\pm$ 32 & 449 $\pm$ 313 & 737 $\pm$ 316 & 69\% & 82\% \\
without the edit replay & 1430 $\pm$ 0 & 1430 $\pm$ 0 & 1244 $\pm$ 34 & 1328 $\pm$ 30 & 1213 $\pm$ 13 & 1315 $\pm$ 14 & 194 $\pm$ 37 & 584 $\pm$ 420 & 71\% & 81\% \\
\bottomrule
\end{tabular}
}
\end{table}

\paragraph{The gradient loop without agents.}
Started from the source policy with the source model and critic and kept under the same guard, the loop ends at \NormMean{no_agents}\% of the source return on average; \method{} ends at \NormMean{full}\%. On the Go1, the A1 and the payload it does not need the agents: it ends within 20 of \method{} on all three, and on the weak leg the difference (\Ret{no_agents}{weakleg} against \Ret{full}{weakleg}) is inside the spread over seeds. The loop relearns the left--right exchange of the Go1 and the A1 by gradient. It pays for this in steps: it reaches 80\% of the source return after \StepsEighty{no_agents}{go1} and \StepsEighty{no_agents}{a1} steps, \method{} after \StepsEighty{full}{go1} and \StepsEighty{full}{a1}. For the wiring fault the budget is not enough (\Ret{no_agents}{miswired}; one of three runs passes 80\%), and on the mixed targets the loop stays at \Ret{no_agents}{go1_soft} and \Ret{no_agents}{miswired_soft}. On Soft gains, where there is no interface to find, the agents still help: \Ret{full}{softgain} with them and \Ret{no_agents}{softgain} without, lower for each of the three seeds.

\paragraph{Random programs in place of the agents.}
This control keeps the world model, the screening, the simulator test and the gradient loop, and replaces the four agents by a generator that draws one to three random operations per program: gains, offsets, noise, single swaps and sign flips, and \texttt{grad\_step} with random layers, step sizes and counts. It ends at \NormMean{random_edit}\% on average (\NormEarly{random_edit}\% after \earlyk{,}000 steps), which is the level of the loop without agents, and it separates the targets cleanly.

Where the interface changed, random programs are no substitute. A permutation of twelve joints is not found by drawing single swaps, and the control never adopted a correct hypothesis. On the Go1 it gets there as the loop without agents does, by relearning the interface with gradients, and on the A1 more slowly: only two of its three runs pass 80\% of the source return within the budget. On the wiring fault two of its runs adopt a wrong hypothesis that passes the interface check narrowly (\S\ref{sec:exp:inside}), and one of the three ends at a return of 10. On the mixed targets it ends at \Ret{random_edit}{go1_soft} and \Ret{random_edit}{miswired_soft}.

Where only the dynamics changed, random programs are as good as the agents or better. On the payload and the weak leg the control ends at \Ret{random_edit}{payload} and \Ret{random_edit}{weakleg}, \method{} at \Ret{full}{payload} and \Ret{full}{weakleg}, and the control passes 90\% of the source return after \StepsNinety{random_edit}{payload} and \StepsNinety{random_edit}{weakleg} steps in all three runs. The logs show what it found. In one run per target a single operation, five \texttt{grad\_step} iterations on the two hidden layers, each moving them by 3.5\% of their norm, lifted the policy from below 50 to 1367 on the payload, to 1353 on the weak leg and to 1103 on Soft gains. The model had been fine-tuned on nothing but the twenty-second probe. The agents had the same operation at their disposal and used it timidly: of the \Tot{gs_agent} \texttt{grad\_step} operations they wrote on the three dynamics targets, \Tot{gs_agent_out} touch the output layer only, with steps of at most 3\%. The random generator aimed \Tot{gs_rand_hidden} of its \Tot{gs_rand} at a hidden layer. On Soft gains the control is the worse of the two (\Ret{random_edit}{softgain} against \Ret{full}{softgain}; two of its three runs stay below 420).

We read the two halves of this control together. The agents earn their place by naming the interface. For changes of dynamics, what works is a bold step along the model's gradient, and a random generator proposes bold steps more readily than our agents did. We did not rerun \method{} with agents instructed to be bolder; that would have been a second change made after looking at the reported seeds.

\paragraph{The mechanisms, one at a time.}
Table~\ref{tab:abl} needs a warning before it is read. On Miswired\,$+$\,soft the outcome of a run is bimodal: the robot either walks (a return above 1000) or stands (250 to 400), and which of the two happens differs between seeds of the same variant. The two columns for that target, and the means in the last two columns, are therefore dominated by chance; we return to them below. On the other three targets the picture is clear, and we go through it mechanism by mechanism.

\emph{The interface check is necessary where an interface change meets a change of dynamics.} Without it Go1\,$+$\,soft ends at \Ret{no_iface}{go1_soft} (\Seeds{no_iface}{go1_soft} in the three runs) instead of \Ret{full}{go1_soft}. The agents still propose the right permutation, but a relabelled policy that falls cannot pass the simulator test, and model and critic are never relabelled. On Miswired alone the check is a convenience: without it the relabelled policy passes the simulator test on its return, 2{,}000 to 3{,}000 steps later.

\emph{The gradient loop is not necessary on the targets where we removed it.} Without the loop, agents that have \texttt{grad\_step} end at \Ret{no_finish}{payload} on the payload and at \Ret{no_finish}{go1_soft} on Go1\,$+$\,soft. This is as high as with the loop or higher; on Go1\,$+$\,soft every run without the loop (\Seeds{no_finish}{go1_soft}) ends above every run with it (\Seeds{full}{go1_soft}). The price is more agent rounds: \CallsRange{no_finish}{go1_soft} LLM calls per run instead of \CallsRange{full}{go1_soft}. On these targets the gradient of the model reaches the policy through the agents' \texttt{grad\_step} as well as through the loop, and the loop saves LLM calls more than it adds capability. On Miswired\,$+$\,soft the variant without the loop has the lowest return in the table (\Ret{no_finish}{miswired_soft}).

\emph{The gradient tool helps on Go1\,$+$\,soft.} Without \texttt{grad\_step} and the gradient report, Go1\,$+$\,soft ends at \Ret{no_grad}{go1_soft}, every run below every run of \method. On Miswired and on the payload it makes no difference.

\emph{The hedge slot and the edit replay have no measurable effect.} Without either, the first three targets end within 30 of \method{} or above it. In the runs of \method{} the hedge slot never produced an incumbent by itself (\S\ref{sec:exp:inside}).

\emph{Screening in imagination helps on Go1\,$+$\,soft.} The variant that tests the agents' own first three programs, instead of the three that the model ranks highest, ends lower there in every run (\Ret{no_screen}{go1_soft} against \Ret{full}{go1_soft}). On Miswired and the payload it ends where \method{} ends. Because of what follows below we also ran this variant on the four remaining targets, after the grid and with the same seeds. It matches \method{} on the Go1, the A1 and the weak leg (\Ret{no_screen}{go1}, \Ret{no_screen}{a1} and \Ret{no_screen}{weakleg}) and is lower on Soft gains (\Ret{no_screen}{softgain} against \Ret{full}{softgain}; one of its runs ends at 371). Over the seven targets other than Miswired\,$+$\,soft it averages \NormSeven{no_screen}\% of the source return and \method{} \NormSeven{full}\%.

A caution about the column for \earlyk{,}000 steps on the payload. No interface hypothesis is adopted on this target, so \method, its first version and the variant without the interface check execute the same code there, and they stand at \RetEarly{full}{payload}, \RetEarly{iface_wm_only}{payload} and \RetEarly{no_iface}{payload}. Run-to-run variation, which includes the sampling of the language model, is of that size, and differences between variants in this column mean nothing.

\paragraph{Miswired\,$+$\,soft: a suggestion from the table, tested on fresh seeds.}
On the three reported seeds \method{} stands in all three runs on this target (\Seeds{full}{miswired_soft}), and the variant without screening walks in all three (\Seeds{no_screen}{miswired_soft}), higher than training from scratch. The variants without the hedge, the gradient tool or the edit replay walk in one run of three each. Read at face value, the table says that \method{} as designed is the worst of its own variants here, and that screening by imagined return is the cause of the failure; the model's ranking is indeed inverted on this target (\S\ref{sec:exp:inside}).

We did not want to believe this from three runs of a bimodal outcome, so we tested it. Before starting any further run we wrote down (in a note that is released with the results) the hypothesis (screening causes the failure), the test (\method{} with and without screening on five fresh seeds, \FUseeds, which neither development nor the reported experiments had used, with no change to any code) and the reading: supported if the variant without screening walks in at least four of the five and \method{} in at most one, refuted if the two walk in the same number of runs give or take one. The result: \method{} ends at \FUfull{} and walks in \FUfullwalk{} of \FUn; without screening the runs end at \FUnoscreen{} and walk in \FUnoscreenwalk{} of \FUn. The hypothesis is \FUverdict. The three-of-three on the reported seeds was chance. Over all eight seeds \method{} walks in \FUfullwalkall{} run of \FUnall{} and the variant without screening in \FUnoscreenwalkall. The replication of Appendix~\ref{app:rep} later added three more seeds of \method{} on this target; none walks, which makes it \Rep{ms}{walksall} of \Rep{ms}{nall}.

What the runs on this target do support is weaker and concerns two ingredients. Counting every run we have, variants that have both an adopted hypothesis relabelling the policy and the gradient loop walk in \MSwalkWith{} of \MSnWith{} runs. Variants that lack one of the two (the first version, no interface check, no loop, no agents) walk in \MSwalkWithout{} of \MSnWithout. So the two ingredients look necessary on this target and are far from sufficient, and no single mechanism of Table~\ref{tab:abl} explains the difference between a run that walks and one that does not. For the same reason the last two columns of the table should not be used to rank the variants.

\subsection{Inside the runs}
\label{sec:exp:inside}

\begin{table}[t]
\centering
\scriptsize
\caption{One run of \method{} on Go1\,$+$\,soft (the seed with the median final return), from its own log. ``relabel'' stands for the two permutations of the adopted interface hypothesis and ``loop'' for the marker of the gradient loop. The incumbent column is the mean of the two test episodes.}
\label{tab:trace}
\begin{tabular}{@{}r@{\hspace{6pt}}p{2.75cm}@{\hspace{6pt}}>{\raggedright\arraybackslash}p{10.2cm}@{\hspace{6pt}}r@{}}
\toprule
steps & step & what happened & incumbent \\
\midrule
1,042 & zero-shot test & the unmodified source policy & 170 \\
2,578 & probe & 1024 noisy + 512 held-out transitions; 8-step error of the source model 3.50, after fine-tuning 0.48 & 170 \\
2,658 & interface check (round 0) & hypothesis [permute\_joint\_obs [3,4,5,0,1,2,9,10,11,6,7,8] + permute\_actions [3,4,5,0,1,2,9,10,11,6,7,8]]: error of the relabelled source model 1.46 (was 3.50); target model rebuilt, error 0.32. Policy relabelled too and tested: real 170 $\to$ 30 (incumbent whatever its return) & 30 \\
3,065 & agent round 0 & 12 programs written, 3 tested in the simulator (imagined / real: 857 / 30, 1041 / 66, 1030 / 94). Accepted: relabel + scale(out, rows 1,4,7,10, x1.3) + grad\_step(out, step 0.03, 4x) & 94 \\
5,244 & gradient loop, chunk 1 & imagined 279 $\to$ 660, real 107: not accepted, loop continues & 94 \\
5,327 & agent round 1 & 12 programs written (11 invalid), 1 tested in the simulator (imagined / real: 317 / 76). None accepted. Trust signal low: world model refit & 94 \\
9,375 & gradient loop, chunk 2 & imagined 352 $\to$ 869, real 1182: accepted & 1182 \\
13,375 & agent round 2 & 12 programs written, 3 tested in the simulator (imagined / real: 1076 / 1191, 1098 / 1201, 1092 / 1199). Accepted: relabel + scale(out, rows 1,4,7,10, x1.3) + grad\_step(out, step 0.03, 4x) + loop + scale(out, rows 0,3,6, x0.7) & 1201 \\
17,423 & gradient loop, chunk 3 & imagined 1081 $\to$ 1148, real 1238: accepted & 1238 \\
20,471 & gradient loop, chunk 4 & imagined 1156 $\to$ 1172, real 1239: not accepted, loop continues & 1238 \\
23,519 & gradient loop, chunk 5 & imagined 1168 $\to$ 1169, real 1209: not accepted, loop continues & 1238 \\
26,567 & gradient loop, chunk 6 & imagined 1158 $\to$ 1116, real 1137: not accepted, loop reset to the incumbent & 1238 \\
29,591 & gradient loop, chunk 7 & imagined 1143 $\to$ 1214, real 1297: accepted & 1297 \\
\midrule
29,591 & end & return of the deployed policy on 16 held-out start states: 1296 (zero-shot 91); 12 LLM calls & \\
\bottomrule
\end{tabular}

\end{table}

\begin{figure}[t]
\centering
\includegraphics[width=0.44\textwidth]{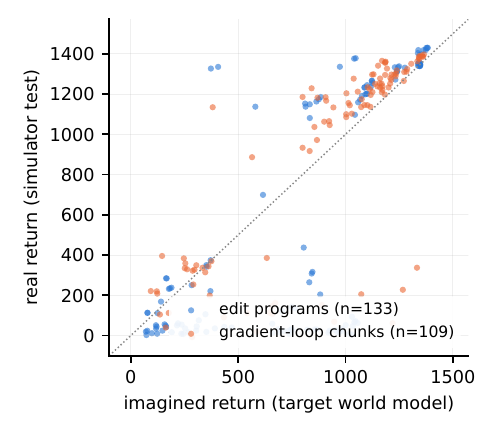}
\caption{Imagined return (in the target world model, before the test) against real return (two test episodes) for every policy that \method{} tested in the simulator, all targets and seeds.}
\label{fig:imagreal}
\end{figure}

\paragraph{The interface check.} In all \Tot{iface_runs} runs on the five targets with an interface change, the hypothesis that is adopted is exactly the true mapping, and it is adopted in the first round (\Tot{iface_true} of \Tot{iface_runs}; Table~\ref{tab:mech} in the appendix). In the \Tot{dyn_runs} runs on the three dynamics targets none is adopted (\Tot{dyn_adopted} of \Tot{dyn_runs}); the agents did not propose a structural operation there. The decision is not close. Relabelling the source model by the true mapping lowers its 8-step error on the held-out target transitions from \Mech{errid}{go1} to \Mech{errhyp}{go1} on the Go1 and from \Mech{errid}{miswired} to \Mech{errhyp}{miswired} on the miswired Go2, and what remains is in the range of the targets that differ from the source in dynamics only (\Mech{errid}{softgain} to \Mech{errid}{payload}). On the Go1 and the miswired Go2 the relabelled policy scores \Mech{polafter}{go1} and \Mech{polafter}{miswired} in its test, which ends the run after two test episodes; on the A1 it scores \Mech{polafter}{a1} and the remaining steps go into the last four percent.

The check is only as good as the hypotheses it is given, and its threshold can be passed by a wrong one. In the control that replaces the agents by random programs (\S\ref{sec:exp:ablation}), two of the three runs on the miswired Go2 adopted a single swap of two observation slots. This swap is not the true mapping. It makes one of the three exchanged pairs of joints line up, and it lowers the model's error to 0.80 and 0.79 of its value, which is just under the threshold of 0.8. One of these runs recovered through the gradient loop and the other ended at a return of 10. With the agents this did not happen: every hypothesis adopted in the runs of \method{} was the true mapping, which on this target lowers the error to \Mech{errratio}{miswired} of its value.

\paragraph{On a mixed target the return cannot see an interface fix.} On Go1\,$+$\,soft the relabelled policy scores \Mech{polafterlist}{go1_soft} in the three runs, where the unmodified policy had scored \Mech{polbefore}{go1_soft}: with the gains halved, the correctly relabelled policy falls as fast as the wrongly connected one, or faster. Judged by its return the fix is useless. Judged by the prediction error it is right, and every later gain in these runs is built on it (Table~\ref{tab:trace}): a program that adds gain compensation and a \texttt{grad\_step} lifts the return a little, the first or second chunk of the gradient loop then takes it above 1100, and agents and loop alternate from there. The first version of \method, which waited for the return to confirm an interface fix, is reported in Appendix~\ref{app:v1}.

\paragraph{The diagnosis.} The analysis agent's diagnosis in the first round of the run of Table~\ref{tab:trace}, unedited: ``The actuation table is nearly diagonal (slot i responds to channel i, positive), so the wiring and motor directions match the target's own interface order. The problem is the interface: the source policy reads and writes joints in the source order (FL, FR, RL, RR), while the target uses (FR, FL, RR, RL). The source's FL/FR and RL/RR blocks are swapped, so the policy drives the wrong legs. The gains are also halved (kp 25 vs 50), so the same error gives 0.5x torque. The thigh channels ch7 and ch10 respond at +1.7 to +2.1 and ch10 is 88\% saturated, which means the rear thighs are overloaded. [\dots]%
'' The actuation-response table is what lets the agent separate the two problems; on the miswired robot, where the spec sheet is silent, it is the only source of the hypothesis (a second example is in Appendix~\ref{app:more}).

\paragraph{Imagined against real.} Figure~\ref{fig:imagreal} plots the imagined return of every tested policy against its real return. Pooled over all targets the rank correlation is \imagrealrho{} ($n{=}\imagrealn$), but the pooled number flatters the model, because much of it is the difference between early and late policies of a run. Among the programs of the agent rounds alone, the correlation per target is \Mech{rho}{payload}, \Mech{rho}{softgain} and \Mech{rho}{weakleg} on the dynamics targets and \Mech{rho}{go1_soft} on Go1\,$+$\,soft, but \Mech{rho}{a1} on the A1, where the candidates differ by a few percent, and \Mech{rho}{miswired_soft} on Miswired\,$+$\,soft. The levels are unreliable early in a run: in the first round on the two mixed targets the model imagines returns between 700 and 1060 for programs that score below 100 in the simulator (Tables~\ref{tab:trace} and~\ref{tab:trace2}). The model of that round has been fine-tuned on twenty seconds of data, all of it produced by a policy connected to the wrong joints, and has never seen what soft gains do to a walking gait. So the model's ranking is useful on most targets and its numbers are not, which is why the simulator test stays the judge of everything except the interface.

\paragraph{Where incumbents come from.} Over all runs, \Tot{inc_iface} incumbents came from the interface check, \Tot{inc_wm} from a program in a simulator slot that the model's ranking assigned, \Tot{inc_both} from a slot that the ranking and the hedge would both have assigned, and \Tot{inc_hedge} from the hedge slot alone; \Tot{chunks_acc} of \Tot{chunks} chunks of the gradient loop were accepted. Of the \Tot{written} programs the modify agent wrote, \Tot{invalid} were invalid, eleven of them in a single round in which the agent tried to build on a loop policy that had not been accepted. The simulator test itself is only two episodes. Of the \Tot{inc_changes} steps at which the incumbent changed, \Tot{inc_drops} lowered the return on the held-out start states by more than 100 although the test episodes had improved (\DropCases); the next accepted chunk repaired it.

\paragraph{The failure on Miswired\,$+$\,soft.} After the relabelling, this target poses the same control problem as Soft gains: the miswiring is a permutation and a sign change of action channels, and the relabelled policy on the miswired robot is, output for output, the source policy on a correctly wired robot with soft gains. Yet \method{} ends at \Ret{full}{softgain} there and at \Ret{full}{miswired_soft} here. Table~\ref{tab:trace2} in the appendix shows a run. The relabelling is adopted; none of the first-round programs gets the robot to walk; the first chunks of the loop find a policy that stays upright; and from then on neither agents nor loop improve on it by the margin of the test. The robot has settled into standing, which is worth 250 to 400 on this target, and small steps from a standing policy do not lead to walking. On Soft gains, two of the three runs are above 1100 within 7{,}100 steps, one through a chunk of the loop and one through a \texttt{grad\_step} program.

Whether a run on this target settles into standing or finds walking first differs between seeds. On five further seeds \method{} walked in one run and came close in a second (\S\ref{sec:exp:ablation}). We do not know what tips a run one way or the other. One candidate was screening by imagined return, since the model's ranking is inverted on this target; a test on fresh seeds refuted it (\S\ref{sec:exp:ablation}). Another is the data the method starts from. On Soft gains the probe is collected by a policy that walks for a second before it falls, on Miswired\,$+$\,soft by a policy that is connected to the wrong joints, so the first model and the first diagnostics describe a behaviour that is discarded a moment later. Go1\,$+$\,soft shares this property and does not fail, so it can be at most part of the explanation, and we did not test it. Training from scratch is not affected by any of this and ends at \Seeds{supermimic_scratch}{miswired_soft} in its three runs.

\paragraph{Cost.} A run of \method{} makes between \LLMCalls{full}{go1} and \LLMCalls{full}{miswired_soft} LLM calls, with \Mech{tokin}{miswired} to \Mech{tokin}{miswired_soft} input tokens and \Mech{tokout}{miswired} to \Mech{tokout}{miswired_soft} output tokens in total, and takes three to six minutes of wall-clock time on the laptop while five other runs share it; the LLM calls account for \Mech{llmsec}{miswired} to \Mech{llmsec}{miswired_soft} seconds of that (Table~\ref{tab:cost} in the appendix). Agents + simulator uses fewer simulator steps and less wall-clock time, and as many LLM calls or more: where it fails, it keeps asking.

\section{A humanoid: does the method carry over?}
\label{sec:hum}

\begin{figure}[t]
\centering
\includegraphics[width=0.9\textwidth]{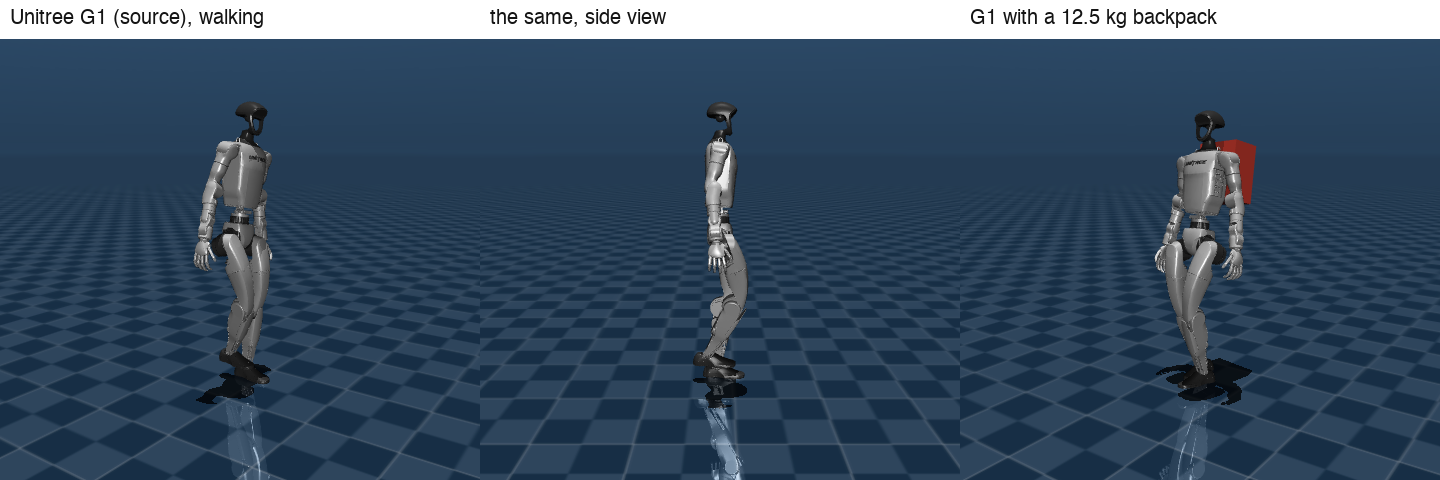}\\[3pt]
\includegraphics[width=\textwidth]{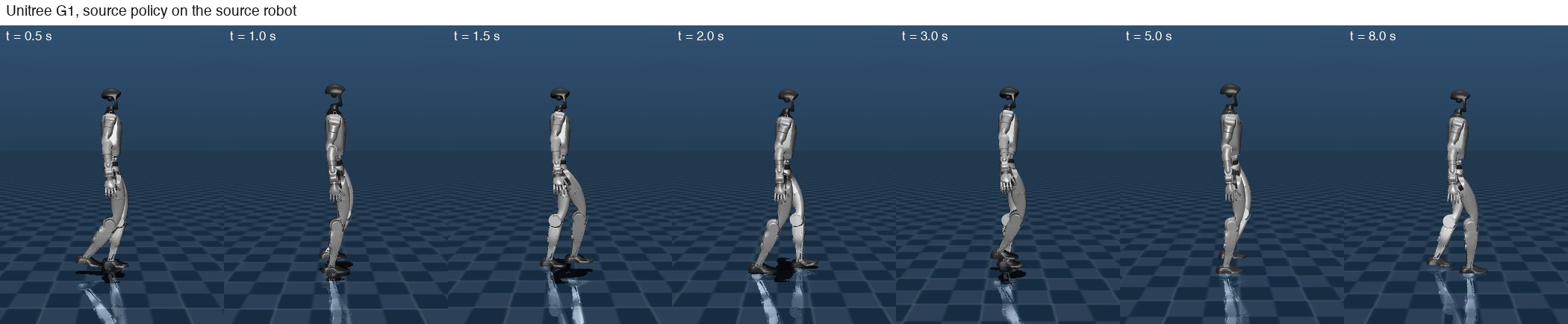}
\caption{The Unitree G1 as simulated (MuJoCo Menagerie model; twelve leg joints controlled, waist and arms locked). Bottom: the source policy on the source robot, side view. It takes \Hum{gait}{steps} steps per second with each foot and lifts the feet by \Hum{gait}{lift}\,cm.}
\label{fig:g1}\label{fig:g1strip}
\end{figure}

Every experiment so far is on quadrupeds. A quadruped is forgiving: it stands on its own, and a clumsy policy still stays up long enough to produce informative data. We therefore ran the method once more, unchanged, on a biped, the Unitree G1 (Figure~\ref{fig:g1}). This section reports that experiment in full, because it was run after the rest of the paper was written and its plan, including the rule for reading each result, was fixed before the first reported run (\texttt{results/humanoid\_prereg.md}).

\paragraph{Setup.}
What is the same as before: the method and every hyper-parameter, the seven methods compared, the budget of 30{,}000 simulator steps, three seeds. What is new is the robot family (Appendix~\ref{app:hum}): the G1 walking at 0.7\,m/s, an observation with six more entries (foot clearances, foot speeds, a gait clock), and a reward with four more terms. The terms were needed to get a humanoid that walks at all: with the quadruped reward the same loop produced a policy that scored well and travelled for 20\,s without falling by shuffling on vibrating, sliding feet. We only saw this in a side view and a contact measurement, not in the return (Appendix~\ref{app:hum}). The source policy is one run of the loop from scratch, \Hum{src}{steps} simulator steps; it scores \Hum{src}{ret} per episode and first walked for a whole episode after about 86{,}000 steps, which is nearly three times the budget that every method below gets on a target.

There are six targets. \emph{Reordered} and \emph{Miswired} change the interface only: another joint order in observation and action, stated in the spec sheet; and swapped knee and ankle cables plus one reversed hip motor, not stated. \emph{Soft gains} (position gains scaled by 0.7) and \emph{$+$12.5\,kg} (a backpack) change the dynamics only. Two targets combine each interface change with the soft gains. The unadapted source policy falls in every one of \Hum{zfall}{n} episodes on \Hum{zfall}{always} of them, at the latest after \Hum{zfall}{tmax}\,s; with the backpack it falls in \Hum{zfall}{payload} of the \Hum{zfall}{n} and scores \Hum{zero}{payload} on average (first row of Table~\ref{tab:hum}); with the true interface mapping applied by hand it scores \Hum{oracle}{sdk} on the two interface targets and \Hum{oracle}{sdk_soft} on the two mixed ones. The size of the two dynamics changes follows a rule that looks only at the unadapted source policy: the mildest value on a coarse grid at which it scores less than half of its return. A first version copied the quadruped sizes (gains halved); in one development run \method{} failed on it, training from scratch did not learn to walk on it either, and we replaced it before the reported runs. Appendix~\ref{app:hum} gives the details; the reader should keep in mind that the dynamics targets of Table~\ref{tab:hum} are milder than the ones we started with.

\begin{table}[t]
\centering
\caption{Humanoid (Unitree G1): return of the deployed policy after the 30k-step budget, mean $\pm$ standard deviation over three seeds, and the mean over the six targets in \% of the source return (\Hum{src}{ret}) after 10k and after 30k steps. Bold: within 2\% of the source return of the best method on that target. Bottom rows: the two training loops with a budget of 100k steps.\Hum{long}{note}}
\label{tab:hum}
\resizebox{\textwidth}{!}{\begin{tabular}{@{}lrrrrrrrr@{}}
\toprule
 & Reordered & Miswired & $+$12.5\,kg & Soft gains & Reordered\,$+$\,soft & Miswired\,$+$\,soft & \multicolumn{2}{c}{\% of source} \\
 &  &  &  &  &  &  & 10k & 30k \\
\midrule
Source policy, unchanged & $-$216 & $-$9 & 361 & 107 & $-$6 & 25 & 2 & 2 \\ \midrule
WorldEdit (ours) & \textbf{2060} $\pm$ 0 & \textbf{2060} $\pm$ 0 & \textbf{1907} $\pm$ 42 & 1645 $\pm$ 182 & \textbf{1234} $\pm$ 839 & \textbf{1859} $\pm$ 80 & 61 & 87 \\ \midrule
Agents + simulator & \textbf{2060} $\pm$ 0 & 1382 $\pm$ 959 & 590 $\pm$ 314 & 110 $\pm$ 4 & 68 $\pm$ 62 & 147 $\pm$ 93 & 33 & 35 \\
SuperMimic loop, fine-tune & $-$68 $\pm$ 103 & $-$6 $\pm$ 616 & 1823 $\pm$ 126 & 607 $\pm$ 391 & $-$86 $\pm$ 51 & $-$63 $\pm$ 38 & 13 & 18 \\
SuperMimic loop, scratch & 512 $\pm$ 315 & 749 $\pm$ 374 & 21 $\pm$ 40 & 427 $\pm$ 213 & 498 $\pm$ 138 & 399 $\pm$ 127 & 3 & 21 \\
CMA-ES, last layer & $-$57 $\pm$ 38 & 38 $\pm$ 2 & 1661 $\pm$ 33 & 1710 $\pm$ 70 & 30 $\pm$ 11 & 45 $\pm$ 4 & 23 & 28 \\
Random edits + world model & 172 $\pm$ 167 & 34 $\pm$ 3 & 1810 $\pm$ 169 & \textbf{1802} $\pm$ 168 & 164 $\pm$ 88 & 147 $\pm$ 136 & 17 & 33 \\
WorldEdit w/o agents (guarded loop only) & 57 $\pm$ 23 & 46 $\pm$ 57 & \textbf{1872} $\pm$ 136 & 1031 $\pm$ 710 & 81 $\pm$ 123 & 25 $\pm$ 0 & 15 & 25 \\
\midrule WorldEdit w/o interface check & 1435 $\pm$ 849 & 2022 $\pm$ 28 &  &  & 1255 $\pm$ 850 & 1825 $\pm$ 30 & & \\
\midrule \multicolumn{9}{@{}l}{\emph{The two training loops with a 100k-step budget (last column: after 100k steps)}} \\
SuperMimic loop, fine-tune & 435 $\pm$ 771 & 791 $\pm$ 471 & 2020 $\pm$ 13 & 1215 $\pm$ 989 & $-$394 $\pm$ 477 & $-$118 $\pm$ 332 & & 32 \\
SuperMimic loop, scratch & 1995 $\pm$ 14 & 2013 $\pm$ 16 & 633 $\pm$ 934 & 1905 $\pm$ 32 & 1495 $\pm$ 491 & 1471 $\pm$ 519 & & 77 \\
\bottomrule
\end{tabular}
}
\end{table}

\begin{figure}[t]
\centering
\includegraphics[width=0.92\textwidth]{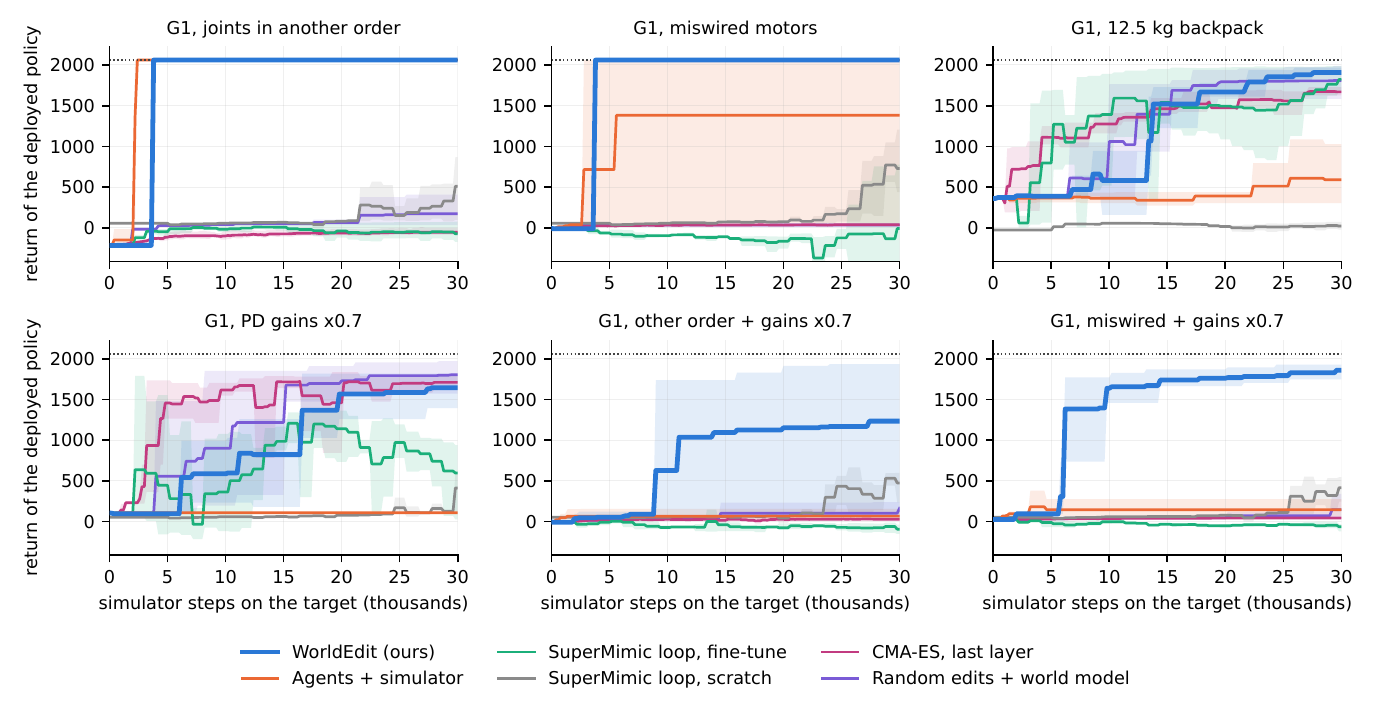}
\caption{Humanoid: return of the deployed policy against simulator steps on the target. Lines are means over three seeds, bands the range; the dotted line is the source policy on the source robot.}
\label{fig:humcurves}
\end{figure}

\paragraph{Results.}
Table~\ref{tab:hum} and Figure~\ref{fig:humcurves} show the main grid (\Hum{n}{main} runs). We go through the readings in the order in which they were fixed, each with the verdict that its rule gives.

\emph{(1) The interface check: \Hum{verdict}{iface}, by the rule as written.} The rule asked for the true mapping in the first round of all \Hum{iface}{runs} runs with an interface change. It was adopted in the first round of \Hum{iface}{true}. In the other three the first round gave the check no program with the true mapping, for three different reasons.

\begin{figure}[p]
\centering
\includegraphics[width=\textwidth]{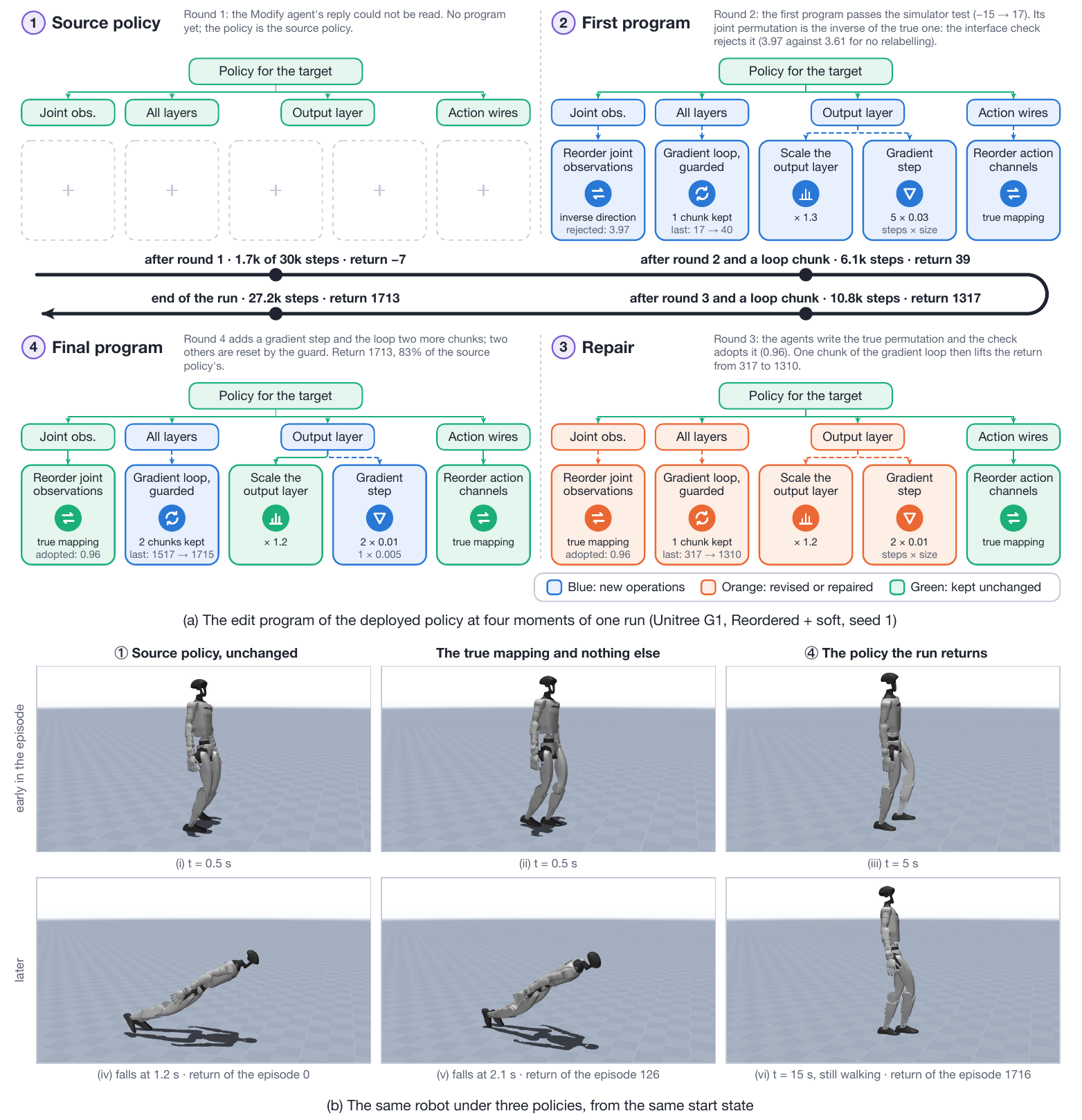}
\caption{One run of \method{}, round by round (Unitree G1, Reordered\,$+$\,soft, seed \DiaRunSeed). (a) The edit program of the deployed policy at four moments. A tree shows the policy, the four places an operation acts on, and one leaf per kind of operation in the program; the line below a leaf's symbol gives its parameters. Round 1 leaves the source policy as it is, because the Modify agent's reply could not be read (1). The first program passes the simulator test (\DiaRunFirstBefore{} to \DiaRunFirstAfter), but its permutation of the joint observations is the inverse of the true one: the interface check rejects it (error \DiaRunFirstErr{} against \DiaRunIdentErr{} without relabelling) and the world model stays as it was (2). In the third round the agents write the true permutation, the check adopts it (\DiaRunTrueErr), and one chunk of the gradient loop lifts the return from \DiaRunChunkBefore{} to \DiaRunChunkAfter{} (3). One more gradient step and \DiaRunLaterKept{} more chunks follow, \DiaRunLaterReset{} others are reset by the guard, and the run ends at \DiaRunFinal, \DiaRunPct\% of the source return, after \DiaRunSteps{} steps (4). (b) Frames from the simulator, all from the same start state. Left: the source policy, unchanged, falls after \DiaRunSrcFall\,s. Middle: the source policy with the true mapping and nothing else; this is a program of the third round, applied to the source policy. The interface is now right and the robot still falls, after \DiaRunRelFall\,s, because its gains are soft. Right: the policy the run returns walks for the whole 20\,s episode (return \DiaRunFinalRet).}
\label{fig:run}
\end{figure}

In one run on Reordered\,$+$\,soft the Modify agent wrote the true mapping in its first reply, but the reply held two JSON objects: a broken one, and the agent's own correction of it. Our parser accepts a reply that is exactly one object. It discarded this reply and the retry, which had the same shape, and the round ended without a program. In the second round the agents wrote the permutation of the joint observations in the wrong direction, the inverse of the one the spec sheet states; the check rejected it, because it predicts the logged transitions worse than no relabelling does. In the \Hum{ifacefailround}{sdksoft1} round they wrote the right one, it was adopted at once (error \Hum{ifacefailnew}{sdksoft1} against \Hum{ifacefailold}{sdksoft1}), and the run ended at \Hum{ifacefail}{sdksoft1}; Figure~\ref{fig:run} follows this run round by round. In a second run on the same target the agents wrote the wrong direction in every round, the check rejected it every time, and the run ended at \Hum{ifacefail}{sdksoft2}; it is the only run of \method{} in this experiment that ends below half of the source return (the next lowest ends at \Hum{full}{minrun}). In one run on Miswired\,$+$\,soft the first round offered only part of the fault. The check adopted the best mapping offered, which swaps two of the three crossed pairs of cables (error \Hum{ifacefailnew}{miswiredsoft2} against \Hum{ifacefailold}{miswiredsoft2}). The whole fault was in the Modify agent's reply of the second round, which was lost to the parser in the same way, and it was not written again; the gradient loop absorbed the rest, and the run ended at \Hum{ifacefail}{miswiredsoft2}.

Counted the other way round, in each of the \Hum{iface}{written} runs in which a program that reached the check contained the true mapping, it was adopted in the round in which it first appeared, and on the two targets without an interface change no mapping was adopted (\Hum{iface}{dynadopted} of \Hum{iface}{dynruns} runs). The check itself behaves as on the quadrupeds. What it cannot do is supply a hypothesis that it is not given. On the humanoid the first round did not give it the true one in three runs of twelve: once because the agents had the direction wrong, once because they had only part of the fault, and once because our parser dropped the reply that held it. On the quadrupeds this happened in none of \DiaIfaceRunsAll. The parser's share is not small. Over all runs of this paper that use agents, \Unr{all}{unread} of \Unr{all}{modify} replies of the Modify agent (\Unr{all}{unreadpct}\%) were not a single JSON object, nearly always because the agent corrected itself inside the reply; the retry recovered most of them, and \Unr{all}{empty} of \Unr{all}{rounds} rounds ended without a program (Appendix~\ref{app:prompts}).

\emph{(2) Early advantage: \Hum{verdict}{early}.} After 10k steps \method{} stands at \Hum{early}{full}\% of the source return and the next method (\Hum{early}{bestothername}) at \Hum{early}{bestother}\%, a margin of \Hum{early}{margin} points where the rule asked for ten.

\emph{(3) Final level.} After 30k steps \method{} reaches \Hum{final}{full}\%, the highest of the seven methods (next: \Hum{final}{secondname}, \Hum{final}{second}\%). Its mean return is at least 70\% of the source return on \Hum{final}{adapted} of the \Hum{final}{targets} targets; the exception is Reordered\,$+$\,soft at \Hum{final}{pctworst}\%, because of the run described under (1). \Hum{walks}{full} of its \Hum{walks}{n} runs end at 70\% or more, against at most \Hum{walks}{bestother} for any other method.

The advantage is not uniform, and the table has to be read by column. On the two targets where only the interface changes, the first round settles the matter with the probe and a few test episodes, about \Hum{ifaceonly}{steps} simulator steps, as on the quadrupeds. On the two mixed targets no other method produces a walking robot: the best single run of any other method ends at \Hum{mixed}{bestotherrun}. On the two targets where only the dynamics change, \method{} is not better than much simpler methods. On Soft gains, random programs screened in the world model (\HumT{random_edit}{softgain}) and CMA-ES on the last layer (\HumT{cma}{softgain}) end above it (\HumT{full}{softgain}); with the backpack, the guarded loop without agents, the fine-tuning loop and random programs all end within 100 of it. This repeats what the quadrupeds showed: where the old weights are nearly right, the agents' choice of where to edit adds little to a search around those weights.

\emph{(4) Training from scratch with a longer budget: \Hum{verdict}{scratch}.} The source policy itself needed about 86k steps before it walked, so the plan gave the two training loops a second grid with 100k steps, more than three times the budget of every other row (\Hum{n}{long} runs, the bottom rows of Table~\ref{tab:hum}). Training from scratch then ends at \Hum{longfinal}{supermimic_scratch}\% of the source return, up from \Hum{longthirty}{supermimic_scratch}\% after 30k steps. The rule asked for it to come within five points of the \Hum{final}{full}\% that \method{} reaches with 30k steps; it ends \Hum{long}{gap} points below. The gap is not spread evenly. On \Hum{long}{nsolid} targets (\Hum{long}{solid}) every scratch run ends above 90\% of the source return. With the backpack \Hum{long}{payloadlow} of its three runs do not walk after 100k steps (returns \Hum{long}{payloadlowfinals}), and on the two mixed targets \Hum{long}{mixedlow} of six runs end below 70\% (\Hum{long}{mixedlowfinals}). \Hum{ninety}{supermimic_scratch} scratch runs pass 90\% of the source return at some point, as many as for \method{} (\Hum{ninety}{full}), but they need \Hum{ninetysteps}{supermimic_scratch} steps on average where the runs of \method{} need \Hum{ninetysteps}{full}. The fine-tuning loop gains little from the longer budget and ends at \Hum{longfinal}{supermimic_ft}\%. On the four targets with an interface change it ends at \Hum{long}{ftiface}, where training from scratch ends at \Hum{long}{scratchiface}: for a gradient loop, the source weights behind a wrong interface are a worse starting point than no weights at all. On the quadrupeds, training from scratch caught up within the common budget. On this humanoid it needs about three times that budget to get most of the way, and it gets there reliably only where the change is an interface or a gain.

\emph{(5) Is the interface check necessary: \Hum{verdict}{necessary}.} The rule asked for \method{} without the check to end at least 20 points lower on the four targets with an interface change. It ends at \Hum{necessary}{noiface}\% of the source return against \Hum{necessary}{we}\%, \Hum{necessary}{gap} points lower (the row without the interface check in Table~\ref{tab:hum}). On the quadrupeds the check was necessary on Go1\,$+$\,soft because the correctly relabelled policy scores \emph{lower} there than the unmodified one (\S\ref{sec:exp:inside}), so a test by return turns the right mapping down. On the humanoid it scores higher: \Hum{relabel}{sdksoft} against \Hum{zero}{sdksoft} on Reordered\,$+$\,soft and \Hum{relabel}{miswiredsoft} against \Hum{zero}{miswiredsoft} on Miswired\,$+$\,soft. The robot still falls, but later, and the simulator test, which accepts whatever beats the incumbent, lets the mapping through. In \Hum{noiface}{true} of the twelve runs without the check a program with the true mapping was accepted in this way. In \Hum{noiface}{other} runs on Miswired\,$+$\,soft it scored below a partial mapping in its simulator test, the partial mapping stayed, and the gradient loop made up the difference (final returns \Hum{noiface}{otherfinals}). In the remaining \Hum{noiface}{never} the agents never wrote the true mapping. The test accepted the permutation of the joint observations in the wrong direction, which also scores above the falling source policy, and the runs end at \Hum{noiface}{neverfinals}. With the check, the two runs of \method{} whose agents wrote that hypothesis had it rejected (reading 1).

What the check does buy on the humanoid is time. The following comparison was not part of the plan. After 10k steps the variant without the check stands at \Hum{necessary}{earlynoiface}\% on these four targets and \method{} at \Hum{necessary}{earlywe}\%: without the check a mapping has to win a simulator test against the incumbent, round by round, and with it the mapping is in place after the first round in which the agents write it.

\emph{(6) The blind spot of the agents-only method: \Hum{verdict}{blind}.} Agents with the simulator alone end below half of the source return on \Hum{blind}{below} of the \Hum{blind}{cells} targets that contain a change of dynamics (\HumT{agentmimic}{payload}, \HumT{agentmimic}{softgain}, \HumT{agentmimic}{sdk_soft} and \HumT{agentmimic}{miswired_soft}). They solve Reordered in every run and Miswired in \Hum{blind}{miswiredwalks} of three.

\section{A dexterous hand}
\label{sec:hand}

Walking is one kind of embodied control. The third robot is a dexterous hand that turns an object with its fingers: more joints, contacts that are made and broken all the time, and no gait cycle to lean on. We ran the method on it with the same code and the same hyper-parameters as on the humanoid. As for the humanoid, the plan and the rule for reading each result were fixed before the first reported run (Appendix~\ref{app:hand}), and the verdicts below are those that the rules give.
\TransferNote

\begin{figure}[t]
\centering
\includegraphics[width=\textwidth]{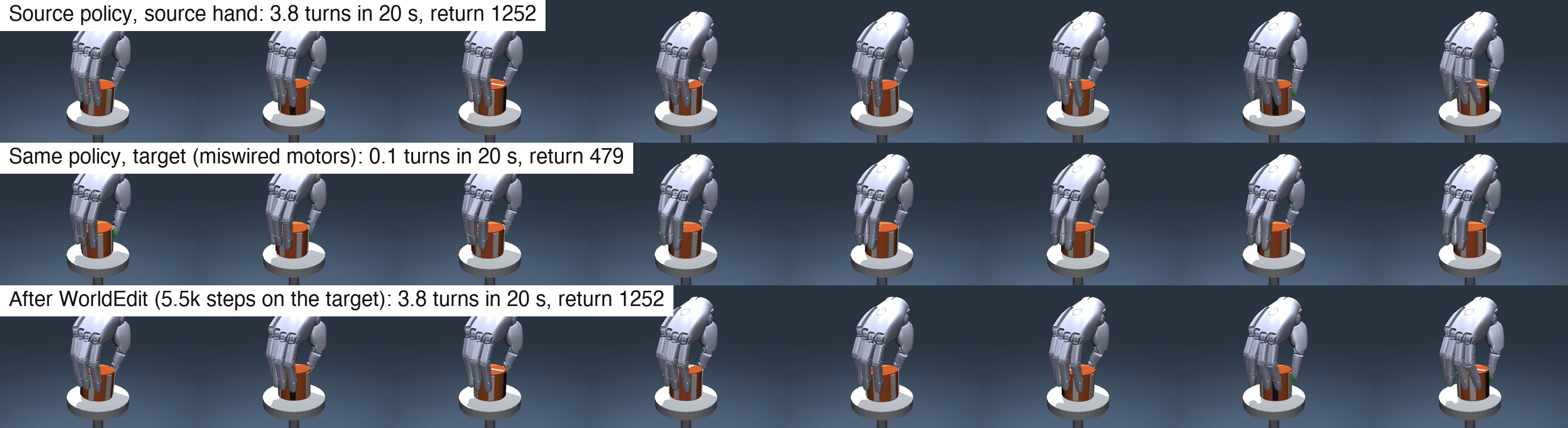}
\caption{The Sharpa Wave hand (MuJoCo Menagerie model, 22 joints) turns a cylinder on a pedestal; one frame every second. Top: the source policy on the source hand. Middle: the same policy on \HandStrip{target}, without adaptation. Bottom: the policy \method{} returned for that target after \HandStrip{steps} simulator steps (the seed with the median return).}
\label{fig:hand}
\end{figure}

\paragraph{Setup.}
The hand is the right Sharpa Wave, five digits and 22 actuated joints, mounted palm down above a pedestal on which a cylinder stands (Figure~\ref{fig:hand}, Appendix~\ref{app:hand}). The task is in-hand reorientation in its simplest form: turn the object about the vertical axis at 1\,rad/s without pushing it off the centre or tipping it over. The observation has 59 entries and the action 22, against 35 and 12 for the quadruped. The source policy is one run of the loop from scratch, \TrV{wave}{sourcesteps} simulator steps; it turns the object 3.8 times in 20\,s with a finger gait and scores \TrV{wave}{source} per episode. A hand that holds still earns about 500, so on this task a return near 500 means that nothing turns.

There are seven targets. \emph{Reordered} lists the joints by type instead of by digit (stated in the spec sheet); \emph{Miswired} swaps the three flexion motors of the index and ring fingers and reverses one motor of the middle finger (not stated). \emph{Heavy object} (1\,kg instead of 0.1\,kg), \emph{Soft gains} (position gains scaled by 0.4) and \emph{Square block} change the dynamics; their sizes follow the rule of the humanoid experiment. Two targets combine each interface change with the soft gains. Without adaptation the source policy turns the object at 0.2\,rad/s or less on every target. The seven methods and the budget are those of the humanoid experiment.

\begin{table}[t]
\centering
\caption{The dexterous hand: return of the deployed policy in \% of the source policy's return (\TrV{wave}{source}), mean over the seven targets of the mean over three seeds, after 10k and after 30k simulator steps; the number of runs that reach 90\% of the source return at any time, and the mean number of steps those runs need. Bold: highest.}
\label{tab:hand}
\small
\begin{tabular}{@{}lrrrr@{}}
\toprule
Method & \multicolumn{1}{c}{10k} & \multicolumn{1}{c}{30k} & \multicolumn{1}{c}{Runs $\geq$ 90\%} & \multicolumn{1}{c}{Steps to 90\%} \\
\midrule
WorldEdit (ours) & \textbf{62} & \textbf{79} & 13/21 & 15.0k \\
Agents + simulator & 49 & 62 & 5/21 & 10.2k \\
SuperMimic loop, fine-tune & 39 & 50 & 5/21 & 14.7k \\
SuperMimic loop, scratch & 28 & 57 & 2/21 & 26.6k \\
CMA-ES, last layer & 37 & 42 & 0/21 & -- \\
Random edits + world model & 36 & 56 & 6/21 & 24.0k \\
WorldEdit w/o agents & 39 & 59 & 7/21 & 19.8k \\
SuperMimic loop, scratch, 150k steps$^\dagger$ & & 90$^\dagger$ & 18/21 & 46.7k \\
SuperMimic loop, fine-tune, 150k steps$^\dagger$ & & 68$^\dagger$ & 15/21 & 57.8k \\
\bottomrule
\end{tabular}

\end{table}

\begin{figure}[t]
\centering
\begin{subfigure}[b]{0.46\textwidth}\centering
\includegraphics[width=\textwidth]{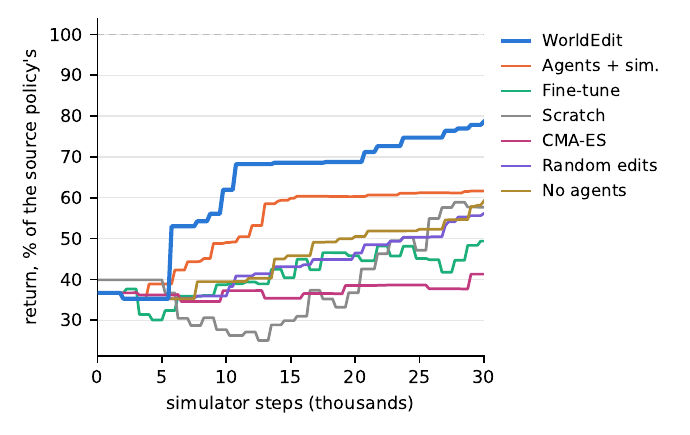}
\caption{All seven methods, mean over targets and seeds}
\end{subfigure}\hfill
\begin{subfigure}[b]{0.53\textwidth}\centering
\includegraphics[width=\textwidth]{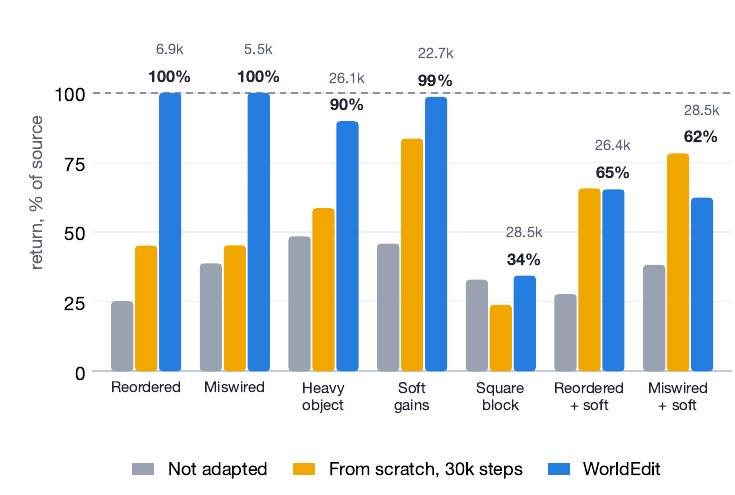}
\caption{The seven targets}
\end{subfigure}
\caption{The dexterous hand. (a) Return of the deployed policy against simulator steps on the target, in \% of the source return. (b) Final return on each target for the unadapted source policy, training from scratch and \method{}; the small number is the number of simulator steps \method{} used.}
\label{fig:handres}
\end{figure}

\paragraph{Results.}
Table~\ref{tab:hand} and Figure~\ref{fig:handres} summarise the grid (\TrV{wave}{runs} runs); Table~\ref{tab:beyondtargets} in the appendix lists every method on every target. The readings, in the order in which they were fixed:

\emph{(1) Final level: \TrV{wave}{carries}.} After 30k steps \method{} stands at \Tr{wave}{full}{final}\% of the source return, mean over the seven targets; the next method is \TrV{wave}{finalsecondname} with \TrV{wave}{finalsecondvalue}\%. Its mean return is at least 70\% of the source return on \TrV{wave}{adapts} of the seven targets: the two interface targets, where all six runs return to the source level (\TrT{wave}{full}{sdk} and \TrT{wave}{full}{miswired} of \TrV{wave}{source}) after at most 9.6k steps, the heavy object (\TrT{wave}{full}{heavy}) and the soft gains (\TrT{wave}{full}{softgain}). It fails on the other three. On the square block no method turns the object: the best mean return of any method is \TrT{wave}{supermimicft}{block}, the level of a hand that holds still. On each of the two combined targets one run of three reaches the source level and the other two end at 571, which is exactly what the source policy scores behind the true interface with the soft gains: the interface is repaired and the dynamics are not. In those four runs every policy that the finishing steps produced looked good in the world model (imagined returns of 700 to 1250) and scored 240 to 490 on the hand, so the test on the real system rejected all of them and the run kept the relabelled source policy.

\emph{(2) The interface check: \TrV{wave}{iface}.} The rule asked for the true mapping in the first round of every run with an interface change. It was adopted in the first round in \TrV{wave}{ifacetrue} of the \TrV{wave}{ifaceruns} runs and in the second round in the other \TrV{wave}{ifacelater}; no other mapping was adopted in any run, and none in the \TrV{wave}{ifacedynruns} runs on the three targets without an interface change. In the two late runs, both with the reordered joints, every first-round program that reordered the observations applied the stated joint order in the inverse direction. The check rejected them (prediction error 5.9 to 7.1, against 4.2 to 4.4 for no relabelling at all) and adopted the corrected mapping one round later (error 1.0). The check thus did its work in all twelve runs, and the reading still stands as the rule gives it: the check judges mappings, it does not write them, and with 22 joints the agents wrote the wrong one first in two runs of twelve, the weakness already seen on the humanoid (\S\ref{sec:hum}).

\emph{(3) Early advantage: \TrV{wave}{early}.} After 10k steps \method{} stands at \Tr{wave}{full}{early}\% and the best other method, \TrV{wave}{earlybestothername}, at \TrV{wave}{earlybestothervalue}\%.

\emph{(4) Training from scratch: \TrV{wave}{scratch}.} It ends at \Tr{wave}{supermimicscratch}{final}\% after 30k steps, \TrV{wave}{scratchgap} points below \method{}. Target by target the picture is less even than the mean: on the two combined targets, where \method{} succeeds in one run of three, training from scratch ends as high or higher (\TrT{wave}{supermimicscratch}{sdksoft} against \TrT{wave}{full}{sdksoft}, and \TrT{wave}{supermimicscratch}{miswiredsoft} against \TrT{wave}{full}{miswiredsoft}). \HandLong

\emph{(5) Do the agents matter: \TrV{wave}{agents}.} Random programs screened by the same world model stand at \Tr{wave}{randomedit}{early}\% after 10k steps and at \Tr{wave}{randomedit}{final}\% after 30k, and \method{} without agents at \Tr{wave}{noagents}{early}\% and \Tr{wave}{noagents}{final}\%. The gap comes from the interface targets, where only the two methods with agents find the mapping. Where only the dynamics change, the agents add nothing on the hand: on the heavy object and the soft gains the variant without agents ends above \method{} (\TrT{wave}{noagents}{heavy} against \TrT{wave}{full}{heavy}, and \TrT{wave}{noagents}{softgain} against \TrT{wave}{full}{softgain}), the pattern of the quadruped's dynamics targets.

\section{A transfer check beyond robots}
\label{sec:systems}

Nothing in the method refers to legs or fingers. The edit language acts on the rows and columns of a policy network, the agents read a description of the target, and the interface check asks which relabelling of observation and action channels explains a few hundred logged transitions. As a check that the method does not depend on the plant being a robot, we ran the unchanged code on four small dynamical systems from other fields. This is a side experiment and not a main result of the paper: the systems are deliberately small, the question is only whether the method carries over at all, and this section gives the outline. Equations, target selection, the per-method table, learning curves and example episodes are in Appendix~\ref{app:systems}. The plan and the reading rules were again fixed before the first reported run.

\begin{figure}[t]
\centering
\includegraphics[width=\textwidth]{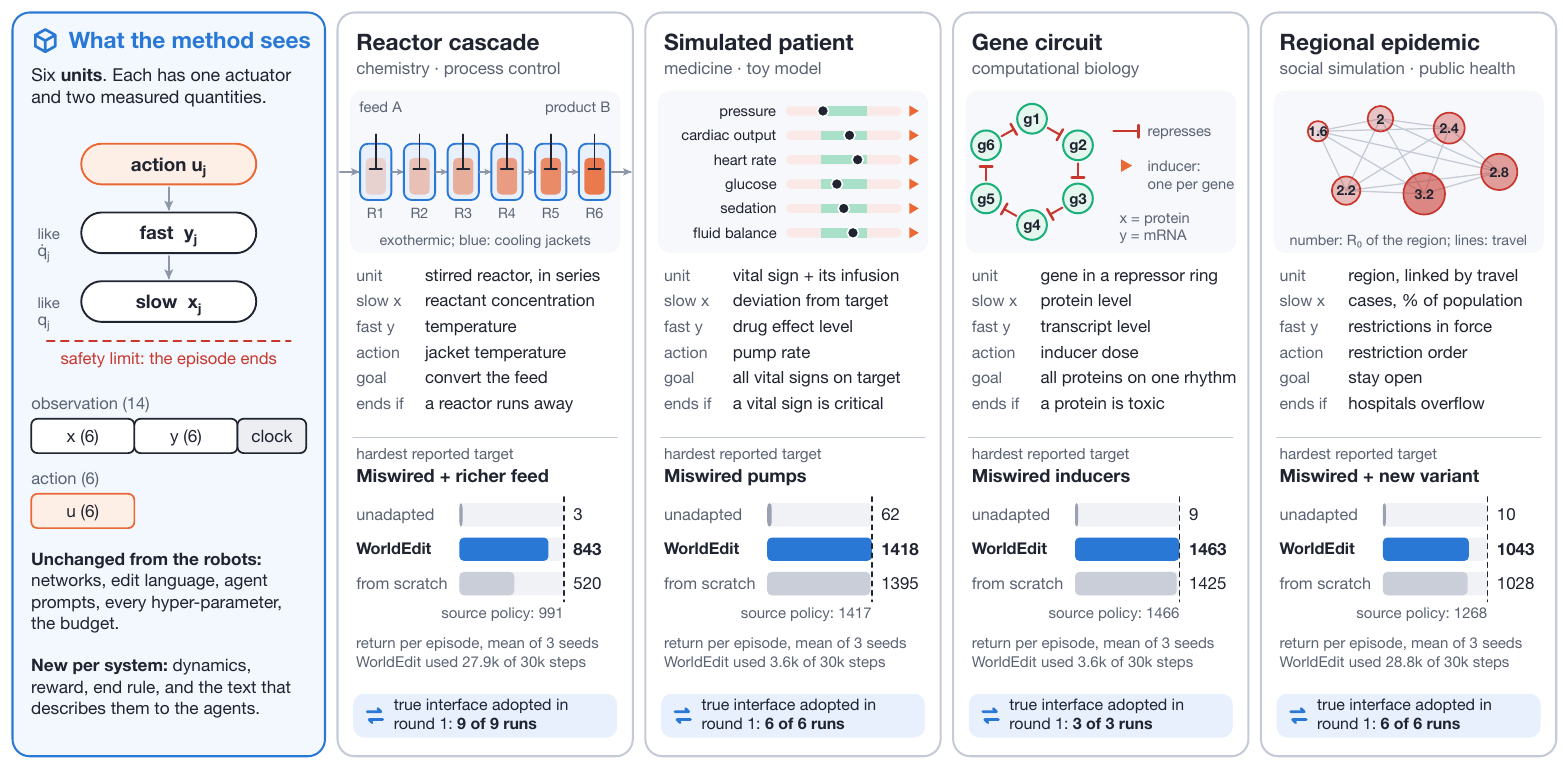}
\caption{Four systems from other fields behind the interface the method already uses. Left: each system has six units with one actuator and two measured quantities, which take the places of a joint's velocity and angle. Cards: the system, what its units are, and the outcome on the hardest of its reported targets (return per episode; the dashed line is the source policy on the source system).}
\label{fig:worlds}
\end{figure}

\paragraph{Setup.}
Each system has six units; a unit has one actuator, a fast quantity that the actuator moves directly, and a slow quantity that matters for the task (Figure~\ref{fig:worlds}). The \emph{reactor cascade} is six jacketed reactors in series with an exothermic reaction; the \emph{patient} is a toy model, not a clinical one, of six vital signs and the infusions that treat them; the \emph{gene circuit} is a ring of six genes that repress one another, each with its own inducer; the \emph{epidemic} is an SIS model of six regions that exchange travellers. Each has a reward and a safety limit that ends the episode. What changes in the code is the module that defines the system and a word list that rewrites the robot vocabulary of the prompts; networks, edit language, agent prompts, hyper-parameters and budget are those of the robots. The candidate targets copy the robots': units listed in another order, actuator lines swapped and one reversed without notice, a change of the system itself, and a combination. A candidate is reported only if the unadapted source policy scores less than half of its source return on it, a rule that looks at no adaptation method; ten of sixteen candidates remain (Appendix~\ref{app:systems}). Five methods were run with three seeds each.

\begin{table}[t]
\centering
\caption{Four systems that are not robots: return in \% of the source policy's return on its own system, mean over the system's targets and three seeds, without adaptation, for \method{} and for training from scratch after 10k and 30k steps; mean steps to 90\% of the source return over the runs that reach it; and the runs with a changed interface in which the interface check adopted the true mapping in the first round. All five methods are in Table~\ref{tab:systemsfull}.}
\label{tab:systems}
\small
\begin{tabular}{@{}lcrrrrrrc@{}}
\toprule
 & & & \multicolumn{2}{c}{\method{}} & \multicolumn{2}{c}{From scratch} & \multicolumn{1}{c}{Steps to 90\%:} & True interface \\
\cmidrule(lr){4-5}\cmidrule(lr){6-7}
System & Targets & \multicolumn{1}{c}{Unadapted} & \multicolumn{1}{c}{10k} & \multicolumn{1}{c}{30k} & \multicolumn{1}{c}{10k} & \multicolumn{1}{c}{30k} & \multicolumn{1}{c}{ours / scratch} & in round 1 \\
\midrule
Reactor cascade & 4 & 2 & 84 & 94 & 39 & 63 & 7.1k / 16.2k & 9 of 9 \\
Patient & 2 & 5 & 100 & 100 & 75 & 98 & 3.7k / 8.7k & 6 of 6 \\
Gene circuit & 1 & 1 & 100 & 100 & 91 & 97 & 3.6k / 8.2k & 3 of 3 \\
Epidemic & 3 & 13 & 86 & 88 & 82 & 82 & 3.6k / 6.5k & 6 of 6 \\
\bottomrule
\end{tabular}

\end{table}

\paragraph{Results.}
Table~\ref{tab:systems} gives one row per system (\TrV{all}{runs} runs in all). On the targets with a reordered or miswired interface the check adopted the true mapping in the first round in \TrV{all}{ifacetrue} of \TrV{all}{ifaceruns} runs, from the same thousand logged transitions as on the robots. \method{} ends at \Tr{reactor}{full}{final}\% of the source return on the reactor, \Tr{icu}{full}{final}\% on the patient, \Tr{grn}{full}{final}\% on the gene circuit and \Tr{epi}{full}{final}\% on the epidemic; the rule fixed in advance asked for 90\% on at least three of the four, and by it the method \TrV{all}{verdict}. On the epidemic's two targets with a more transmissible variant \method{} ends at \TrT{epi}{full}{dyn} and \TrT{epi}{full}{miswireddyn}, next to the 1051 of a hand-written controller that is told the new parameters (Appendix~\ref{app:systems}), so the source return of \TrV{epi}{source} is probably out of reach there. Two qualifications belong next to the verdict. First, these tasks are easy: training from scratch gets within five points of \method{} inside the 30k budget on \TrV{all}{nscratch} of the four systems, the patient and the gene circuit, so what the method saves there is steps (\Tr{icu}{full}{stepsninety} against \Tr{icu}{supermimicscratch}{stepsninety} to 90\% on the patient, for example); only on the reactor is the final level itself far apart (\Tr{reactor}{full}{final}\% against \Tr{reactor}{supermimicscratch}{final}\%). Second, the agents' share is small: random programs screened by the same world model end within two points of \method{} on every system, and they are at least ten points behind after 10k steps on \TrV{all}{nagents} of the four (Table~\ref{tab:systemsfull}). What carries over without change is the pipeline as a whole, and most clearly the interface check.

\section{Discussion and limitations}
\label{sec:discussion}

\paragraph{What the fusion bought.}
On these targets the measurable benefit of joining the two ideas is specific. It is largest where an interface change and a change of dynamics coincide. On Go1\,$+$\,soft the agents alone end at \Ret{agentmimic}{go1_soft}, the guarded loop alone at \Ret{no_agents}{go1_soft} and the two together at \Ret{full}{go1_soft}, and the combination passes 80\% of the source return after \StepsEighty{full}{go1_soft} steps where training from scratch needs \StepsEighty{supermimic_scratch}{go1_soft}. It is also early: \NormEarly{full}\% of the source return after a third of the budget against \NormEarly{random_edit}\% for the next method. Elsewhere one half does the work. On the interface targets the agents with a simulator are as good as the combination, and on the payload and the weak leg so is the loop without agents. A reader who knows in advance which kind of change they face needs only one half. The combination is for not knowing.

\paragraph{Which part of the world model mattered.}
The ablations separate three uses of the model, and they did not matter equally. The interface check carried the result on Go1\,$+$\,soft: without it the return there falls from \Ret{full}{go1_soft} to \Ret{no_iface}{go1_soft}. The gradient mattered too, but it did not need the loop we built around it. Agents with \texttt{grad\_step} and no loop did as well on the payload and on Go1\,$+$\,soft, at two to three times the LLM calls, and on the payload and the weak leg a random generator that takes bolder gradient steps than our agents did as well as the agents or better. Screening by imagined return helped on one target, and the hedge slot and the edit replay had no effect we could measure. So the hybrid that these results argue for is leaner than \method: agents and the interface check for structure, and gradients through the model, taken boldly and tested in the simulator, for the rest.

\paragraph{Ask each judge only what it can answer.}
The result we would carry to other systems concerns who decides what. A rewiring edit is a claim about the robot. The prediction error of a relabelled model on logged transitions tests that claim by itself, whereas the return tests it jointly with everything else that is wrong with the policy. Our first version let the return decide. The correctly relabelled policy failed the simulator test in all six of its runs on the mixed targets, and in four of them no program containing the relabelling was ever accepted (Appendix~\ref{app:v1}). In the other direction, the model's imagined returns early in a run were wrong by an order of magnitude, and there the simulator has to decide.

\paragraph{The open failure, and what it taught us about our own evidence.}
On Miswired\,$+$\,soft \method{} ends at \Ret{full}{miswired_soft} in the reported runs. Every method that starts from the source policy ends in the same range on this target (between \Ret{supermimic_ft}{miswired_soft} and \Ret{random_edit}{miswired_soft}), and training from scratch ends at \Ret{supermimic_scratch}{miswired_soft}. Runs of \method{} on this target either walk or settle into standing, and over \Rep{ms}{nall} seeds it walked in \Rep{ms}{walksall}. Twice we thought we had the cause. The first time we were partly right: the rule of the first version was a real error, and correcting it was necessary and not sufficient. The second time the ablation table pointed at screening, with three runs out of three, and five fresh seeds showed that this was chance (\S\ref{sec:exp:ablation}). We take two things from this. The method has an unreliable regime that we cannot yet explain. And three seeds, which is what most tables in this paper rest on, are too few to rank variants whose outcomes are bimodal; where our conclusions depend on such a ranking we have said so.

\paragraph{What the humanoid adds.}
The humanoid experiment (\S\ref{sec:hum}) asked whether anything above is specific to quadrupeds, and it was read by rules fixed before it ran. The early advantage carried over, with a margin of \Hum{early}{margin} points over the next method after a third of the budget. So did the blind spot of agents without a model, and the division of labour in which the interface check settles the interface and the gradient loop the dynamics. One reading failed, and the way it failed is informative. The check adopted the true mapping in every run in which a program contained it and adopted nothing on the targets without an interface change. But in three of twelve runs the first round gave the check no program with the true mapping. Once the agents applied a permutation that the spec sheet states in the wrong direction, and repeated the mistake to the end. Once they offered only part of a wiring fault. And once the true mapping was in a reply that our parser discarded, because the reply held two JSON objects instead of one; a second run lost the true mapping in a later round in the same way. The check judges hypotheses and does not propose them. Since scoring a hypothesis costs no simulator step, a generator that also scores the inverse and the near variants of whatever the agents write is an obvious addition, and so is a parser that reads the last complete object of a reply. We have built neither, and the results in this paper are those of the harness as it ran. Finally the humanoid repeats the least flattering result of the quadrupeds: where only the dynamics change, random programs with gradient steps and CMA-ES on the last layer do as well as \method{} or better. A second reading failed as well. We had expected the interface check to be necessary on the humanoid as it was on Go1\,$+$\,soft, and removing it cost \Hum{necessary}{gap} points of final return where the plan asked for 20. Whether a test by return can see an interface fix depends on the target: on the quadruped mixed targets the correctly relabelled policy scores lower than the unmodified one, on the humanoid ones higher, and there the simulator test finds the mapping without help, only later (\Hum{necessary}{earlynoiface}\% against \Hum{necessary}{earlywe}\% after a third of the budget, a comparison we had not planned). The check is therefore best described as a way to settle the interface early and independently of the return, and it is indispensable only where the return misleads. The last reading concerns the strongest baseline of the quadruped experiments. There, training from scratch caught up with \method{} within the common budget. On the humanoid it stands at \Hum{longthirty}{supermimic_scratch}\% after that budget and at \Hum{longfinal}{supermimic_scratch}\% after 100k steps, \Hum{long}{gap} points below what \method{} has after 30k, so by the rule we fixed it does not catch up; but the distance is \Hum{long}{gap} points and it is bought with more than three times the budget, and on the targets where only the interface or the gains change every one of its runs ends close to the source policy. What transfer buys on this robot is steps, \Hum{ninetysteps}{full} against \Hum{ninetysteps}{supermimic_scratch} for the runs that reach 90\% of the source return, and reliability on the targets that combine changes, and not a level that training cannot reach.

\paragraph{What the hand adds.}
The hand (\S\ref{sec:hand}) is the experiment furthest from the conditions under which the method was developed: another kind of task, almost twice the joints of the quadruped, and contacts that open and close several times a second. Three things carried over. The first is the early advantage, with a margin of \TrV{wave}{earlymargin} points over the next method after a third of the budget. The second is the repair of an interface by an edit: on the two targets with a changed interface all six runs end at the source return, the undocumented wiring fault included. The third is the reliability of the interface check as a judge. In twelve runs it adopted the true mapping and no other, it adopted nothing on the targets without an interface change, and it rejected every program in which the agents had applied the stated joint order backwards. That mistake of the agents is the one the humanoid already showed, it cost the check its first-round reading here as well, and the remedy is the same: let the generator also score the inverse of whatever permutation the agents write. We have not built it. Two things did not carry over. Where a new interface meets soft gains, \method{} repairs the interface and is then left with a policy that holds the object without turning it; in four of six runs the gradient steps through the world model produced policies that the model rated near the source return and the hand did not, and the run ended where the relabelling had left it. The mixed target that defeated the method on the quadruped failed in the same place, so across three robots the weak spot is the second half of a mixed target, where the world model has been fine-tuned on data from a policy that does not yet perform the task. And no method adapted to an object of another shape. A square block is neither an interface change nor a small change of dynamics: the finger gait that turns a cylinder does not turn a block, and 30k steps were not enough for any method to find another one. On the hand, as on the humanoid, the source policy is expensive (\TrV{wave}{sourcesteps} steps), and what the method buys is again steps: training from scratch stands at \Tr{wave}{supermimicscratch}{final}\% after the common budget, but with five times the budget it ends at \Tr{wave}{longsupermimicscratch}{final}\%, above \method{}'s \Tr{wave}{full}{final}\% with one fifth of the steps (Table~\ref{tab:hand}); the hand is another case in which the method's advantage is in the steps and not in a level that training cannot reach.

\paragraph{What the check beyond robots does and does not show.}
The four systems of \S\ref{sec:systems} were a check that nothing in the method depends on the plant being a robot, and we do not count them among the results of this paper. They show that the pipeline runs unchanged on a chemical plant, a toy patient, a gene circuit and an epidemic model, and that the interface check carries over without exception (\TrV{all}{ifacetrue} of \TrV{all}{ifaceruns} runs). They do not show that this is a good way to adapt a controller in those fields: the systems are small, training from scratch catches up within the budget on \TrV{all}{nscratch} of the four, and random programs screened by the world model end within two points of \method{} on all of them.

\paragraph{Limitations.}
\emph{Simulation only.} Every result is from MuJoCo; ``ten minutes of robot time'' means simulated time. On hardware a test episode that ends in a fall has a cost that a step count does not show, and the first rounds of every method here consist mostly of falls.

\emph{Two tasks, one source policy each, targets of our own design.} We study forward walking on flat ground and, on the hand, turning one object about one axis, with one source policy per robot family and targets that we constructed: eight for the quadruped, six for the humanoid and seven for the hand. The hand task is in-hand reorientation in its simplest form, with the object resting on a pedestal and no vision or touch; it says little about manipulation in general. The method was developed on the quadruped targets only, and nothing was retuned for the humanoid or the hand; but the size of the humanoid's two dynamics changes was reduced once, after a development run in which \method{} failed on the first choice (\S\ref{sec:hum}). On the quadrupeds, the targets were used in development: the size of the probe, the alternation of agent rounds and chunks, and the reset tolerance of the loop were all chosen while looking at development runs on some of these same targets. The seeds we report were not, except for one decision: the rule that an adopted interface hypothesis relabels the policy was added after the first complete grid had shown the first version failing on Miswired\,$+$\,soft, and \method{} was then rerun on the same seeds (Appendix~\ref{app:v1}). We have no held-out target, so the results describe how the procedure does on this family of changes, not how it generalises to a new kind of change.

\emph{A small task with a strong scratch baseline.} At our scale a walking policy for the quadruped task can be trained from nothing in a few tens of thousands of steps (Table~\ref{tab:main}). The room in which transfer of any kind can help is therefore narrow, and it lies in the first third of the budget. The humanoid is the one data point we have on a task where training from scratch costs more: there it needs about three times the budget and still ends \Hum{long}{gap} points lower (\S\ref{sec:hum}). One robot and six targets do not settle how the comparison changes as the task gets harder.

\emph{Reimplementations.} The gradient loop is our own reimplementation of the SuperMimic recipe on a laptop, with the deviations of Appendix~\ref{app:supermimic}; nothing here measures the original system. ``Agents + simulator'' is our implementation of the agents-edit-weights recipe and not a reproduction of a published agent system; a stronger agent harness might do better than ours on the dynamics targets.

\emph{Three seeds, six for the main quadruped comparison.} The main comparison was replicated on three fresh seeds with reading rules fixed in advance, and the five claims tested held (Appendix~\ref{app:rep}); its headline numbers therefore rest on six seeds. The ablations, the humanoid, the hand and the four systems that are not robots rest on three. Standard deviations over three seeds are rough, and several differences between variants in \S\ref{sec:exp:ablation} are within them. On Miswired\,$+$\,soft a difference that held for every one of the three seeds did not survive five further seeds. The other differences between variants that we draw conclusions from also hold for every seed, on targets where we saw no bimodal outcomes, and they rest on the same number of runs.

\emph{The language model.} All agents use one model, \llmname. Its replies are not deterministic and cannot be reproduced exactly; we log every call. The model may also know the joint conventions of the Unitree robots from its training data. For the Go1 and A1 this does not matter, since their spec sheets state the joint order, and the miswired targets are faults of our own invention; but we have not tested robots that such a model has never read about.

\emph{Replies that the harness could not read.} A reply of an agent has to be one JSON object, and a reply that is not gets a single retry. \Unr{all}{unread} of \Unr{all}{modify} replies of the Modify agent failed this test, and in \Unr{all}{empty} of \Unr{all}{rounds} rounds the retry failed as well and the round ended without a program (Appendix~\ref{app:prompts}). This is a defect of our harness and it affects every method that uses agents; on the humanoid it cost \method{} the true mapping in \Hum{iface}{unreadtruth} runs (\S\ref{sec:hum}). We found it after all runs had finished, and we did not repair the parser and run again.

\emph{A hand-written edit language.} The operations were written for an MLP policy and for the interface changes we expected: permutations and sign flips of joints. The free interface check works because for exactly these operations the relabelling of the world model is exact. A changed sensor scale, a missing joint or a different number of legs would need new operations and, for the check, a relabelling that is no longer exact.

\emph{The world model's returns cannot be taken at face value.} Outside interface hypotheses the model ranks candidate programs usefully on most targets, but on two of them its ranking carries no information or points the wrong way, and in the first round on the mixed targets its imagined returns are wrong by an order of magnitude (\S\ref{sec:exp:inside}). The simulator test and the guard on the loop exist because of this, and both cost simulator steps. The hedge slot exists for the same reason and never produced an incumbent by itself.

\paragraph{Acknowledgments and disclosure.}
An AI coding assistant was used heavily for the implementation, for running the experiments and for drafting the text. All tables and figures are generated by the released code from the raw result files. The author takes responsibility for the content.

{\small
\bibliographystyle{plainnat}
\bibliography{refs}

\begin{thebibliography}{32}
\providecommand{\natexlab}[1]{#1}
\providecommand{\url}[1]{\texttt{#1}}
\expandafter\ifx\csname urlstyle\endcsname\relax
  \providecommand{\doi}[1]{doi: #1}\else
  \providecommand{\doi}{doi: \begingroup \urlstyle{rm}\Url}\fi

\bibitem[Chen(2026)]{chen2026blinkmimic}
Fuyi Chen.
\newblock {BlinkMimic}: Training a humanoid motion tracker in minutes on a
  single {GPU}.
\newblock \emph{arXiv preprint arXiv:2611.16422}, 2026.

\bibitem[Coelho and Solowjow(2026)]{coelho2026weightspace}
Kyle Coelho and Eugen Solowjow.
\newblock Weight-space programming for targeted repair of robot foundation
  models.
\newblock \emph{arXiv preprint arXiv:2611.31715}, 2026.

\bibitem[Cully et~al.(2015)Cully, Clune, Tarapore, and Mouret]{cully2015adapt}
Antoine Cully, Jeff Clune, Danesh Tarapore, and Jean-Baptiste Mouret.
\newblock Robots that can adapt like animals.
\newblock \emph{Nature}, 521:\penalty0 503--507, 2015.

\bibitem[Dang and Edelkamp(2026)]{dang2026trust}
Xuzhe Dang and Stefan Edelkamp.
\newblock Trust what repeats: Capped world-model policy gradients for humanoid
  motion tracking.
\newblock \emph{arXiv preprint arXiv:2611.27648}, 2026.

\bibitem[Elowitz and Leibler(2000)]{elowitz2000repressilator}
Michael~B. Elowitz and Stanislas Leibler.
\newblock A synthetic oscillatory network of transcriptional regulators.
\newblock \emph{Nature}, 403:\penalty0 335--338, 2000.

\bibitem[Ge et~al.(2026)Ge, Wang, Jia, Han, Shi, Zhou, and
  Huang]{ge2026koopman}
Haizhou Ge, Mengshuo Wang, Yufei Jia, Lei Han, Lu~Shi, Guyue Zhou, and Ruqi
  Huang.
\newblock Why {Koopman} structure does not help differentiable world models for
  humanoid whole-body tracking.
\newblock \emph{arXiv preprint arXiv:2611.00951}, 2026.

\bibitem[Gupta et~al.(2022)Gupta, Fan, Ganguli, and
  Fei-Fei]{gupta2022metamorph}
Agrim Gupta, Linxi Fan, Surya Ganguli, and Li~Fei-Fei.
\newblock {MetaMorph}: Learning universal controllers with transformers.
\newblock In \emph{International Conference on Learning Representations
  (ICLR)}, 2022.

\bibitem[Hafner et~al.(2020)Hafner, Lillicrap, Ba, and
  Norouzi]{hafner2020dreamer}
Danijar Hafner, Timothy Lillicrap, Jimmy Ba, and Mohammad Norouzi.
\newblock Dream to control: Learning behaviors by latent imagination.
\newblock In \emph{International Conference on Learning Representations
  (ICLR)}, 2020.

\bibitem[Hansen and Ostermeier(2001)]{hansen2001cma}
Nikolaus Hansen and Andreas Ostermeier.
\newblock Completely derandomized self-adaptation in evolution strategies.
\newblock \emph{Evolutionary Computation}, 9\penalty0 (2):\penalty0 159--195,
  2001.

\bibitem[Heess et~al.(2015)Heess, Wayne, Silver, Lillicrap, Tassa, and
  Erez]{heess2015svg}
Nicolas Heess, Greg Wayne, David Silver, Timothy Lillicrap, Yuval Tassa, and
  Tom Erez.
\newblock Learning continuous control policies by stochastic value gradients.
\newblock In \emph{Advances in Neural Information Processing Systems
  (NeurIPS)}, 2015.

\bibitem[Huang et~al.(2020)Huang, Mordatch, and Pathak]{huang2020smp}
Wenlong Huang, Igor Mordatch, and Deepak Pathak.
\newblock One policy to control them all: Shared modular policies for
  agent-agnostic control.
\newblock In \emph{International Conference on Machine Learning (ICML)}, 2020.

\bibitem[Ilharco et~al.(2023)Ilharco, Ribeiro, Wortsman, Gururangan, Schmidt,
  Hajishirzi, and Farhadi]{ilharco2023taskarith}
Gabriel Ilharco, Marco~Tulio Ribeiro, Mitchell Wortsman, Suchin Gururangan,
  Ludwig Schmidt, Hannaneh Hajishirzi, and Ali Farhadi.
\newblock Editing models with task arithmetic.
\newblock In \emph{International Conference on Learning Representations
  (ICLR)}, 2023.

\bibitem[Janner et~al.(2019)Janner, Fu, Zhang, and Levine]{janner2019mbpo}
Michael Janner, Justin Fu, Marvin Zhang, and Sergey Levine.
\newblock When to trust your model: Model-based policy optimization.
\newblock In \emph{Advances in Neural Information Processing Systems
  (NeurIPS)}, 2019.

\bibitem[Kermack and McKendrick(1927)]{kermack1927epidemics}
William~Ogilvy Kermack and Anderson~Gray McKendrick.
\newblock A contribution to the mathematical theory of epidemics.
\newblock \emph{Proceedings of the Royal Society of London. Series A},
  115\penalty0 (772):\penalty0 700--721, 1927.

\bibitem[Kumar et~al.(2021)Kumar, Fu, Pathak, and Malik]{kumar2021rma}
Ashish Kumar, Zipeng Fu, Deepak Pathak, and Jitendra Malik.
\newblock {RMA}: Rapid motor adaptation for legged robots.
\newblock In \emph{Robotics: Science and Systems (RSS)}, 2021.

\bibitem[Liao et~al.(2026)Liao, Shao, Long, Zakka, Horowitz, Abbeel, and
  Sreenath]{liao2026supermimic}
Qiayuan Liao, Yiyang Shao, Junfeng Long, Kevin Zakka, Roberto Horowitz, Pieter
  Abbeel, and Koushil Sreenath.
\newblock {SuperMimic}: Scaling humanoid whole-body control with one
  differentiable world model.
\newblock In \emph{Conference on Robot Learning (CoRL)}, 2026.
\newblock arXiv:2610.28480.

\bibitem[Lu and Chen(2026)]{lu2026nablamimic}
Weyl Lu and Yubei Chen.
\newblock {$\nabla$Mimic}: Ultra-efficient humanoid control with differentiable
  simulation.
\newblock \emph{arXiv preprint arXiv:2610.41654}, 2026.

\bibitem[Ma et~al.(2024)Ma, Liang, Wang, Huang, Bastani, Jayaraman, Zhu, Fan,
  and Anandkumar]{ma2024eureka}
Yecheng~Jason Ma, William Liang, Guanzhi Wang, De-An Huang, Osbert Bastani,
  Dinesh Jayaraman, Yuke Zhu, Linxi Fan, and Anima Anandkumar.
\newblock Eureka: Human-level reward design via coding large language models.
\newblock In \emph{International Conference on Learning Representations
  (ICLR)}, 2024.

\bibitem[Meng et~al.(2022)Meng, Bau, Andonian, and Belinkov]{meng2022rome}
Kevin Meng, David Bau, Alex Andonian, and Yonatan Belinkov.
\newblock Locating and editing factual associations in {GPT}.
\newblock In \emph{Advances in Neural Information Processing Systems
  (NeurIPS)}, 2022.

\bibitem[Nagabandi et~al.(2019)Nagabandi, Clavera, Liu, Fearing, Abbeel,
  Levine, and Finn]{nagabandi2019adapt}
Anusha Nagabandi, Ignasi Clavera, Simin Liu, Ronald~S. Fearing, Pieter Abbeel,
  Sergey Levine, and Chelsea Finn.
\newblock Learning to adapt in dynamic, real-world environments through
  meta-reinforcement learning.
\newblock In \emph{International Conference on Learning Representations
  (ICLR)}, 2019.

\bibitem[Peng et~al.(2018)Peng, Abbeel, Levine, and van~de
  Panne]{peng2018deepmimic}
Xue~Bin Peng, Pieter Abbeel, Sergey Levine, and Michiel van~de Panne.
\newblock {DeepMimic}: Example-guided deep reinforcement learning of
  physics-based character skills.
\newblock \emph{ACM Transactions on Graphics (SIGGRAPH)}, 37\penalty0 (4),
  2018.

\bibitem[Ros and Hansen(2008)]{ros2008sepcma}
Raymond Ros and Nikolaus Hansen.
\newblock A simple modification in {CMA-ES} achieving linear time and space
  complexity.
\newblock In \emph{Parallel Problem Solving from Nature (PPSN)}, 2008.

\bibitem[Rudin et~al.(2022)Rudin, Hoeller, Reist, and Hutter]{rudin2022walk}
Nikita Rudin, David Hoeller, Philipp Reist, and Marco Hutter.
\newblock Learning to walk in minutes using massively parallel deep
  reinforcement learning.
\newblock In \emph{Conference on Robot Learning (CoRL)}, 2022.

\bibitem[Schulman et~al.(2017)Schulman, Wolski, Dhariwal, Radford, and
  Klimov]{schulman2017ppo}
John Schulman, Filip Wolski, Prafulla Dhariwal, Alec Radford, and Oleg Klimov.
\newblock Proximal policy optimization algorithms.
\newblock \emph{arXiv preprint arXiv:1707.06347}, 2017.

\bibitem[Shinn et~al.(2023)Shinn, Cassano, Gopinath, Narasimhan, and
  Yao]{shinn2023reflexion}
Noah Shinn, Federico Cassano, Ashwin Gopinath, Karthik Narasimhan, and Shunyu
  Yao.
\newblock Reflexion: Language agents with verbal reinforcement learning.
\newblock In \emph{Advances in Neural Information Processing Systems
  (NeurIPS)}, 2023.

\bibitem[Sutton(1991)]{sutton1991dyna}
Richard~S. Sutton.
\newblock Dyna, an integrated architecture for learning, planning, and
  reacting.
\newblock \emph{ACM SIGART Bulletin}, 2\penalty0 (4):\penalty0 160--163, 1991.

\bibitem[Todorov et~al.(2012)Todorov, Erez, and Tassa]{todorov2012mujoco}
Emanuel Todorov, Tom Erez, and Yuval Tassa.
\newblock {MuJoCo}: A physics engine for model-based control.
\newblock In \emph{IEEE/RSJ International Conference on Intelligent Robots and
  Systems (IROS)}, 2012.

\bibitem[Xu et~al.(2022)Xu, Makoviychuk, Narang, Ramos, Matusik, Garg, and
  Macklin]{xu2022shac}
Jie Xu, Viktor Makoviychuk, Yashraj Narang, Fabio Ramos, Wojciech Matusik,
  Animesh Garg, and Miles Macklin.
\newblock Accelerated policy learning with parallel differentiable simulation.
\newblock In \emph{International Conference on Learning Representations
  (ICLR)}, 2022.

\bibitem[Yu et~al.(2020)Yu, Thomas, Yu, Ermon, Zou, Levine, Finn, and
  Ma]{yu2020mopo}
Tianhe Yu, Garrett Thomas, Lantao Yu, Stefano Ermon, James Zou, Sergey Levine,
  Chelsea Finn, and Tengyu Ma.
\newblock {MOPO}: Model-based offline policy optimization.
\newblock In \emph{Advances in Neural Information Processing Systems
  (NeurIPS)}, 2020.

\bibitem[Yuksekgonul et~al.(2024)Yuksekgonul, Bianchi, Boen, Liu, Huang,
  Guestrin, and Zou]{yuksekgonul2024textgrad}
Mert Yuksekgonul, Federico Bianchi, Joseph Boen, Sheng Liu, Zhi Huang, Carlos
  Guestrin, and James Zou.
\newblock {TextGrad}: Automatic ``differentiation'' via text.
\newblock \emph{arXiv preprint arXiv:2406.07496}, 2024.

\bibitem[Zakka et~al.(2022)Zakka, Tassa, and {MuJoCo Menagerie
  Contributors}]{zakka2022menagerie}
Kevin Zakka, Yuval Tassa, and {MuJoCo Menagerie Contributors}.
\newblock {MuJoCo Menagerie}: A collection of high-quality simulation models
  for {MuJoCo}.
\newblock \url{https://github.com/google-deepmind/mujoco_menagerie}, 2022.

\bibitem[Zhang et~al.(2026)Zhang, Wang, and Lin]{zhang2026debug}
Jusheng Zhang, Keze Wang, and Liang Lin.
\newblock Can {LLMs} debug robots by editing their weights?
\newblock \emph{arXiv preprint arXiv:2611.09376}, 2026.

\end{thebibliography}
}

\appendix
\section{Robots, task and simulator interface}
\label{app:task}
All robot models are the unmodified MJCF files of MuJoCo Menagerie~\citep{zakka2022menagerie} (Unitree Go2, Go1 and A1), simulated with MuJoCo~\citep{todorov2012mujoco} at a physics step of 4\,ms; the policy acts every fifth step (50\,Hz). We replace the models' own actuators by one PD law for all robots, as is common for learned legged controllers~\citep{rudin2022walk}: joint $j$ is commanded to $q^{\mathrm{stand}}_j + 0.5\,a_j$ with $a_j \in [-1,1]$, the torque is $k_p (q^{\mathrm{des}}_j - q_j) - k_d \dot q_j$ with $k_p = 50$, $k_d = 0.5$, clipped to the torque limit of the motor in the model file. $q^{\mathrm{stand}}$ is hip $0$, thigh $0.9$, calf $-1.8$\,rad for all three robots.

The observation has 35 dimensions: trunk height, trunk orientation quaternion, twelve joint angles, linear and angular velocity of the trunk, twelve joint velocities. Joint angles, joint velocities and actions are listed in the robot's own joint order, which is (FL, FR, RL, RR) for the Go2 and (FR, FL, RR, RL) for the Go1 and the A1.

The task is to walk along $+x$ at $v^\star = 1$\,m/s. The reward per step is
\[
r = \mathrm{clip}\big(1 - |v_x - v^\star|, -1, 1\big) + 0.5\,[\text{alive}] - 0.5 v_y^2 - v_z^2 - 0.05(\omega_x^2 + \omega_y^2) - 0.1\,\omega_z^2 - (1 - u) - 0.02\lVert a \rVert^2 - 5\!\times\!10^{-5} \lVert \dot q \rVert^2 ,
\]
where $u$ is the cosine of the trunk's tilt. An episode ends when the trunk tilts by more than $60^\circ$ or its height drops below 0.16\,m, or after 1000 steps (20\,s). Standing still earns about 500 per episode; the source policy earns \srcret.

\section{Our small-scale SuperMimic loop and how it differs from the paper}
\label{app:supermimic}
The SuperMimic paper trains humanoid whole-body trackers on thousands of GPU-simulated environments. Our source policy is trained with 32 CPU environments and PyTorch on a laptop GPU. We kept the structure of the algorithm (alternating collection, $k{=}8$-step autoregressive model fitting, $H{=}32$-step BPTT with a survival-weighted return and a critic at the horizon, a critic trained on $\lambda$-returns of imagined transitions with five epochs of four minibatches, gradient clipping to global norm 1 followed by element-wise clipping to 0.1, Adam with $\beta=(0.9,0.95)$ for the policy, $\gamma = 0.99$, $\lambda = 0.95$). The following differs; we list it because every item is a place where our numbers say nothing about the original method.
\begin{itemize}
\item \textbf{Scale.} World model: MLP with three hidden layers of 512 units (paper: 2048), SiLU. Policy: 256--256, ELU. Critic: 256--128. 2048 simulator steps per iteration, 32 policy updates and 128 model updates per iteration.
\item \textbf{Learning rates and noise.} $10^{-3}$ for the model, $5\times10^{-4}$ for policy and critic (paper: $2\times10^{-4}$ throughout), four model updates per policy update, action noise $\mathcal{N}(0,0.2^2)$ (paper: $0.1^2$).
\item \textbf{Analytic reward and termination, plus a hazard head.} The model predicts the normalised state change. The reward of Appendix~\ref{app:task} and the termination rule are computed from the predicted next state, the latter with smooth indicator functions so that the survival weight stays differentiable. Falls are rare, abrupt events that the dynamics network alone does not foresee; a small head trained on real states predicts whether the real episode ends within the next eight steps, and its output is combined with the analytic termination probability.
\item \textbf{State box.} Predicted states are clamped to the bounding box of the training data (with a margin).
\item \textbf{Critic stabilisation.} An exponential-moving-average target critic (0.98) and clipping of the value targets; the paper uses neither.
\item \textbf{A saturation penalty} of $0.01$ on the squared pre-$\tanh$ output beyond $\pm 2$.
\end{itemize}

\begin{figure}[h]
\centering
\includegraphics[width=0.55\textwidth]{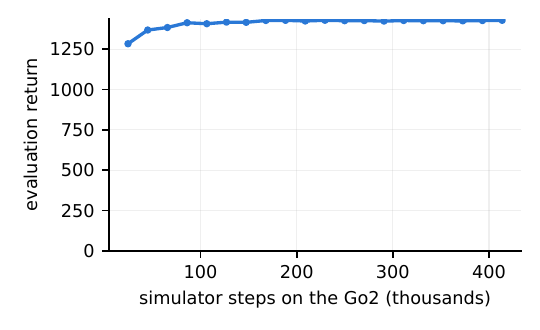}
\caption{Evaluation return of the Go2 source policy during training (8 episodes every 10 iterations).}
\label{fig:source}
\end{figure}

\paragraph{The source policy.}
One training run of 200 iterations (\srcsteps{} simulator steps, about 20 minutes on the laptop) gave the Go2 policy used throughout (Figure~\ref{fig:source}). Evaluated on 16 start states that were used for nothing else, it scores \srcret{} $\pm$ \srcstd{} with all episodes running the full 20\,s at a mean forward speed of \srcvel\,m/s.

\paragraph{Hyper-parameters of the loop (source training).} Fine-tuning on a target, in the SuperMimic fine-tuning baseline and in the chunks of \method's guarded gradient loop alike, uses the same values except 16 environments (1024 simulator steps per iteration) and a policy learning rate of $10^{-4}$.\\[4pt]

{\footnotesize{\centering\footnotesize
\begin{tabular}{@{}ll@{\hspace{18pt}}ll@{\hspace{18pt}}ll@{}}
\toprule
parameter & value & parameter & value & parameter & value \\
\midrule
\texttt{n\_envs} & 32 & \texttt{wm\_term\_frac} & 0.0 & \texttt{norm\_ema} & 0.02 \\
\texttt{steps\_per\_iter} & 64 & \texttt{H} & 32 & \texttt{use\_critic} & True \\
\texttt{updates\_per\_iter} & 32 & \texttt{pi\_batch} & 1024 & \texttt{critic\_ema} & 0.98 \\
\texttt{wm\_per\_update} & 4 & \texttt{pi\_lr} & 0.0005 & \texttt{v\_min} & -400.0 \\
\texttt{warmup\_steps} & 4096 & \texttt{v\_lr} & 0.0005 & \texttt{v\_max} & 800.0 \\
\texttt{warmup\_wm\_updates} & 300 & \texttt{gamma} & 0.99 & \texttt{pre\_reg} & 0.01 \\
\texttt{replay\_cap} & 400000 & \texttt{lam} & 0.95 & \texttt{eval\_every} & 10 \\
\texttt{k} & 8 & \texttt{act\_noise} & 0.2 & \texttt{eval\_episodes} & 8 \\
\texttt{wm\_batch} & 1024 & \texttt{critic\_epochs} & 5 &  &  \\
\texttt{wm\_lr} & 0.001 & \texttt{critic\_minibatches} & 4 &  &  \\
\bottomrule
\end{tabular}
\par}
}

\section{Target robots}
\label{app:morph}
The text below is the spec sheet of each target exactly as the agents receive it. For the two miswired targets the spec sheet deliberately does not say what is wrong: the true fault is that the motor cables of the front-right and rear-left legs are swapped and the rear-right hip motor is mounted reversed.

\medskip\noindent\textbf{Unitree Go1 (\texttt{go1}).}\par\nobreak
\begin{lstlisting}
- this is a different robot: Unitree Go1 (the source robot is a Unitree Go2)
- its interface lists the joints in a different order. BOTH the joint blocks of the observation (q[j] at obs[5+j], qd[j] at obs[23+j]) and the action channels use this robot's own order:
    0: FR_hip (index 3 on the source robot); 1: FR_thigh (index 4 on the source robot); 2: FR_calf (index 5 on the source robot); 3: FL_hip (index 0 on the source robot); 4: FL_thigh (index 1 on the source robot); 5: FL_calf (index 2 on the source robot); 6: RR_hip (index 9 on the source robot); 7: RR_thigh (index 10 on the source robot); 8: RR_calf (index 11 on the source robot); 9: RL_hip (index 6 on the source robot); 10: RL_thigh (index 7 on the source robot); 11: RL_calf (index 8 on the source robot)
- total mass 12.7 kg (source 15.2 kg)
- hip joints: torque limit 23.7 N m (source 23.7), joint damping 1.0 (source 2.0), range [-0.86, 0.86] rad (source [-1.05, 1.05])
- thigh joints: torque limit 23.7 N m (source 23.7), joint damping 2.0 (source 2.0), range [-0.69, 4.50] rad (source [-1.57, 3.49])
- calf joints: torque limit 35.5 N m (source 45.4), joint damping 2.0 (source 2.0), range [-2.82, -0.89] rad (source [-2.72, -0.84])
- thigh length 0.213 m (source 0.213 m); same nominal standing pose (hip 0, thigh 0.9, calf -1.8 rad) and PD gains
\end{lstlisting}
\medskip\noindent\textbf{Unitree A1 (\texttt{a1}).}\par\nobreak
\begin{lstlisting}
- this is a different robot: Unitree A1 (the source robot is a Unitree Go2)
- its interface lists the joints in a different order. BOTH the joint blocks of the observation (q[j] at obs[5+j], qd[j] at obs[23+j]) and the action channels use this robot's own order:
    0: FR_hip (index 3 on the source robot); 1: FR_thigh (index 4 on the source robot); 2: FR_calf (index 5 on the source robot); 3: FL_hip (index 0 on the source robot); 4: FL_thigh (index 1 on the source robot); 5: FL_calf (index 2 on the source robot); 6: RR_hip (index 9 on the source robot); 7: RR_thigh (index 10 on the source robot); 8: RR_calf (index 11 on the source robot); 9: RL_hip (index 6 on the source robot); 10: RL_thigh (index 7 on the source robot); 11: RL_calf (index 8 on the source robot)
- total mass 12.5 kg (source 15.2 kg)
- hip joints: torque limit 33.5 N m (source 23.7), joint damping 1.0 (source 2.0), range [-0.80, 0.80] rad (source [-1.05, 1.05])
- thigh joints: torque limit 33.5 N m (source 23.7), joint damping 2.0 (source 2.0), range [-1.05, 4.19] rad (source [-1.57, 3.49])
- calf joints: torque limit 33.5 N m (source 45.4), joint damping 2.0 (source 2.0), range [-2.70, -0.92] rad (source [-2.72, -0.84])
- thigh length 0.200 m (source 0.213 m); same nominal standing pose (hip 0, thigh 0.9, calf -1.8 rad) and PD gains
\end{lstlisting}
\medskip\noindent\textbf{Go2, miswired motors (\texttt{miswired}).}\par\nobreak
\begin{lstlisting}
- wiring fault, not documented: the robot came back from a repair; the cables of some motors may be swapped between joints and some motors may be mounted reversed. Which ones is unknown. The sensors (observations) are NOT affected.
\end{lstlisting}
\medskip\noindent\textbf{Go2, 20 kg payload (\texttt{payload}).}\par\nobreak
\begin{lstlisting}
- a 20 kg payload is strapped on top of the trunk: total mass 35.2 kg instead of 15.2 kg, centre of mass higher
\end{lstlisting}
\medskip\noindent\textbf{Go2, half PD gain (\texttt{softgain}).}\par\nobreak
\begin{lstlisting}
- the joint PD loops run with kp 25, kd 0.5 instead of kp 50, kd 0.5: the same position error now produces 0.50x the torque
\end{lstlisting}
\medskip\noindent\textbf{Go2, one leg at 5\% torque (\texttt{weakleg}).}\par\nobreak
\begin{lstlisting}
- joint 6 (RL_hip): torque limit 1.2 N m instead of 23.7 N m (weak motor)
- joint 7 (RL_thigh): torque limit 1.2 N m instead of 23.7 N m (weak motor)
- joint 8 (RL_calf): torque limit 2.3 N m instead of 45.4 N m (weak motor)
\end{lstlisting}
\medskip\noindent\textbf{Go1, half PD gain (\texttt{go1\_soft}).}\par\nobreak
\begin{lstlisting}
- this is a different robot: Unitree Go1 (the source robot is a Unitree Go2)
- its interface lists the joints in a different order. BOTH the joint blocks of the observation (q[j] at obs[5+j], qd[j] at obs[23+j]) and the action channels use this robot's own order:
    0: FR_hip (index 3 on the source robot); 1: FR_thigh (index 4 on the source robot); 2: FR_calf (index 5 on the source robot); 3: FL_hip (index 0 on the source robot); 4: FL_thigh (index 1 on the source robot); 5: FL_calf (index 2 on the source robot); 6: RR_hip (index 9 on the source robot); 7: RR_thigh (index 10 on the source robot); 8: RR_calf (index 11 on the source robot); 9: RL_hip (index 6 on the source robot); 10: RL_thigh (index 7 on the source robot); 11: RL_calf (index 8 on the source robot)
- total mass 12.7 kg (source 15.2 kg)
- hip joints: torque limit 23.7 N m (source 23.7), joint damping 1.0 (source 2.0), range [-0.86, 0.86] rad (source [-1.05, 1.05])
- thigh joints: torque limit 23.7 N m (source 23.7), joint damping 2.0 (source 2.0), range [-0.69, 4.50] rad (source [-1.57, 3.49])
- calf joints: torque limit 35.5 N m (source 45.4), joint damping 2.0 (source 2.0), range [-2.82, -0.89] rad (source [-2.72, -0.84])
- thigh length 0.213 m (source 0.213 m); same nominal standing pose (hip 0, thigh 0.9, calf -1.8 rad) and PD gains
- the joint PD loops run with kp 25, kd 0.5 instead of kp 50, kd 0.5: the same position error now produces 0.50x the torque
\end{lstlisting}
\medskip\noindent\textbf{Go2, miswired motors and half PD gain (\texttt{miswired\_soft}).}\par\nobreak
\begin{lstlisting}
- the joint PD loops run with kp 25, kd 0.5 instead of kp 50, kd 0.5: the same position error now produces 0.50x the torque
- wiring fault, not documented: the robot came back from a repair; the cables of some motors may be swapped between joints and some motors may be mounted reversed. Which ones is unknown. The sensors (observations) are NOT affected.
\end{lstlisting}

\clearpage
\section{The procedure in full}
\label{app:arch}
\begin{figure}[H]
\centering
\includegraphics[width=\textwidth]{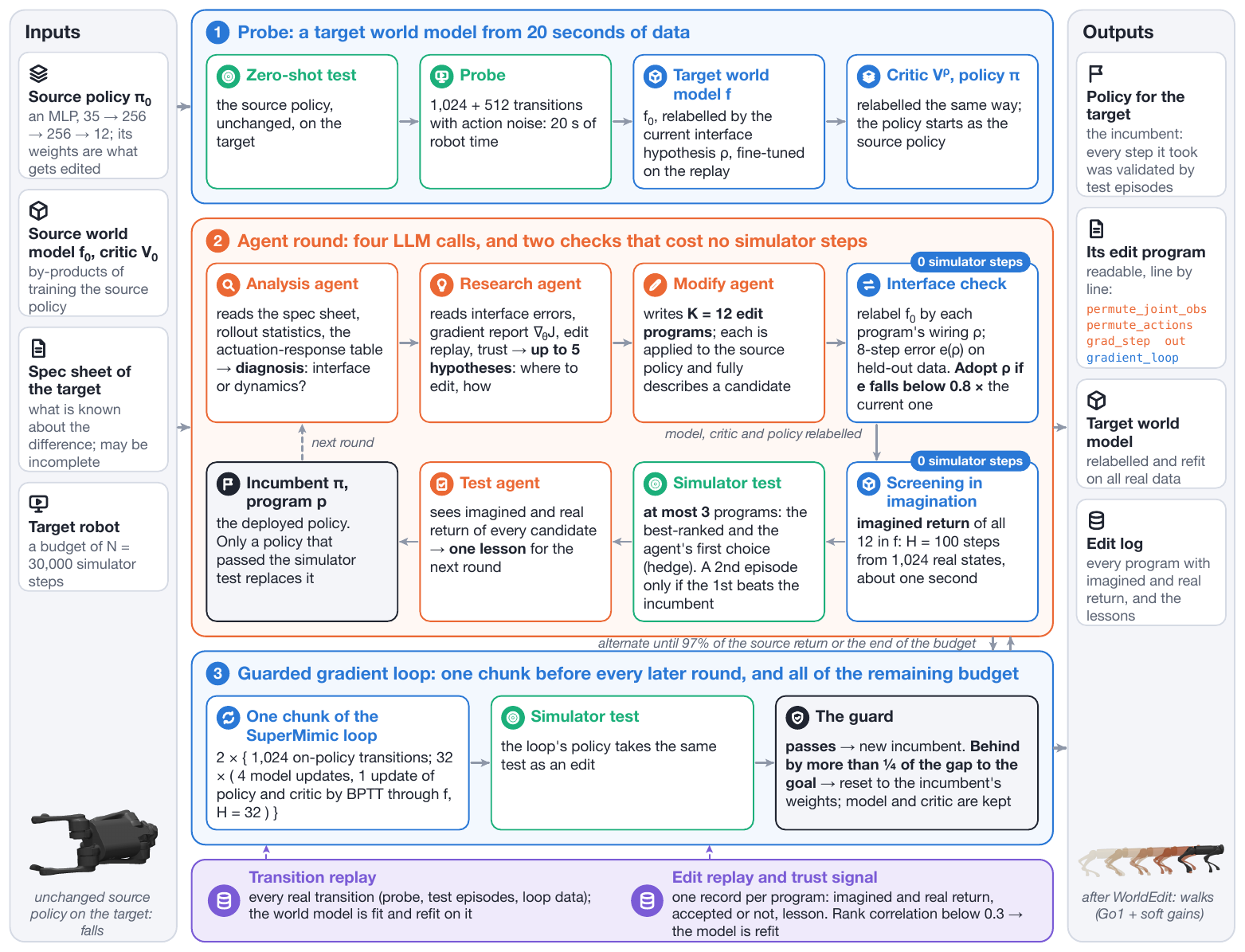}
\caption{The whole procedure of \method{}, box by box (Figure~\ref{fig:framework} is the short form). Agents (orange) decide where and how to edit the weights of the source policy, by writing programs in a small edit language. The world model (blue) does three jobs for them at no simulator cost: it checks interface hypotheses against logged transitions, it scores every program in imagination, and it supplies gradients. The simulator (green) tests at most three programs per round. Between agent rounds the same model drives a chunk of gradient-based policy optimisation (3), whose result has to pass the same simulator test as an edit. Two replays (purple) connect the parts. The robot pictures are rollouts on Go1\,+\,soft gains before and after.}
\label{fig:arch}
\end{figure}

Figure~\ref{fig:arch} draws every step of Algorithm~\ref{alg:worldedit} as a box, with the numbers that Section~\ref{sec:method} gives in the text.

\section{The edit language}
\label{app:dsl}
The text below is given verbatim to the research and modify agents. Programs are validated before execution (types, ranges, index bounds, at most twelve operations); invalid candidates are returned to the modify agent once with the error messages. A program that extends the incumbent's program is executed as its additional operations on top of the incumbent's weights, which gives the same result and keeps accepted \texttt{grad\_step} operations fixed.

\begin{lstlisting}
EDIT LANGUAGE (a program is a JSON list of 1-12 ops, applied in order to a copy of the ORIGINAL SOURCE policy)
- {"op":"permute_actions","perm":[12 ints]}           new action channel j outputs what channel perm[j] used to output (exact rewiring of the last layer)
- {"op":"permute_joint_obs","perm":[12 ints]}         the policy now reads at joint slot j (q[j] = obs[5+j] and qd[j] = obs[23+j]) what it used to read at joint slot perm[j] (exact rewiring of the first layer and of the input normalisation)
- {"op":"flip_actions","channels":[ints]}             negate those action channels (exact, tanh is odd)
- {"op":"scale","layer":"l0|l1|out","rows":[ints]|null,"cols":[ints]|null,"factor":f}   multiply W[rows,cols] by f (and bias[rows] when cols is null). For layer "out", rows are action channels and scaling a row scales the pre-tanh command (approximately the action gain). For layer "l0", cols are observation dims. -4<=f<=4
- {"op":"shift_bias","layer":"l0|l1|out","rows":[ints]|null,"delta":x}   add x to bias[rows]; on "out" this offsets the pre-tanh command of an action channel. -3<=x<=3
- {"op":"copy_rows","layer":"out","src":i,"dst":j,"alpha":a}   row j <- (1-a)*row j + a*row i (reuse one actuator's controller for another). 0<a<=1
- {"op":"obs_shift","dims":[ints],"delta":x}          the policy sees observation dims shifted by -x in raw units (obs_mean += x). Use when a quantity has a new nominal value, e.g. a taller body.
- {"op":"obs_scale","dims":[ints],"factor":f}         the policy sees deviations of those observation dims divided by f (obs_std *= f). 0.2<=f<=5
- {"op":"noise","layer":"l0|l1|out","rows":[ints]|null,"sigma":s,"seed":k}   Gaussian perturbation with std = s * std(selected weights). 0<s<=1
- {"op":"grad_step","layers":["l0","l1","out"] subset,"rows":[ints]|null,"step":s,"iters":n}   n ascent steps along the world-model gradient of the imagined return, restricted to the listed layers (rows restricts layer "out" to those action channels). Each step moves the selected weights by s * their norm. 0<s<=0.3, 1<=n<=20
- {"op":"gradient_loop","id":n}   a MARKER written by the system, never by you. Between your rounds a gradient loop (policy optimisation through the world model on fresh on-policy data, accepted only if a simulator test confirmed the gain) may update ALL weights of the current policy; the marker stands for that update inside the CURRENT PROGRAM. To build on the current policy, copy the CURRENT PROGRAM verbatim INCLUDING the marker and append your ops after it. A program without the marker, or with anything changed before it, is applied to the original source policy and loses that training (sometimes that is what you want, e.g. for a different interface hypothesis).
\end{lstlisting}

\section{Agent prompts}
\label{app:prompts}
Each call consists of the shared system prompt followed by the role prompt, and a user message assembled by the orchestrator from the items described in \S\ref{sec:method:agents}. Agents have no tools and no memory between calls other than what the orchestrator puts into the message. All calls go to \llmname{} through the vendor's command-line client in non-interactive mode, with tools disabled.

\paragraph{Replies that could not be read.} The orchestrator takes the text of a reply from its first opening brace to its last closing brace and parses it as one JSON object. If that fails, the same call is repeated once with a note that the reply could not be parsed; if the second reply fails too, the call returns nothing. For the Modify agent this means a round without a program: the round's simulator test is skipped and the gradient loop continues. Table~\ref{tab:replies} counts these events in the logged runs. Of the \Unr{all}{unread} unreadable replies of the Modify agent, \Unr{all}{several} held several complete JSON objects, typically a first attempt followed by the agent's own correction; the analysis below found them by matching braces. The counts are computed from the logs after the fact (\texttt{scripts/make\_replies.py}); no run was repeated with another parser.

\begin{table}[h]
\centering\small
\caption{Replies of the agents that were not one JSON object, and rounds that ended without a program because the retry failed too. All methods that use agents; the rows marked \method{} are the subset of the main method.}
\label{tab:replies}
\begin{tabular}{lrrrr}
\toprule
 & Modify replies & unreadable & rounds & without a program \\
\midrule
Quadrupeds, all methods with agents & \Unr{quad}{modify} & \Unr{quad}{unread} & \Unr{quad}{rounds} & \Unr{quad}{empty} \\
\quad of these, \method{} & \Unr{quadfull}{modify} & \Unr{quadfull}{unread} & \Unr{quadfull}{rounds} & \Unr{quadfull}{empty} \\
Humanoid, all methods with agents & \Unr{g1}{modify} & \Unr{g1}{unread} & \Unr{g1}{rounds} & \Unr{g1}{empty} \\
\quad of these, \method{} & \Unr{gfull}{modify} & \Unr{gfull}{unread} & \Unr{gfull}{rounds} & \Unr{gfull}{empty} \\
\midrule
Together & \Unr{all}{modify} & \Unr{all}{unread} & \Unr{all}{rounds} & \Unr{all}{empty} \\
\bottomrule
\end{tabular}
\end{table}

The other three agents were affected less: \Unr{all}{otherunread} of their \Unr{all}{other} replies were unreadable.

\medskip\noindent\textbf{Shared system prompt (all four roles).}\par\nobreak
\begin{lstlisting}
You are part of WorldEdit, a system that adapts a locomotion policy trained on a SOURCE robot to a different TARGET robot by editing the policy's weights instead of retraining it.

Source robot: Unitree Go2, a 15 kg quadruped. Four legs FL (front left), FR (front right), RL (rear left), RR (rear right); each leg has three joints: hip (abduction / adduction, swings the leg sideways), thigh (swings the leg forward / backward) and calf (knee). The robot faces +x; the left legs are at +y.
Task: walk along +x at 1.0 m/s. Reward per step: 1 - |vel_x - 1| (clipped to [-1, 1]) + 0.5 while alive - small penalties on sideways / vertical velocity, body rotation, tilt, action size and joint speed. Standing still earns about 0.5 per step, walking at 1 m/s about 1.3 to 1.5. An episode ends when the robot falls (trunk tilted more than 60 degrees, or trunk height below 0.16 m) or after 1000 steps (20 s).
Observation (35): [0] trunk_z, [1] quat_w, [2] quat_x, [3] quat_y, [4] quat_z, [5] q[0], [6] q[1], [7] q[2], [8] q[3], [9] q[4], [10] q[5], [11] q[6], [12] q[7], [13] q[8], [14] q[9], [15] q[10], [16] q[11], [17] vel_x, [18] vel_y, [19] vel_z, [20] angvel_x, [21] angvel_y, [22] angvel_z, [23] qd[0], [24] qd[1], [25] qd[2], [26] qd[3], [27] qd[4], [28] qd[5], [29] qd[6], [30] qd[7], [31] qd[8], [32] qd[9], [33] qd[10], [34] qd[11]. Velocities vel_* are in the world frame; q[j] and qd[j] are the angle and velocity of joint j.
Actions (12), each in [-1, 1]: joint position targets. Joint j is commanded to q_stand[j] + 0.5 * a[j] rad, where q_stand is the nominal standing pose (hip 0, thigh 0.9, calf -1.8), and a PD loop (kp 50, kd 0.5, torque-limited) tracks the target. The policy runs at 50 Hz.
Joint order of the SOURCE robot, used for q[j], qd[j] and action channel j: 0: FL_hip, 1: FL_thigh, 2: FL_calf, 3: FR_hip, 4: FR_thigh, 5: FR_calf, 6: RL_hip, 7: RL_thigh, 8: RL_calf, 9: RR_hip, 10: RR_thigh, 11: RR_calf.
Policy: a = tanh(out(elu(l1(elu(l0((obs - obs_mean) / obs_std)))))), layers l0 (256x35), l1 (256x256), out (12x256).
Be concrete and quantitative. Reply with one JSON object and nothing else.
\end{lstlisting}
\medskip\noindent\textbf{Role prompt: analysis agent.}\par\nobreak
\begin{lstlisting}
ROLE: analysis agent. From the target robot's spec sheet, rollout statistics of the current policy on the target robot and the actuation-response table (which action channel really moves which joint, estimated from logged data), diagnose why it underperforms. Separate interface problems (joint order, wiring, motor direction) from dynamics problems (mass, gains, torque limits).
Reply: {"diagnosis": "<=120 words", "failure_modes": ["..."], "suspect_channels": [ints], "suspect_obs_dims": [ints]}
\end{lstlisting}
\medskip\noindent\textbf{Role prompt: research agent.}\par\nobreak
\begin{lstlisting}
ROLE: research agent. Turn the diagnosis into testable hypotheses about WHERE in the policy to edit and HOW, using the evidence you are given (world-model gradient report and the replay of earlier edits, when present). Interface problems call for the exact structural ops (permute_joint_obs, permute_actions, flip_actions); state the full permutation explicitly and check its direction against the op's definition. Say which earlier edit families to avoid and whether imagination can be trusted.
Reply: {"hypotheses": [{"claim": "...", "where": "layer / channels / obs dims", "how": "edit family and rough magnitude"}], "avoid": ["..."], "trust_imagination": "high|medium|low"}  (at most 5 hypotheses)
\end{lstlisting}
\medskip\noindent\textbf{Role prompt: modify agent.}\par\nobreak
\begin{lstlisting}
ROLE: modify agent. Write candidate weight-edit programs. Every candidate is a COMPLETE program that is applied to the ORIGINAL SOURCE policy, not to the current policy. To build on the current policy, start from the CURRENT PROGRAM (copy its ops verbatim), then append ops or change parameters; never apply a permutation or flip twice. Cover different hypotheses and different magnitudes; include at least one cautious and one bold candidate; do not repeat programs the replay shows to have failed. List the candidates in your own order of confidence, most promising first.
Reply: {"candidates": [{"name": "short_id", "rationale": "<=25 words", "edit": [ops]}]}
\end{lstlisting}
\medskip\noindent\textbf{Role prompt: test agent.}\par\nobreak
\begin{lstlisting}
ROLE: test agent. You receive the candidates of this round with their imagined (world model) and real (simulator) returns. Judge what was learned.
Reply: {"lesson": "<=45 words, a rule the other agents should follow next round", "next_focus": "<=25 words"}
\end{lstlisting}

\section{\method{} hyper-parameters and variants}
\label{app:hparams}
{\footnotesize{\centering\footnotesize
\begin{tabular}{@{}ll@{\hspace{18pt}}ll@{\hspace{18pt}}ll@{}}
\toprule
parameter & value & parameter & value & parameter & value \\
\midrule
\texttt{use\_wm} & True & \texttt{K} & 12 & \texttt{max\_sim\_steps} & 30000 \\
\texttt{screen} & True & \texttt{m} & 3 & \texttt{patience} & 2 \\
\texttt{hedge} & True & \texttt{rounds} & 8 & \texttt{min\_gain} & 15.0 \\
\texttt{iface} & True & \texttt{val\_episodes} & 2 & \texttt{refit\_spearman} & 0.3 \\
\texttt{iface\_margin} & 0.8 & \texttt{probe\_steps} & 1024 & \texttt{refit\_updates} & 300 \\
\texttt{iface\_policy} & True & \texttt{init\_steps} & 4096 & \texttt{agent\_frac} & 0.5 \\
\texttt{hold\_steps} & 512 & \texttt{init\_noise} & 0.3 & \texttt{stop\_frac} & 0.97 \\
\texttt{grad\_tool} & True & \texttt{wm\_ft\_updates} & 1500 & \texttt{finish\_val\_every} & 2 \\
\texttt{edit\_replay} & True & \texttt{wm\_ft\_lr} & 0.0003 & \texttt{loop\_slack} & 0.25 \\
\texttt{finish} & True & \texttt{screen\_H} & 100 & \texttt{model} & sonnet \\
\texttt{proposer} & llm & \texttt{screen\_B} & 1024 &  &  \\
\bottomrule
\end{tabular}
\par}
}

\medskip
\noindent Variants used in the experiments (overrides of the defaults above):\\[4pt]
{\footnotesize\begin{tabular}{@{}ll@{}}
\toprule
variant & overrides \\
\midrule
\texttt{full} & (defaults) \\
\texttt{no\_screen} & screen=False \\
\texttt{no\_hedge} & hedge=False \\
\texttt{no\_iface} & iface=False \\
\texttt{iface\_wm\_only} & iface\_policy=False \\
\texttt{no\_grad} & grad\_tool=False \\
\texttt{no\_replay} & edit\_replay=False \\
\texttt{no\_finish} & finish=False \\
\texttt{no\_agents} & rounds=0 \\
\texttt{agentmimic} & use\_wm=False, screen=False, grad\_tool=False, finish=False, K=3 \\
\texttt{random\_edit} & proposer=random \\
\bottomrule
\end{tabular}
}

\section{The first version of the method, and what it got wrong}
\label{app:v1}
The first complete grid of experiments was run with a version of \method{} in which an adopted interface hypothesis relabelled the world model and the critic, but not the policy. A program with structural operations entered the policy in one way only: by passing the simulator test like any other program, that is, by scoring a higher return than the incumbent. On Miswired\,$+$\,soft this version ended at a return of \Ret{iface_wm_only}{miswired_soft}, far below relearning from scratch (\Ret{supermimic_scratch}{miswired_soft}).

The logs show why. In all three runs the interface check adopted the correct hypothesis in the first round, and the modify agent listed the pure interface program first. In the simulator that program scored \vOnePureMS{} in the three runs, against scores to beat of \vOneBarMS. With the gains still halved, the correctly wired robot falls within a second, as the miswired one does; where the unmodified policy happened to stay up for a while in its own test, it even scored more. No program containing the fix was ever accepted. The incumbent stayed the unmodified source policy, and the gradient loop started from a policy that spoke the wrong interface inside a model that had the right one. It ended with a robot that stays on its feet for the whole episode without walking (standing still scores about 500). On Go1\,$+$\,soft the pure interface program failed the test in the same way (\vOnePureGS{} against \vOneBarGS), but there the first version got through: in two runs a program that combined the relabelling with a \texttt{grad\_step} passed in the first round, and in the third the gradient loop relearned the interface by itself, which it can do for the left--right exchange of the Go1 and could not do for the miswired robot.

The error was a rule that asked the return to confirm something the return cannot see. We changed that one rule: an adopted hypothesis now relabels the policy as well, and the relabelled policy becomes the incumbent whatever its return (\S\ref{sec:method:iface}). We checked the change on a development seed, and then reran, once and with the same three seeds, everything that contains the changed code path: \method{} on all targets, all of its ablations, and the random-edit control on the one target where it had adopted a hypothesis (Miswired). The baselines and the variant without agents do not contain that code path and are from the first grid. Everything called \method{} in this paper is the second version. Table~\ref{tab:v1} shows both; the first version is also the row ``first version'' of the ablation tables. On the targets where no hypothesis is adopted (the three dynamics targets) the two versions execute the same code, and the difference between their rows is the run-to-run variation of the method with a nondeterministic language model.

\paragraph{What the change did and did not do.}
On Go1\,$+$\,soft the second version is faster and more regular: it reaches 80\% of the source return after \StepsEighty{full}{go1_soft} steps in all three runs, the first version after \StepsEighty{iface_wm_only}{go1_soft}, and its return after \earlyk{,}000 steps is \RetEarly{full}{go1_soft} against \RetEarly{iface_wm_only}{go1_soft} (mean over seeds; the first version's standard deviation there is 490, since one of its runs had to wait for the loop to relearn the interface). On the targets with an interface change only, the two versions end at the same returns (Table~\ref{tab:v1}), because there the relabelled policy passes the simulator test anyway.

On Miswired\,$+$\,soft the change removed the cause described above and not the failure. The relabelled policy is now the incumbent from the first round in all three runs, the gradient loop starts from it, and the run still ends at \Ret{full}{miswired_soft}, against \Ret{iface_wm_only}{miswired_soft} for the first version and \Ret{supermimic_scratch}{miswired_soft} for training from scratch. The development seed on which we had checked the change ended at 729, and none of the three reported seeds came near that. So the rule we changed was a real error, since it discarded a correct fix in every run, but it was not what keeps \method{} from solving this target. We did not change the method again. \S\ref{sec:exp:ablation} reports what the ablations and five further seeds say about this target: runs of the second version walk in a minority of seeds, and runs of the first version in none.

One consequence has to be stated plainly. The seeds of the final tables were unseen by every design decision except this one, which was made after looking at them.

\begin{table}[h]
\centering
\footnotesize
\setlength{\tabcolsep}{4.2pt}
\caption{The first version of \method{} (an adopted interface hypothesis relabels the world model and the critic only) next to the final one (it relabels the policy too), same three seeds.}
\label{tab:v1}
\resizebox{\textwidth}{!}{\begin{tabular}{lrrrrrrrrr}
\toprule
 & \multicolumn{3}{c}{interface} & \multicolumn{3}{c}{dynamics} & \multicolumn{2}{c}{both} &  \\
\cmidrule(lr){2-4}\cmidrule(lr){5-7}\cmidrule(lr){8-9}
 & Go1 & A1 & Miswired & $+$20 kg & Soft gains & Weak leg & Go1 $+$ soft & Miswired $+$ soft & \% src \\
\midrule
\multicolumn{10}{l}{\emph{Return after the 30k-step budget}} \\
WorldEdit (ours) & 1419 $\pm$ 0 & 1395 $\pm$ 7 & 1430 $\pm$ 0 & 1303 $\pm$ 73 & 1164 $\pm$ 91 & 1320 $\pm$ 64 & 1290 $\pm$ 13 & 378 $\pm$ 16 & 85\% \\
first version (hypothesis relabels the model only) & 1421 $\pm$ 2 & 1406 $\pm$ 4 & 1426 $\pm$ 1 & 1346 $\pm$ 15 & 1199 $\pm$ 105 & 1381 $\pm$ 5 & 1259 $\pm$ 25 & 313 $\pm$ 21 & 85\% \\
\midrule
\multicolumn{10}{l}{\emph{Return after 10k steps}} \\
WorldEdit (ours) & 1419 $\pm$ 0 & 1346 $\pm$ 9 & 1430 $\pm$ 0 & 664 $\pm$ 267 & 551 $\pm$ 412 & 1207 $\pm$ 113 & 1199 $\pm$ 21 & 172 $\pm$ 63 & 70\% \\
first version (hypothesis relabels the model only) & 1421 $\pm$ 2 & 1361 $\pm$ 6 & 1426 $\pm$ 1 & 1057 $\pm$ 385 & 784 $\pm$ 418 & 1229 $\pm$ 159 & 655 $\pm$ 490 & 206 $\pm$ 119 & 71\% \\
\midrule
\multicolumn{10}{l}{\emph{Simulator steps to 80\% of the source return (1144)}} \\
WorldEdit (ours) & 3.7k & 4.2k & 3.7k & 14.9k & 17.9k (2/3) & 9.1k & 7.5k & \,---\, &  \\
first version (hypothesis relabels the model only) & 3.7k & 6.2k & 3.7k & 7.1k & 16.5k (2/3) & 9.5k & 15.1k & \,---\, &  \\
\midrule
\multicolumn{10}{l}{\emph{Simulator steps to 90\% of the source return (1287)}} \\
WorldEdit (ours) & 3.7k & 4.2k & 3.7k & 16.1k (2/3) & \,---\, & 9.1k (2/3) & 26.9k (2/3) & \,---\, &  \\
first version (hypothesis relabels the model only) & 3.7k & 6.2k & 3.7k & 7.1k & 24.6k (1/3) & 9.5k & 10.0k (1/3) & \,---\, &  \\
\bottomrule
\end{tabular}
}
\end{table}

\section{Replication of the main comparison on fresh seeds}
\label{app:rep}
Every table of the body rests on seeds 1--3, and \S\ref{sec:exp:ablation} shows that on one target a difference which held for all three of them was chance. After the analysis of the paper was written we therefore ran the seven methods of the main comparison once more on all eight targets, with seeds \Rep{n}{seeds}, which no development run, reported run or follow-up run had used, and with no change to code, prompts or hyper-parameters (\Rep{n}{runs} runs). The claims under test and the rule for reading each were written down before the first of these runs was started; the note is released with the results. Table~\ref{tab:rep} sets the two headline columns for the fresh seeds next to the reported ones, and Table~\ref{tab:rep_targets} gives the fresh seeds per target.

\begin{table}[h]
\centering\small
\caption{Return of the deployed policy as a percentage of the source return, mean over the eight targets: the reported seeds, the three fresh seeds, and all six.}
\label{tab:rep}
\begin{tabular}{@{}lrrrrrr@{}}
\toprule
 & \multicolumn{3}{c}{after 10k steps} & \multicolumn{3}{c}{after 30k steps} \\ \cmidrule(lr){2-4}\cmidrule(l){5-7}
 & seeds 1--3 & fresh seeds & all six & seeds 1--3 & fresh seeds & all six \\
\midrule
WorldEdit (ours) & \textbf{70} & \textbf{74} & \textbf{72} & 85 & 85 & 85 \\ \midrule
Agents + simulator & 45 & 42 & 44 & 45 & 42 & 44 \\
SuperMimic loop, fine-tune & 45 & 41 & 43 & 58 & 47 & 53 \\
SuperMimic loop, scratch & 31 & 25 & 28 & \textbf{90} & \textbf{89} & \textbf{89} \\
CMA-ES, last layer & 30 & 24 & 27 & 43 & 38 & 41 \\
Random edits + world model & 50 & 53 & 51 & 67 & 71 & 69 \\
WorldEdit w/o agents (guarded loop only) & 48 & 42 & 45 & 68 & 63 & 65 \\
\bottomrule
\end{tabular}

\end{table}

\begin{table}[h]
\centering
\caption{The fresh seeds per target (mean $\pm$ standard deviation over three seeds), in the format of Tables~\ref{tab:main} and~\ref{tab:early}.}
\label{tab:rep_targets}
\resizebox{\textwidth}{!}{\begin{tabular}{@{}lrrrrrrrrr@{}}
\toprule
 & Go1 & A1 & Miswired & $+$20\,kg & Soft gains & Weak leg & Go1\,$+$\,soft & Miswired\,$+$\,soft & \% src \\
\midrule
\multicolumn{10}{@{}l}{\emph{Return after the 30k-step budget}} \\
WorldEdit (ours) & 1419 $\pm$ 0 & 1400 $\pm$ 8 & 1430 $\pm$ 0 & 1344 $\pm$ 35 & 1176 $\pm$ 156 & 1318 $\pm$ 57 & 1267 $\pm$ 56 & 403 $\pm$ 124 & 85\% \\
Agents + simulator & 1419 $\pm$ 0 & 1391 $\pm$ 22 & 1430 $\pm$ 0 & 148 $\pm$ 159 & 98 $\pm$ 62 & 74 $\pm$ 54 & 91 $\pm$ 0 & 169 $\pm$ 122 & 42\% \\
SuperMimic loop, fine-tune & 1427 $\pm$ 3 & 1406 $\pm$ 9 & 569 $\pm$ 233 & 811 $\pm$ 414 & 458 $\pm$ 358 & 524 $\pm$ 151 & 32 $\pm$ 17 & 187 $\pm$ 134 & 47\% \\
SuperMimic loop, scratch & 1376 $\pm$ 27 & 1355 $\pm$ 16 & 1399 $\pm$ 13 & 1283 $\pm$ 24 & 1095 $\pm$ 38 & 1330 $\pm$ 13 & 1228 $\pm$ 24 & 1140 $\pm$ 82 & 89\% \\
CMA-ES, last layer & 537 $\pm$ 136 & 387 $\pm$ 148 & 349 $\pm$ 8 & 898 $\pm$ 408 & 457 $\pm$ 103 & 985 $\pm$ 426 & 337 $\pm$ 37 & 410 $\pm$ 21 & 38\% \\
Random edits + world model & 1396 $\pm$ 5 & 1390 $\pm$ 3 & 792 $\pm$ 306 & 1354 $\pm$ 3 & 1182 $\pm$ 126 & 1395 $\pm$ 2 & 369 $\pm$ 30 & 266 $\pm$ 39 & 71\% \\
WorldEdit w/o agents (guarded loop only) & 1400 $\pm$ 10 & 1393 $\pm$ 6 & 654 $\pm$ 224 & 1290 $\pm$ 12 & 642 $\pm$ 458 & 1115 $\pm$ 293 & 345 $\pm$ 48 & 386 $\pm$ 13 & 63\% \\
\midrule
\multicolumn{10}{@{}l}{\emph{Return after 10k steps}} \\
WorldEdit (ours) & 1419 $\pm$ 0 & 1354 $\pm$ 10 & 1430 $\pm$ 0 & 1237 $\pm$ 89 & 869 $\pm$ 306 & 936 $\pm$ 401 & 1101 $\pm$ 129 & 127 $\pm$ 23 & 74\% \\
Agents + simulator & 1419 $\pm$ 0 & 1380 $\pm$ 28 & 1430 $\pm$ 0 & 148 $\pm$ 159 & 101 $\pm$ 66 & 74 $\pm$ 54 & 91 $\pm$ 0 & 170 $\pm$ 124 & 42\% \\
SuperMimic loop, fine-tune & 1380 $\pm$ 8 & 1324 $\pm$ 42 & 161 $\pm$ 163 & 140 $\pm$ 48 & 204 $\pm$ 139 & 1064 $\pm$ 29 & 170 $\pm$ 97 & 237 $\pm$ 65 & 41\% \\
SuperMimic loop, scratch & 648 $\pm$ 414 & 184 $\pm$ 279 & 987 $\pm$ 61 & 198 $\pm$ 178 & 290 $\pm$ 197 & 202 $\pm$ 150 & 166 $\pm$ 205 & 184 $\pm$ 135 & 25\% \\
CMA-ES, last layer & 287 $\pm$ 148 & 243 $\pm$ 103 & 182 $\pm$ 33 & 259 $\pm$ 259 & 314 $\pm$ 21 & 774 $\pm$ 426 & 332 $\pm$ 11 & 375 $\pm$ 9 & 24\% \\
Random edits + world model & 1031 $\pm$ 420 & 890 $\pm$ 467 & 241 $\pm$ 75 & 1354 $\pm$ 3 & 877 $\pm$ 341 & 1104 $\pm$ 365 & 249 $\pm$ 10 & 278 $\pm$ 55 & 53\% \\
WorldEdit w/o agents (guarded loop only) & 1267 $\pm$ 44 & 847 $\pm$ 301 & 61 $\pm$ 43 & 810 $\pm$ 160 & 223 $\pm$ 60 & 1125 $\pm$ 96 & 206 $\pm$ 142 & 307 $\pm$ 71 & 42\% \\
\bottomrule
\end{tabular}
}
\end{table}

\paragraph{Readings, by the rules fixed in advance.}
\begin{enumerate}[leftmargin=1.5em,itemsep=2pt,topsep=2pt]\sloppy
\item \emph{Early advantage} (reported: \NormEarly{full}\% against \NormEarly{random_edit}\% for the next method after \earlyk{,}000 steps). Rule: replicated if \method{} is the highest of the seven methods by at least ten points, weakly replicated if it is the highest by less. Fresh seeds: \method{} \Rep{earlynew}{full}\%, best other method \Rep{early}{bestother}\%. Reading: \emph{\Rep{verdict}{early}}.
\item \emph{Training from scratch catches up} (reported: \NormMean{supermimic_scratch}\% against \NormMean{full}\% after the full budget). Rule: replicated if scratch ends within five points of \method{} or above it. Fresh seeds: scratch \Rep{finalnew}{supermimic_scratch}\%, \method{} \Rep{finalnew}{full}\%. Reading: \emph{\Rep{verdict}{scratch}}.
\item \emph{Interface check} (reported: the true mapping adopted in the first round in \Tot{iface_true} of \Tot{iface_runs} runs with an interface change, and nothing adopted in the \Tot{dyn_runs} runs without one). Rule: replicated if the same holds in every fresh run. Fresh seeds: \Rep{iface}{true} of \Rep{iface}{runs} with an interface change, and \Rep{iface}{dynadopted} of \Rep{iface}{dynruns} adoptions without one. Reading: \emph{\Rep{verdict}{iface}}.
\item \emph{Blind spots of the halves} (reported: agents with a simulator end below half of the source return on the five targets with a change of dynamics, and the loop without agents on both mixed targets). Rule: replicated if the fresh means are below half of the source return in these seven cells. Fresh seeds: \Rep{blind}{below} of \Rep{blind}{cells}. Reading: \emph{\Rep{verdict}{blind}}.
\item \emph{Random programs on the dynamics targets} (reported: they end as high as \method{} or higher). Rule: replicated if their mean final return over the three dynamics-only targets is at least that of \method{} minus 5\% of the source return. Fresh seeds: \Rep{random}{random} against \Rep{random}{we}. Reading: \emph{\Rep{verdict}{random}}.
\end{enumerate}

\paragraph{Outcome.}
All five readings come out as replicated, each by the rule written down for it, and no number in the abstract or the body changes its meaning. The body tables stay on seeds 1--3, as planned; the columns ``all six'' of Table~\ref{tab:rep} are the best estimates we have of the two headline quantities. Three things the fresh seeds add. First, on Miswired\,$+$\,soft \method{} ends at \Rep{ms}{fresh} and walks in none of the three runs. Over all \Rep{ms}{nall} seeds that we ran on this target (three reported, five in the follow-up of \S\ref{sec:exp:ablation}, three here) it walks in \Rep{ms}{walksall}: failure is the rule there, not an accident of the reported seeds. Second, the fine-tuning loop is lower on the fresh seeds (\Rep{finalnew}{supermimic_ft}\% against \Rep{finalold}{supermimic_ft}\% after the full budget) and the loop without agents too (\Rep{finalnew}{no_agents}\% against \Rep{finalold}{no_agents}\%); both have large seed-to-seed spreads on single targets (Table~\ref{tab:rep_targets}), and their place in the ranking does not change. Third, the random-program control is again as good as \method{} on the three dynamics-only targets, so that finding against our design is not an accident either.

One circumstance of these runs was not planned. During their last quarter another experiment (\S\ref{sec:hum}) was started on the same machine, the two together exceeded its memory, and the runs slowed down for about twenty minutes until we stopped the other experiment. Every method is budgeted in simulator steps and not in wall-clock time, no LLM call had to be retried in any of the \Rep{n}{runs} runs, and no run was restarted.

\section{The humanoid experiment: robot, task, targets, and what was tried first}
\label{app:hum}

\paragraph{Robot and interface.}
The Unitree G1 of MuJoCo Menagerie~\citep{zakka2022menagerie}: 29 actuated joints, 33.3\,kg. We control the twelve leg joints (per leg: hip pitch, hip roll, hip yaw, knee, ankle pitch, ankle roll) and lock the three waist joints and the fourteen arm joints at the pose of the model's standing keyframe, so that the action has twelve channels as on the quadrupeds and the method runs without any change. The physics step is 2\,ms with elliptic friction cones; the policy acts every tenth step (50\,Hz). Joint $j$ is commanded to $q^{\mathrm{stand}}_j + 0.3\,a_j$ with $a_j \in [-1,1]$; the PD gains are $k_p = 100$ at the hips, $150$ at the knees and $40$ at the ankles, $k_d = 2$ ($4$ at the knees), and the torque is clipped to the limits of the model file (88, 139, 88, 139, 50 and 50\,N\,m in the order above). $q^{\mathrm{stand}}$ is hip pitch $-0.1$, knee $0.3$, ankle pitch $-0.2$\,rad, the other joints $0$. Holding this pose is not a stable stance: with zero action the robot falls within 1.4\,s.

The observation has 41 dimensions: the 35 of the quadruped interface (Appendix~\ref{app:task}, with the pelvis in the place of the trunk) and six that are not joint slots and are therefore the same behind every control interface: the clearance of each foot above the floor, the horizontal speed of each foot, and a gait clock $(\sin\varphi, \cos\varphi)$ with $\varphi = 2\pi t / 0.8\,\mathrm{s}$ that restarts with every episode.

\paragraph{Task and reward.}
Walk along $+x$ at $v^\star = 0.7$\,m/s. An episode ends when the pelvis tilts by more than $60^\circ$ or drops below 0.5\,m, or after 1000 steps (20\,s). With $c_f = \exp(-\max(z_f, 0)/2\,\mathrm{cm})$ the degree to which foot $f$ is on the ground ($z_f$ its clearance, $v_f$ its horizontal speed), $s_{\mathrm{left}} = \sigma\big((0.3 - \sin\varphi)/0.1\big)$ and $s_{\mathrm{right}} = \sigma\big((0.3 + \sin\varphi)/0.1\big)$ the stance phases that the clock prescribes, and $h = 2(q_w q_z + q_x q_y)$ computed from the pelvis quaternion (the sine of the heading angle when the pelvis is upright), the reward per step is
\begin{align*}
r ={}& \mathrm{clip}\big(1 - |v_x - v^\star| / v^\star, -1, 1\big) + 0.5\,[\text{alive}]
 + \mathrm{clip}(v_x / v^\star, 0, 1)\cdot\tfrac12 \textstyle\sum_f \big(s_f c_f + (1 - s_f)(1 - c_f)\big) \\
& - 0.5 v_y^2 - v_z^2 - 0.05(\omega_x^2 + \omega_y^2) - 0.1\,\omega_z^2 - (1 - u) - 0.02\lVert a \rVert^2 - 5\!\times\!10^{-5} \lVert \dot q \rVert^2 \\
& - 10^{-6} \lVert \ddot q \rVert^2 - \textstyle\sum_f c_f v_f^2 - h^2 .
\end{align*}
The second line is the quadruped reward. The gait term of the first line and the third line are new. Standing still earns about 500 per episode, the source policy \Hum{src}{ret}.

\paragraph{Why the new terms: the first humanoid ``walked'' on paper only.}
With the quadruped reward the loop produced, within 65{,}000 steps, a policy that moved forward at 0.67\,m/s for 20\,s without falling and scored about 1{,}335 of the 1{,}500 that this reward allows. Its feet touched down about nine times per second each, lifted by 2\,cm, and slid over the floor at 0.6 to 0.7\,m/s while in contact: it shuffled forward on vibrating feet. The return did not show this, a side view and a contact measurement did. Adding the penalty on joint acceleration and stiffer friction constraints gave three steps per second, 3\,cm of lift, and feet that still slid (0.05 to 0.15\,m/s on average, up to 0.4\,m/s at the 90th percentile). Adding the foot observations, the clock and a gait term that paid for the prescribed contact pattern regardless of speed made the policy stand still and collect it. The reward above is the fourth version; of two runs with it that differed in the weight of the sliding penalty (1 and 3), the one with weight 3 also stood still and was stopped, and weight 1 is used. Its policy takes \Hum{gait}{steps} steps per second with each foot, lifts the feet by \Hum{gait}{lift}\,cm and slides at \Hum{gait}{slip}\,m/s while in contact (Figure~\ref{fig:g1strip}). We report this sequence because, judged by the return alone, the first two versions were walking humanoids.

\begin{figure}[h]
\centering
\includegraphics[width=0.5\textwidth]{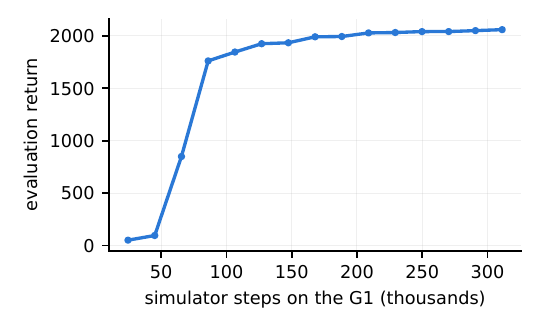}
\caption{Evaluation return of the G1 source policy during training (8 episodes every 10 iterations).}
\label{fig:g1source}
\end{figure}

\paragraph{The source policy.}
One run of the loop of Appendix~\ref{app:supermimic} from scratch with unchanged hyper-parameters, 150 iterations, \Hum{src}{steps} simulator steps (Figure~\ref{fig:g1source}). It first completed 20\,s without a fall after about 86{,}000 steps. The final checkpoint scores \Hum{src}{ret} on 16 start states, all episodes running the full 20\,s at \Hum{src}{xvel}\,m/s. It is the weight-1 run just mentioned, continued to its end; no source policy was selected by looking at any target.

\paragraph{Targets.}
Two change the interface only. \emph{Reordered}: the same robot behind an interface that lists the joints with left and right interleaved (hip pitch left, hip pitch right, hip roll left, \dots), in the joint blocks of the observation and in the action; the spec sheet states the order. \emph{Miswired}: the knee and ankle motor cables of the two legs are swapped and the left hip-yaw motor is mounted reversed; as on the quadrupeds, the spec sheet says only that there may be a wiring fault. Two change the dynamics only. \emph{Soft gains}: all position gains scaled by 0.7. \emph{$+$12.5\,kg}: a backpack of that mass behind the torso. Two are mixed: each interface change together with the soft gains.

The size of the two dynamics changes follows a rule that looks only at the unadapted source policy: on a coarse grid, the mildest value at which that policy scores less than half of its return on the source robot. With gains scaled by 0.9, 0.8, 0.7, 0.6 and 0.5 it scores 2031, 1916, 107, 47 and 18; with 5, 7.5, 10, 12.5 and 15\,kg it scores 1962, 1767, 1327, 361 and $-8$.

\paragraph{What was tried first.}
The first version of the targets copied the quadruped experiment: gains halved, and a 10\,kg backpack. One development run of \method{} (seed 0, not a reported seed) on the reordered robot with halved gains adopted the true mapping in the first round and then ended at a return of 66. Training from scratch on halved gains, with the recipe and more steps than the source policy had needed (127{,}000), reached 79: with halved gains this robot falls within 1.3\,s, and nothing we ran learned to walk on it. A table on such targets would show a row of failures for every method, so we replaced the sizes by the rule above before any reported run. The reader should know both that the final dynamics targets are milder than the first ones and that we made them so after watching our method fail on the first ones once. No method was run on the final targets before the reported runs, and the plan, the runs and the rules for reading them were written down first (\texttt{results/humanoid\_prereg.md}).

\paragraph{What the agents are told.} The three paragraphs of the shared system prompt that describe robot, task and actions, and the spec sheet of each target, exactly as the agents receive them. Everything else in the prompts is that of Appendix~\ref{app:prompts}.

\medskip\noindent\textbf{Robot, task and actions in the shared system prompt (these three paragraphs replace the quadruped ones).}\par\nobreak
\begin{lstlisting}
Source robot: Unitree G1, a 33 kg humanoid. Only its two legs are controlled; the waist and arm joints are locked. Each leg (left, right) has six joints: hip_pitch (swings the leg forward / backward), hip_roll (swings it sideways), hip_yaw (turns it about its long axis), knee, ankle_pitch and ankle_roll. The robot faces +x; the left leg is at +y.
Task: walk along +x at 0.7 m/s. Reward per step: 1 - |vel_x - 0.7| / 0.7 (clipped to [-1, 1]) + 0.5 while alive + a gait term of up to 1.0 (each foot on the ground or in the air as the gait clock prescribes: the left foot swings while gait_sin > 0.3, the right foot while gait_sin < -0.3; scaled by vel_x / 0.7, so standing still earns none of it) - small penalties on sideways / vertical velocity, body rotation, tilt, heading error, feet sliding while on the ground, action size, joint speed and joint acceleration. Standing still earns about 0.5 per step, walking in step with the clock at 0.7 m/s about 1.9. An episode ends when the robot falls (pelvis tilted more than 60 degrees, or pelvis height below 0.5 m) or after 1000 steps (20 s). trunk_z in the observation is the pelvis height; foot_z_* is the clearance of each foot above the floor (m), foot_speed_* its horizontal speed (m/s), gait_sin / gait_cos a clock with a period of 0.8 s that restarts with every episode. These six observations are not joint slots: they are the same in every control interface.
Actions (12), each in [-1, 1]: joint position targets. Joint j is commanded to q_stand[j] + 0.3 * a[j] rad, where q_stand is the nominal standing pose (hip_pitch -0.1, knee 0.3, ankle_pitch -0.2, the other joints 0), and a PD loop (kp 100 at the hips, 150 at the knees, 40 at the ankles; kd 2, knees 4; torque-limited) tracks the target. The policy runs at 50 Hz.
\end{lstlisting}
\medskip\noindent\textbf{G1, joints in another order (\texttt{sdk}).}\par\nobreak
\begin{lstlisting}
- the same robot behind a different control interface, which lists the joints in another order. BOTH the joint blocks of the observation (q[j] at obs[5+j], qd[j] at obs[23+j]) and the action channels use this interface's order:
    0: left_hip_pitch (index 0 on the source robot); 1: right_hip_pitch (index 6 on the source robot); 2: left_hip_roll (index 1 on the source robot); 3: right_hip_roll (index 7 on the source robot); 4: left_hip_yaw (index 2 on the source robot); 5: right_hip_yaw (index 8 on the source robot); 6: left_knee (index 3 on the source robot); 7: right_knee (index 9 on the source robot); 8: left_ankle_pitch (index 4 on the source robot); 9: right_ankle_pitch (index 10 on the source robot); 10: left_ankle_roll (index 5 on the source robot); 11: right_ankle_roll (index 11 on the source robot)
\end{lstlisting}
\medskip\noindent\textbf{G1, miswired motors (\texttt{miswired}).}\par\nobreak
\begin{lstlisting}
- wiring fault, not documented: the robot came back from a repair; the cables of some motors may be swapped between joints and some motors may be mounted reversed. Which ones is unknown. The sensors (observations) are NOT affected.
\end{lstlisting}
\medskip\noindent\textbf{G1, 12.5 kg backpack (\texttt{payload}).}\par\nobreak
\begin{lstlisting}
- a 12.5 kg payload is carried as a backpack behind the torso: total mass 45.8 kg instead of 33.3 kg, centre of mass higher and further back
\end{lstlisting}
\medskip\noindent\textbf{G1, PD gains x0.7 (\texttt{softgain}).}\par\nobreak
\begin{lstlisting}
- the joint PD loops run with kp 70, kd 2.0 instead of kp 100, kd 2.0 (base gains; the per-joint gains scale with them): the same position error now produces 0.70x the torque
\end{lstlisting}
\medskip\noindent\textbf{G1, other order + gains x0.7 (\texttt{sdk\_soft}).}\par\nobreak
\begin{lstlisting}
- the same robot behind a different control interface, which lists the joints in another order. BOTH the joint blocks of the observation (q[j] at obs[5+j], qd[j] at obs[23+j]) and the action channels use this interface's order:
    0: left_hip_pitch (index 0 on the source robot); 1: right_hip_pitch (index 6 on the source robot); 2: left_hip_roll (index 1 on the source robot); 3: right_hip_roll (index 7 on the source robot); 4: left_hip_yaw (index 2 on the source robot); 5: right_hip_yaw (index 8 on the source robot); 6: left_knee (index 3 on the source robot); 7: right_knee (index 9 on the source robot); 8: left_ankle_pitch (index 4 on the source robot); 9: right_ankle_pitch (index 10 on the source robot); 10: left_ankle_roll (index 5 on the source robot); 11: right_ankle_roll (index 11 on the source robot)
- the joint PD loops run with kp 70, kd 2.0 instead of kp 100, kd 2.0 (base gains; the per-joint gains scale with them): the same position error now produces 0.70x the torque
\end{lstlisting}
\medskip\noindent\textbf{G1, miswired + gains x0.7 (\texttt{miswired\_soft}).}\par\nobreak
\begin{lstlisting}
- the joint PD loops run with kp 70, kd 2.0 instead of kp 100, kd 2.0 (base gains; the per-joint gains scale with them): the same position error now produces 0.70x the torque
- wiring fault, not documented: the robot came back from a repair; the cables of some motors may be swapped between joints and some motors may be mounted reversed. Which ones is unknown. The sensors (observations) are NOT affected.
\end{lstlisting}

\section{The dexterous hand and the transfer check: details, and what was tried first}
\label{app:beyond}

The experiments of \S\ref{sec:hand} and \S\ref{sec:systems} were planned in writing before their reported runs. The two plans accompany the paper (folder \texttt{results}, the two files whose names end in \texttt{prereg.md}); this appendix repeats what a reader needs from them, including the development that preceded them.

\subsection{The dexterous hand}
\label{app:hand}

\paragraph{Robot and task.}
The right Sharpa Wave hand of MuJoCo Menagerie~\citep{zakka2022menagerie}: five digits, 22 actuated joints, driven through the model's own position actuators at a physics step of 2\,ms; the policy acts every tenth step (50\,Hz). The hand is mounted palm down and pitched by $30^\circ$ above a round pedestal of radius 7\,cm. A cylinder (radius 3.5\,cm, height 6\,cm, 0.1\,kg) stands on the pedestal between the fingertips, free in all six degrees of freedom. The action sets joint targets $q^{\mathrm{des}} = q^{\mathrm{home}} + 0.4\,a$ (rad) around a fixed grasp-ready pose.

The observation has 59 entries: height of the object above the pedestal (cm), its orientation (quaternion), 22 joint angles, the object's linear and angular velocity, 22 joint velocities, the object's horizontal offset from the pedestal's centre (cm), and a clock $(\sin\varphi, \cos\varphi)$ with a period of 0.6\,s. The task is to turn the object about the vertical axis at $\omega^\star = 1$\,rad/s. With $\omega$ and $v$ the object's angular and linear velocity, $u$ the cosine of its tilt and $(x, y)$ its offset in cm,
\begin{align*}
r ={}& \mathrm{clip}(\omega_z / \omega^\star, -1, 1) + 0.5\,[\text{alive}] - 20 \lVert v \rVert^2 - 0.05(\omega_x^2 + \omega_y^2) - 2(1 - u) - 0.05(x^2 + y^2) \\
& - 0.01\lVert a \rVert^2 - 2\!\times\!10^{-4}\lVert \dot q \rVert^2 - 0.01 \lVert \dot q_t - \dot q_{t-1} \rVert^2 .
\end{align*}
An episode ends when the object tilts by more than $60^\circ$, is pushed more than 3\,cm from the pedestal's centre, or drops off it, or after 1000 steps (20\,s). A hand that holds still earns about 500 per episode.

\paragraph{The source policy.}
One run of the loop of Appendix~\ref{app:supermimic} from scratch with unchanged hyper-parameters, 200 iterations, \TrV{wave}{sourcesteps} simulator steps; the final checkpoint scores \TrV{wave}{source} on 16 start states. In an inspected episode it turns the object 3.8 times in 20\,s and keeps it within 1\,cm of the centre, with a finger gait at the frequency of the clock. Its evaluations stay above 1100 from about 147{,}000 steps on, five times the budget of the adaptation methods.

\paragraph{Targets.}
\emph{Reordered}: the same hand behind an interface that lists the joints by type (the four knuckle flexions, the four sideways swings, the proximal and distal finger joints, then the thumb) instead of by digit; stated in the spec sheet. \emph{Miswired}: the three flexion motors of the index and the ring finger are swapped and the middle finger's sideways-swing motor is mounted reversed; not stated. \emph{Heavy object}: the cylinder weighs 1\,kg instead of 0.1\,kg. \emph{Soft gains}: every position gain scaled by 0.4. \emph{Square block}: a block with a square footprint of the same width, height and mass. Two targets combine each interface change with the soft gains. The sizes follow the rule of the humanoid experiment, the mildest value on a coarse grid at which the unadapted source policy scores less than half of its source return (\TrV{wave}{source}): with an object of 0.3, 0.5, 0.75, 1.0 and 1.5\,kg it scores 1276, 1262, 898, 603 and 453; with gains scaled by 0.6, 0.5, 0.4, 0.3 and 0.2 it scores 989, 682, 571, 497 and 500; on the block it scores 409, so the block was included.

\paragraph{What was tried first.}
The environment was first built for the Wonik Allegro hand (16 joints). Two faults of that first version were found there and fixed for both hands. The reward tracked the turning rate as $1 - |\omega_z - \omega^\star|/\omega^\star$, which made a hand that holds still score higher than a hand-written finger gait that turns the object slowly; it was replaced by the term above. And the smooth end rule of the world model had the width that suits a walking robot (2\,cm), far too wide for an object whose centre is 3\,cm above the pedestal, so every imagined step looked like a fall. On the Sharpa hand, four trial trainings preceded the source policy, all with seed 0 and without looking at any target. The first, without a limit on the object's offset, turned the object by dithering: a third of the joint motion was above 5\,Hz. The end rule at 3\,cm and the penalty on changes of joint speed were added because of that, and the run with both is the source policy (1\% of its joint motion is above 5\,Hz). One development run of \method{} with seed 0 on a target outside the reported set (reordered joints with the heavy object) checked that the code path runs.

\subsection{The four systems that are not robots}
\label{app:systems}

\paragraph{The common template.}
Each system has six units. A unit has one actuator and two measured quantities: a slow one, $x_j$, and a fast one, $y_j$, which the actuator moves directly. The observation is $[x_1..x_6, y_1..y_6, \sin\varphi, \cos\varphi]$ with a clock $\varphi$, the action $a \in [-1, 1]^6$ sets the commands $u = u^{\mathrm{home}} + k\,a$. The method treats $x$ and $y$ as it treats joint angles and joint velocities: \texttt{permute\_joint\_obs} reorders both blocks, \texttt{permute\_actions} and \texttt{flip\_actions} act on the six channels. An episode is 1000 control steps. Per step, $r = \text{track} + 0.5\,[\text{alive}] - 0.01\lVert a \rVert^2 - w_y \lVert y_t - y_{t-1} \rVert^2 - \text{(soft limit)}$ with $\text{track} \in [-1, 1]$, and the episode ends when a unit crosses its safety limit. Reward and end rule are symmetric in the units, so they stay valid behind an interface that lists the units in another order. Policy, world model and critic have the widths used for the robots. Each system is integrated with explicit Euler steps, two to four per control step.

\paragraph{Reactor cascade (chemistry, process control).}
Six jacketed stirred reactors in series with an exothermic first-order reaction, the textbook example of a plant that is unstable without feedback, in dimensionless form (time in residence times, control step 0.02):
\[ \dot c_j = c_{j-1} - c_j - \rho_j, \qquad \dot T_j = T_{j-1} - T_j + B \rho_j + \kappa (u_j - T_j), \qquad \rho_j = \mathrm{Da}\; c_j\, e^{T_j}, \]
with $\mathrm{Da} = 0.04$, $B = 12$, $\kappa = 1$, a cold feed $T_0 = 0$ and a feed concentration $c_0 = c_f (1 + 0.15 \sin\varphi)$, $c_f = 1$. Here $x = c$ (reactant concentration), $y = T$ (temperature), and $u_j = 1 + 2.5\,a_j$ is the jacket temperature. The first reactor is unstable at its working point without feedback. Track is $\mathrm{clip}(1 - \min_j c_j / 0.25, -1, 1)$, the conversion at the end of the train; temperatures above 3 are penalised and a temperature above 3.5 (runaway) ends the episode.

\paragraph{Simulated patient (medicine; a toy model, not a clinical one).}
Six vital signs as deviations $v$ from their targets, in units of the half-width of the target band, and six drug effect levels $e$:
\[ \dot v = A v + B e + d_0 + d_1 \sin(\varphi + \psi), \qquad \dot e_j = (u_j - e_j)/\tau_j . \]
$A$ has one unstable mode (low pressure lowers cardiac output and the reverse), $B$ is diagonally dominant with side effects off the diagonal, the disturbance $d$ is the illness, and $\tau_j$ is 5 to 15 control steps. Here $x = v$, $y = e$, and $u_j = 0.3 + 0.5\,a_j \in [0, 1]$ is a pump rate. Track is the mean over the vital signs of $1 - \min(v_j^2, 2)$; a vital sign beyond $\pm 3$ ends the episode. The numbers were chosen to give a control problem with the structure of haemodynamic management and carry no clinical meaning.

\paragraph{Gene circuit (computational biology).}
Six genes in a ring; the protein of each represses the next, as in the three-gene repressilator~\citep{elowitz2000repressilator}, and each gene has its own inducer:
\[ \dot m_j = \delta_m \Big( \alpha_j \frac{b + (1 - b)\,u_j}{1 + (p_{j-1}/K)^2} - m_j \Big), \qquad \dot p_j = \delta_{p,j}\,(m_j - p_j), \]
with $\delta_m = 0.2$, $b = 0.1$, $K = 0.8$, $\alpha_j \in [0.85, 1.15]$ and $\delta_{p,j} \in [0.032, 0.05]$ per control step. Here $x = p$ (protein), $y = m$ (transcript), and $u_j = 0.5 + 0.5\,a_j$ is the inducer dose. All six proteins are to follow one common rhythm $p^\star = 0.35 + 0.18 \sin\varphi$ (period 250 steps); track is $\mathrm{clip}(1 - \mathrm{MSE}/E_0, -1, 1)$ with $E_0$ the error of holding the mean level. A protein above 0.7 (toxic) ends the episode.

\paragraph{Regional epidemic (social simulation).}
A compartmental epidemic model in the tradition of~\citet{kermack1927epidemics}, here without lasting immunity (SIS), in six regions that exchange travellers, with a season and a lag between a restriction order and the restrictions in force:
\[ \dot I_j = R_{0,j}\,\gamma\,(1 + 0.2 \sin\varphi)(1 - \rho_j)(1 - I_j)\big((1 - \mu) I_j + \mu \bar I\big) - \gamma I_j + \epsilon, \qquad \dot\rho_j = (u_j - \rho_j)/7, \]
with $R_0 = (1.6, 2.0, 2.4, 2.8, 3.2, 2.2)$, $\gamma = 0.1$ per day, mobility $\mu = 0.1$ and a period of 365 days. Here $x = 100\,I$ (cases in percent), $y = \rho$ (restrictions in force), and $u_j = 0.55 + 0.4\,a_j \in [0, 0.9]$ is the order. Track is $\mathrm{clip}\big((1 - \bar\rho)/0.6, -1, 1\big)$, the economic activity; cases above 3\% are penalised and cases above 5\% in any region (hospital capacity) end the episode.

\paragraph{Are the tasks solvable, and do they need feedback?}
A hand-written feedback controller that knows each system's equations reaches 1257 (reactor), 1423 (patient), 1470 (gene circuit) and 1274 (epidemic) per episode without ending one early. With zero or random actions three of the systems end the episode within about 100 steps, and the gene circuit scores 348 or less. The source policies, one run of the loop from scratch each (\TrV{reactor}{sourcesteps} steps), reach \TrV{reactor}{source}, \TrV{icu}{source}, \TrV{grn}{source} and \TrV{epi}{source}. The reactor policy is the weakest: it keeps the first three reactors cool and reacts mostly in the last three. The evaluation first passed 90\% of its final value after about 86{,}000 steps on the reactor, 25{,}000 on the patient and 14{,}000 on the gene circuit and the epidemic.

\paragraph{Candidate targets and the rule that selected them.}
Four candidates per system: \emph{Reordered} (the units listed in the order 1, 4, 2, 5, 3, 6 in both observation blocks and in the action; stated), \emph{Miswired} (the actuator lines of units 2 and 5 swapped and the actuator of unit 3 reversed; not stated), a change of the system itself (stated), and Miswired together with that change. A candidate is reported only if the unadapted source policy scores less than half of its source return on it; for the change of the system, the size is the mildest value on a coarse grid that meets this rule, and the candidate is kept only if a hand-written controller that is told the new parameters still completes episodes there. The rule removed six candidates, and what it removed is a finding about the source policies:
\begin{itemize}
\item \emph{Reordered on the gene circuit and on the epidemic.} The unadapted policies score 1450 of 1466 and 1253 of 1268: on these two systems the learned policy treats the six units nearly alike, so listing them in another order costs almost nothing.
\item \emph{A changed gene circuit.} With every protein diluted 1.5 to 4 times as fast the source policy still scores 1453 or more.
\item \emph{A sicker patient.} With the illness 1.1 to 1.4 times as severe the source policy scores 1386 to 939; at 1.5, where it first fails (176), the drugs no longer have the authority to hold the vital signs, and none of the controllers we wrote completes an episode. The source policy copes with every severity that can be handled at all.
\item Consequently also the two combinations with Miswired on these systems.
\end{itemize}
The reactor's change is a feed 1.4 times as concentrated (the unadapted policy scores 941, 880, 631, 66 and 17 at 1.1 to 1.5; cooler set points complete every episode at 1.4), the epidemic's a variant 1.4 times as transmissible (1160, 986, 750, 459 and 122 at 1.1 to 1.5; the hand-written controller reaches 1051 at 1.4). Ten targets remain: four on the reactor, two on the patient, one on the gene circuit, three on the epidemic.

\paragraph{What the agents are told.}
The shared system prompt and the role prompts are those of Appendix~\ref{app:prompts}, passed through a word list that replaces the robot's vocabulary by the system's (``robot'' by ``system'', ``joint'' by ``reactor'', ``channel'', ``gene'' or ``region'', ``fall'' by the system's own end condition); the names of the edit operations are not changed. The paragraphs that describe system, task and action are written per system, and the spec sheet of a target states the unit order, the changed parameter, or, for Miswired, only that the actuator lines may be swapped or reversed.

\paragraph{Development.}
The environments were checked with the hand-written controllers, then the source policies were trained; no environment was changed afterwards except for texts shown to the agents. One development run of \method{} (seed 0) on the epidemic with reordered regions and weaker restrictions, a target outside the reported set, checked that the code path runs. No method was run on a reported target before the reported runs.

\begin{figure}[h]
\centering
\includegraphics[width=\textwidth]{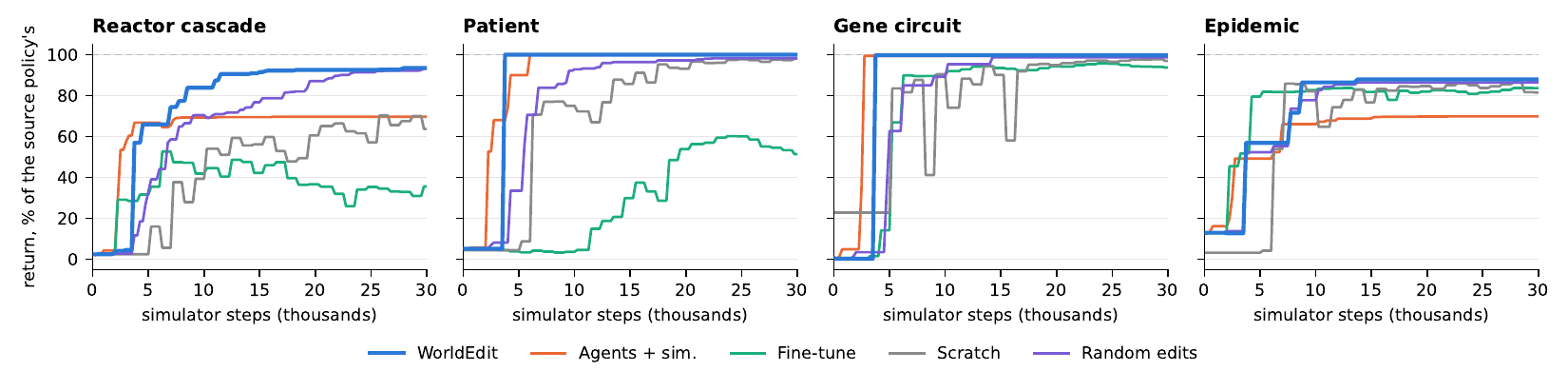}
\caption{The four systems: return of the deployed policy against simulator steps on the target, in \% of the source return, mean over targets and seeds.}
\label{fig:systemscurves}
\end{figure}

\begin{figure}[h]
\centering
\includegraphics[width=0.92\textwidth]{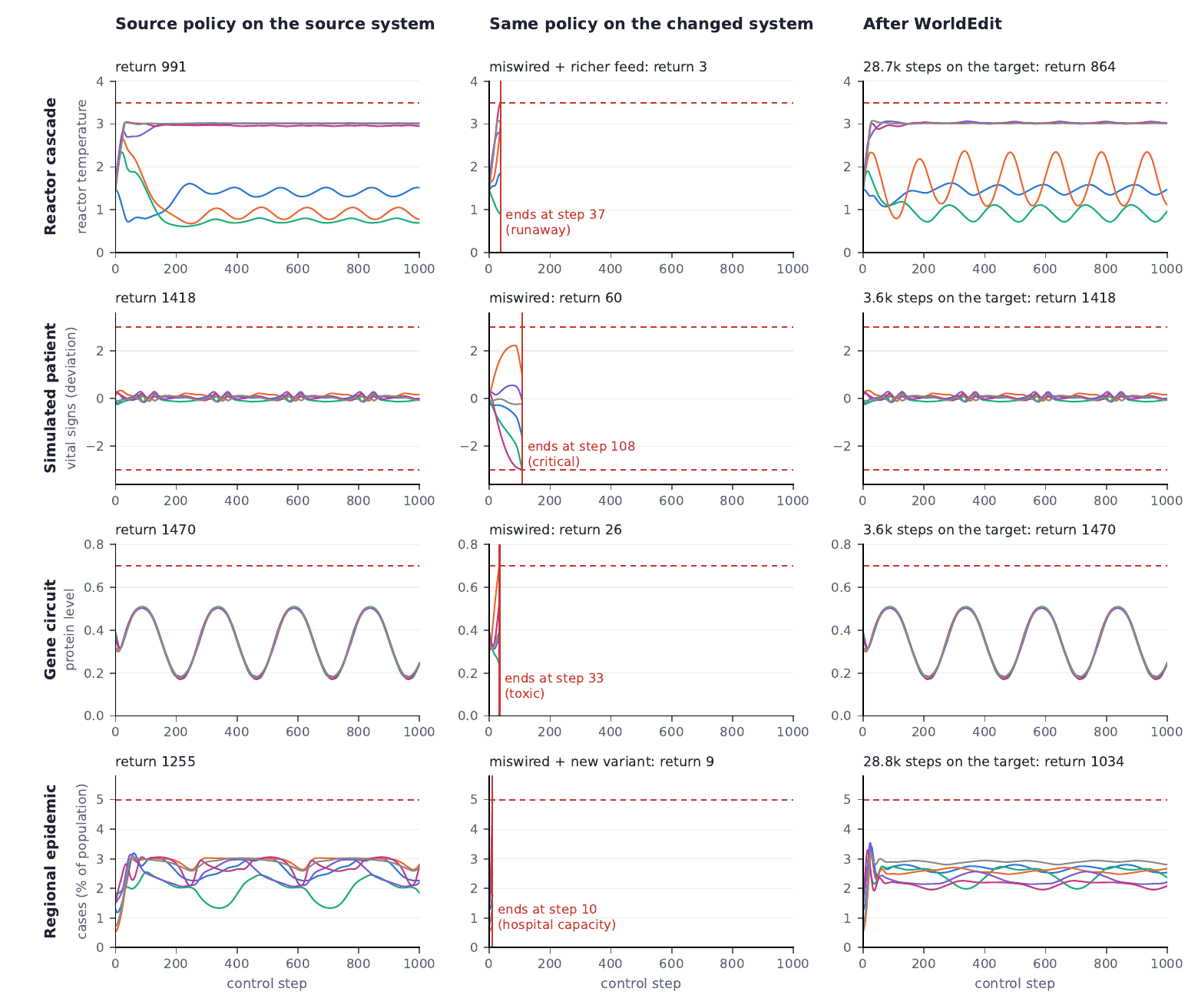}
\caption{One episode per system from a start state no method saw: the quantity that the end rule watches, for all six units (dashed red: the safety limit). Left: the source policy on the source system. Middle: the same policy on the target, without adaptation. Right: the policy \method{} returned for that target (seed 1).}
\label{fig:sysdemos}
\end{figure}

\paragraph{Results in full.}
Table~\ref{tab:systemsfull} and Figure~\ref{fig:systemscurves} give all five methods on the four systems, and Figure~\ref{fig:sysdemos} shows one episode per system before and after. The five readings of the plan, of which \S\ref{sec:systems} reports the first two:

\emph{(1) Final level.} Reactor: \Tr{reactor}{full}{final}\% (\TrV{reactor}{carries}); patient: \Tr{icu}{full}{final}\% (\TrV{icu}{carries}); gene circuit: \Tr{grn}{full}{final}\% (\TrV{grn}{carries}); epidemic: \Tr{epi}{full}{final}\% (\TrV{epi}{carries}). The rule asked for ``carries over'' on at least three of the four systems: the method \TrV{all}{verdict}.

\emph{(2) The interface check.} The true mapping was adopted in the first round in \TrV{all}{ifacetrue} of \TrV{all}{ifaceruns} runs with a reordered or miswired interface (reactor: \TrV{reactor}{iface}; patient: \TrV{icu}{iface}; gene circuit: \TrV{grn}{iface}; epidemic: \TrV{epi}{iface}).

\emph{(3) Early advantage, at least ten points after 10k steps.} Reactor: \TrV{reactor}{early} (\Tr{reactor}{full}{early}\% against \TrV{reactor}{earlybestothervalue}\% for \TrV{reactor}{earlybestothername}); patient: \TrV{icu}{early} (\Tr{icu}{full}{early}\% against \TrV{icu}{earlybestothervalue}\%); gene circuit: \TrV{grn}{early} (\Tr{grn}{full}{early}\% against \TrV{grn}{earlybestothervalue}\%); epidemic: \TrV{epi}{early} (\Tr{epi}{full}{early}\% against \TrV{epi}{earlybestothervalue}\%).

\emph{(4) Training from scratch within the budget.} Reactor: \TrV{reactor}{scratch} (\Tr{reactor}{supermimicscratch}{final}\%); patient: \TrV{icu}{scratch} (\Tr{icu}{supermimicscratch}{final}\%); gene circuit: \TrV{grn}{scratch} (\Tr{grn}{supermimicscratch}{final}\%); epidemic: \TrV{epi}{scratch} (\Tr{epi}{supermimicscratch}{final}\%).

\emph{(5) Do the agents matter, by at least ten points over random programs after 10k steps.} Reactor: \TrV{reactor}{agents} (\Tr{reactor}{randomedit}{early}\% for random programs); patient: \TrV{icu}{agents} (\Tr{icu}{randomedit}{early}\%); gene circuit: \TrV{grn}{agents} (\Tr{grn}{randomedit}{early}\%); epidemic: \TrV{epi}{agents} (\Tr{epi}{randomedit}{early}\%).

\begin{table}[h]
\centering
\caption{The four systems, all five methods: return of the deployed policy in \% of the source policy's return on its own system, mean over the system's targets of the mean over three seeds, after 10k and after 30k simulator steps; the number of runs that reach 90\% of the source return at any time, and the mean number of steps those runs need. Bold: highest for the system.}
\label{tab:systemsfull}
\small
\begin{tabular}{@{}llrrrr@{}}
\toprule
System & Method & \multicolumn{1}{c}{10k} & \multicolumn{1}{c}{30k} & \multicolumn{1}{c}{Runs $\geq$ 90\%} & \multicolumn{1}{c}{Steps to 90\%} \\
\midrule
\multirow{5}{*}{\shortstack[l]{Reactor cascade\\{\scriptsize source 991}}} & WorldEdit (ours) & \textbf{84} & \textbf{94} & 7/12 & 7.1k \\
 & Agents + simulator & 69 & 70 & 6/12 & 2.2k \\
 & SuperMimic loop, fine-tune & 42 & 36 & 1/12 & 22.5k \\
 & SuperMimic loop, scratch & 39 & 63 & 5/12 & 16.2k \\
 & Random edits + world model & 71 & \textbf{93} & 6/12 & 10.7k \\
\midrule
\multirow{5}{*}{\shortstack[l]{Patient\\{\scriptsize source 1417}}} & WorldEdit (ours) & \textbf{100} & \textbf{100} & 6/6 & 3.7k \\
 & Agents + simulator & \textbf{100} & \textbf{100} & 6/6 & 3.2k \\
 & SuperMimic loop, fine-tune & 4 & 51 & 0/6 & -- \\
 & SuperMimic loop, scratch & 75 & 98 & 6/6 & 8.7k \\
 & Random edits + world model & 93 & 98 & 6/6 & 7.9k \\
\midrule
\multirow{5}{*}{\shortstack[l]{Gene circuit\\{\scriptsize source 1466}}} & WorldEdit (ours) & \textbf{100} & \textbf{100} & 3/3 & 3.6k \\
 & Agents + simulator & \textbf{99} & \textbf{99} & 3/3 & 2.6k \\
 & SuperMimic loop, fine-tune & 90 & 94 & 3/3 & 7.5k \\
 & SuperMimic loop, scratch & 91 & 97 & 3/3 & 8.2k \\
 & Random edits + world model & 89 & 99 & 3/3 & 9.3k \\
\midrule
\multirow{5}{*}{\shortstack[l]{Epidemic\\{\scriptsize source 1268}}} & WorldEdit (ours) & \textbf{86} & \textbf{88} & 3/9 & 3.6k \\
 & Agents + simulator & 66 & 70 & 3/9 & 2.6k \\
 & SuperMimic loop, fine-tune & 83 & 84 & 3/9 & 3.8k \\
 & SuperMimic loop, scratch & 82 & 82 & 3/9 & 6.5k \\
 & Random edits + world model & 78 & 86 & 3/9 & 3.6k \\
\bottomrule
\end{tabular}

\end{table}

\paragraph{Per-target results.}
Table~\ref{tab:beyondtargets} lists the final return of every method on every target of the hand and of the four systems.

\begin{table}[h]
\centering
\caption{Final return after the 30k-step budget (mean of three seeds) per target, for the hand and the four systems. First rows of each block: the source policy without adaptation, and with the true interface mapping applied by hand (a reference, not a method).}
\label{tab:beyondtargets}
\footnotesize\setlength{\tabcolsep}{4pt}
\begin{tabular}{@{}lrrrrrrr@{}}
\toprule
\textbf{Dexterous hand} (source 1245) & Reordered & Miswired & Heavy object & Soft gains & Square block & Reordered $+$ soft & Miswired $+$ soft \\
\midrule
Source policy, unadapted & 313 & 482 & 603 & 571 & 409 & 345 & 475 \\
True interface applied by hand & 1245 & 1245 & 603 & 571 & 409 & 571 & 571 \\
\midrule
WorldEdit (ours) & 1245 & 1245 & 1118 & 1227 & 428 & 813 & 776 \\
Agents + simulator & 1245 & 991 & 1052 & 587 & 427 & 589 & 482 \\
SuperMimic loop, fine-tune & 338 & 469 & 1141 & 1019 & 512 & 382 & 495 \\
SuperMimic loop, scratch & 562 & 563 & 729 & 1040 & 297 & 817 & 974 \\
CMA-ES, last layer & 369 & 475 & 771 & 746 & 428 & 380 & 493 \\
Random edits + world model & 389 & 733 & 1183 & 1286 & 425 & 369 & 508 \\
WorldEdit w/o agents & 363 & 959 & 1276 & 1303 & 425 & 359 & 475 \\
\bottomrule
\end{tabular}
\par\medskip

\begin{tabular}{@{}lrrrr@{}}
\toprule
\textbf{Reactor cascade} (source 991) & Reordered & Miswired & Richer feed & Miswired $+$ richer feed \\
\midrule
Source policy, unadapted & 11 & 17 & 66 & 3 \\
True interface applied by hand & 991 & 991 & 66 & 66 \\
\midrule
WorldEdit (ours) & 991 & 991 & 882 & 843 \\
Agents + simulator & 991 & 991 & 321 & 460 \\
SuperMimic loop, fine-tune & 510 & $-$233 & 551 & 580 \\
SuperMimic loop, scratch & 746 & 817 & 425 & 520 \\
Random edits + world model & 1023 & 1020 & 849 & 799 \\
\bottomrule
\end{tabular}
\par\medskip

\begin{tabular}{@{}lrr@{}}
\toprule
\textbf{Patient} (source 1417) & Reordered & Miswired \\
\midrule
Source policy, unadapted & 86 & 62 \\
True interface applied by hand & 1418 & 1418 \\
\midrule
WorldEdit (ours) & 1418 & 1418 \\
Agents + simulator & 1418 & 1418 \\
SuperMimic loop, fine-tune & 652 & 801 \\
SuperMimic loop, scratch & 1382 & 1395 \\
Random edits + world model & 1383 & 1403 \\
\bottomrule
\end{tabular}
\par\medskip

\begin{tabular}{@{}lr@{}}
\toprule
\textbf{Gene circuit} (source 1466) & Miswired \\
\midrule
Source policy, unadapted & 9 \\
True interface applied by hand & 1463 \\
\midrule
WorldEdit (ours) & 1463 \\
Agents + simulator & 1459 \\
SuperMimic loop, fine-tune & 1377 \\
SuperMimic loop, scratch & 1425 \\
Random edits + world model & 1448 \\
\bottomrule
\end{tabular}
\par\medskip

\begin{tabular}{@{}lrrr@{}}
\toprule
\textbf{Epidemic} (source 1268) & Miswired & New variant & Miswired $+$ new variant \\
\midrule
Source policy, unadapted & 20 & 459 & 10 \\
True interface applied by hand & 1266 & 459 & 459 \\
\midrule
WorldEdit (ours) & 1266 & 1037 & 1043 \\
Agents + simulator & 1266 & 1038 & 353 \\
SuperMimic loop, fine-tune & 1250 & 893 & 1042 \\
SuperMimic loop, scratch & 1102 & 971 & 1028 \\
Random edits + world model & 1221 & 1035 & 1033 \\
\bottomrule
\end{tabular}
\par\medskip

\end{table}

\section{Additional results}
\label{app:more}
\begin{table}[h]\centering\footnotesize
\caption{Inside the \method{} runs (all seeds pooled). Interface check: 8-step error on held-out target transitions of the source model as is, and relabelled by the hypothesis that was adopted (number of runs that adopted one). Candidates: written by the modify agent / valid and scored in imagination / tested in the simulator. Programs that became the incumbent: through the interface check / through a simulator slot given by the world model's ranking / through the hedge slot / through a slot both would have given. Chunks of the gradient loop: accepted / run. Rank correlation between imagined and real return over the tested candidates of all rounds.}
\label{tab:mech}
\begin{tabular}{lccccc}
\toprule
target & interface check & candidates & adopted: iface / model / hedge / both & chunks & rank corr. \\
\midrule
Go1 & 3.33 $\to$ 1.78 (3/3) & 36 / 36 / 3 & 3 / 0 / 0 / 0 & 0 / 0 & -- \\
A1 & 3.77 $\to$ 2.14 (3/3) & 72 / 71 / 15 & 3 / 3 / 0 / 0 & 2 / 8 & $-0.12$ ($n{=}15$) \\
Miswired & 5.25 $\to$ 1.35 (3/3) & 25 / 25 / 3 & 3 / 0 / 0 / 0 & 0 / 0 & -- \\
$+$20 kg & 3.27 (none adopted) & 95 / 91 / 23 & 0 / 5 / 0 / 0 & 6 / 21 & $+0.78$ ($n{=}23$) \\
Soft gains & 2.05 (none adopted) & 96 / 95 / 22 & 0 / 6 / 0 / 0 & 7 / 19 & $+0.53$ ($n{=}22$) \\
Weak leg & 2.39 (none adopted) & 96 / 92 / 22 & 0 / 5 / 0 / 0 & 7 / 20 & $+0.89$ ($n{=}22$) \\
Go1 $+$ soft & 3.67 $\to$ 1.78 (3/3) & 84 / 73 / 22 & 3 / 6 / 0 / 0 & 7 / 20 & $+0.87$ ($n{=}22$) \\
Miswired $+$ soft & 4.41 $\to$ 1.94 (3/3) & 93 / 91 / 23 & 3 / 0 / 0 / 1 & 7 / 21 & $-0.50$ ($n{=}23$) \\
\bottomrule
\end{tabular}
\end{table}

\begin{table}[h]\centering\footnotesize
\caption{Cost per run (mean over seeds): simulator steps actually used (a run stops early when it reaches the goal), LLM calls, and wall-clock seconds on the laptop with six runs sharing the machine.}
\label{tab:cost}
\resizebox{\textwidth}{!}{\begin{tabular}{lrrrrrrrr}
\toprule
 & \multicolumn{3}{c}{interface} & \multicolumn{3}{c}{dynamics} & \multicolumn{2}{c}{both} \\
\cmidrule(lr){2-4}\cmidrule(lr){5-7}\cmidrule(lr){8-9}
 & Go1 & A1 & Miswired & $+$20 kg & Soft gains & Weak leg & Go1 $+$ soft & Miswired $+$ soft \\
\midrule
WorldEdit (ours): simulator steps & 3673 $\pm$ 20 & 17800 $\pm$ 7422 & 3687 $\pm$ 3 & 28167 $\pm$ 246 & 28279 $\pm$ 178 & 28422 $\pm$ 1007 & 28374 $\pm$ 962 & 28159 $\pm$ 573 \\
Agents + simulator: simulator steps & 2137 $\pm$ 20 & 15251 $\pm$ 7762 & 3961 $\pm$ 1264 & 7454 $\pm$ 4660 & 9667 $\pm$ 1551 & 5190 $\pm$ 1231 & 4141 $\pm$ 4372 & 7961 $\pm$ 2493 \\
SuperMimic loop, fine-tune: simulator steps & 29696 $\pm$ 0 & 29696 $\pm$ 0 & 29696 $\pm$ 0 & 29696 $\pm$ 0 & 29696 $\pm$ 0 & 29696 $\pm$ 0 & 29696 $\pm$ 0 & 29696 $\pm$ 0 \\
SuperMimic loop, scratch: simulator steps & 29696 $\pm$ 0 & 29696 $\pm$ 0 & 29696 $\pm$ 0 & 29696 $\pm$ 0 & 29696 $\pm$ 0 & 29696 $\pm$ 0 & 29696 $\pm$ 0 & 29696 $\pm$ 0 \\
CMA-ES, last layer: simulator steps & 28072 $\pm$ 687 & 28184 $\pm$ 699 & 28347 $\pm$ 1039 & 28301 $\pm$ 833 & 28157 $\pm$ 605 & 27817 $\pm$ 526 & 28118 $\pm$ 1156 & 28734 $\pm$ 1038 \\
Random edits + world model: simulator steps & 17878 $\pm$ 2893 & 27435 $\pm$ 1901 & 27829 $\pm$ 649 & 27940 $\pm$ 563 & 27878 $\pm$ 423 & 17121 $\pm$ 8144 & 28086 $\pm$ 627 & 28592 $\pm$ 1219 \\
\midrule
WorldEdit (ours): LLM calls & 4 $\pm$ 0 & 8 $\pm$ 0 & 4 $\pm$ 0 & 11 $\pm$ 2 & 11 $\pm$ 2 & 11 $\pm$ 2 & 9 $\pm$ 2 & 12 $\pm$ 0 \\
Agents + simulator: LLM calls & 4 $\pm$ 0 & 16 $\pm$ 9 & 8 $\pm$ 0 & 17 $\pm$ 7 & 20 $\pm$ 6 & 22 $\pm$ 3 & 15 $\pm$ 4 & 13 $\pm$ 2 \\
\midrule
WorldEdit (ours): wall-clock (s) & 175 $\pm$ 1 & 310 $\pm$ 58 & 156 $\pm$ 6 & 343 $\pm$ 34 & 313 $\pm$ 46 & 332 $\pm$ 24 & 354 $\pm$ 21 & 341 $\pm$ 4 \\
Agents + simulator: wall-clock (s) & 27 $\pm$ 1 & 114 $\pm$ 64 & 57 $\pm$ 3 & 108 $\pm$ 44 & 126 $\pm$ 36 & 124 $\pm$ 16 & 117 $\pm$ 36 & 144 $\pm$ 32 \\
SuperMimic loop, fine-tune: wall-clock (s) & 429 $\pm$ 5 & 414 $\pm$ 10 & 437 $\pm$ 8 & 436 $\pm$ 8 & 439 $\pm$ 9 & 438 $\pm$ 9 & 436 $\pm$ 15 & 442 $\pm$ 15 \\
SuperMimic loop, scratch: wall-clock (s) & 364 $\pm$ 7 & 343 $\pm$ 4 & 351 $\pm$ 1 & 353 $\pm$ 3 & 358 $\pm$ 12 & 351 $\pm$ 9 & 356 $\pm$ 2 & 358 $\pm$ 12 \\
CMA-ES, last layer: wall-clock (s) & 5 $\pm$ 0 & 6 $\pm$ 0 & 4 $\pm$ 0 & 5 $\pm$ 0 & 4 $\pm$ 1 & 4 $\pm$ 0 & 4 $\pm$ 0 & 4 $\pm$ 0 \\
Random edits + world model: wall-clock (s) & 182 $\pm$ 15 & 287 $\pm$ 13 & 226 $\pm$ 40 & 309 $\pm$ 7 & 322 $\pm$ 7 & 183 $\pm$ 45 & 363 $\pm$ 10 & 239 $\pm$ 11 \\
\bottomrule
\end{tabular}
}
\end{table}

\begin{table}[h]
\centering
\scriptsize
\caption{One run of \method{} on Miswired\,$+$\,soft (the seed with the median final return), from its own log; notation as in Table~\ref{tab:trace}. The interface hypothesis is right and is adopted, and the run still ends with a robot that stands and does not walk.}
\label{tab:trace2}
\begin{tabular}{@{}r@{\hspace{6pt}}p{2.75cm}@{\hspace{6pt}}>{\raggedright\arraybackslash}p{10.2cm}@{\hspace{6pt}}r@{}}
\toprule
steps & step & what happened & incumbent \\
\midrule
287 & zero-shot test & the unmodified source policy & 18 \\
1,823 & probe & 1024 noisy + 512 held-out transitions; 8-step error of the source model 4.30, after fine-tuning 0.56 & 18 \\
2,016 & interface check (round 0) & hypothesis [permute\_actions [0,1,2,6,7,8,3,4,5,9,10,11] + flip\_actions [9]]: error of the relabelled source model 1.92 (was 4.30); target model rebuilt, error 0.37. Policy relabelled too and tested: real 18 $\to$ 24 (incumbent whatever its return) & 24 \\
2,489 & agent round 0 & 11 programs written, 3 tested in the simulator (imagined / real: 962 / 17, 982 / 33, 1017 / 9). None accepted. Trust signal low: world model refit & 24 \\
6,537 & gradient loop, chunk 1 & imagined 124 $\to$ 291, real 254: accepted & 254 \\
7,663 & agent round 1 & 12 programs written, 2 tested in the simulator (imagined / real: 220 / 61, 283 / 251). None accepted. Trust signal low: world model refit & 254 \\
11,711 & gradient loop, chunk 2 & imagined 161 $\to$ 254, real 359: accepted & 359 \\
13,711 & agent round 2 & 12 programs written (1 invalid), 2 tested in the simulator (imagined / real: 353 / 342, 352 / 350). None accepted & 359 \\
16,759 & gradient loop, chunk 3 & imagined 325 $\to$ 376, real 370: not accepted, loop continues & 359 \\
19,807 & gradient loop, chunk 4 & imagined 307 $\to$ 305, real 349: not accepted, loop continues & 359 \\
22,855 & gradient loop, chunk 5 & imagined 291 $\to$ 362, real 344: not accepted, loop continues & 359 \\
25,903 & gradient loop, chunk 6 & imagined 299 $\to$ 347, real 314: not accepted, loop continues & 359 \\
28,951 & gradient loop, chunk 7 & imagined 304 $\to$ 334, real 337: not accepted, loop continues & 359 \\
\midrule
28,951 & end & return of the deployed policy on 16 held-out start states: 383 (zero-shot 73); 12 LLM calls & \\
\bottomrule
\end{tabular}

\end{table}

\paragraph{The analysis agent on the miswired robot.} The diagnosis in the first round of the run of Table~\ref{tab:trace2}, unedited. The spec sheet of this target says only that a wiring fault is suspected; the mapping comes from the actuation-response table. ``Mainly an interface problem, with a dynamics problem on top. The actuation table shows the FR and RL legs swapped: slot 3 (FR\_hip) responds to ch6 (+1.37), slot 4 to ch7, slot 5 to ch8, and slot 6 (RL\_hip) to ch3 (+1.02), slot 7 to ch4, slot 8 to ch5. So ch3-5 drive RL and ch6-8 drive FR. RR\_hip is also reversed (slot 9 responds to ch9 with -1.05). The other slots map to themselves with positive sign. This explains the saturated ch7 and ch8 (0.76 and 0.93), the wrong hip means, and the 4.30 identity prediction error. [\dots]%
''

\end{document}